\documentclass[11pt,letterpaper]{article}
\usepackage[margin=1in]{geometry}
\usepackage{times,amsmath,amssymb,amsthm,mathtools,microtype,booktabs,enumitem}
\usepackage{xurl}
\usepackage{needspace,etoolbox}
\patchcmd{\abstract}{\small}{\normalsize}{}{\PackageError{retention}{Abstract font patch failed}{}}
\usepackage[colorlinks=true,linkcolor=blue,citecolor=blue,urlcolor=blue]{hyperref}
\makeatletter
\renewcommand{\tagform@}[1]{\maketag@@@{\hyperlink{equation.\theHequation}{(\ignorespaces#1\unskip\@@italiccorr)}}}
\renewcommand{\eqref}[1]{\hyperref[#1]{\textup{(\ref*{#1})}}}
\makeatother
\newtheorem{theorem}{Theorem}
\newtheorem{lemma}{Lemma}
\newtheorem{proposition}{Proposition}
\newtheorem{corollary}{Corollary}
\newtheorem*{conjecture}{Conjecture}
\theoremstyle{definition}
\newtheorem{definition}{Definition}

\theoremstyle{remark}

\newcommand{\R}{\mathbb R}
\newcommand{\E}{\mathbb E}

\newcommand{\op}{\mathrm{op}}
\newcommand{\F}{\mathrm F}

\newcommand{\rank}{\operatorname{rank}}
\newcommand{\tr}{\operatorname{tr}}
\newcommand{\diag}{\operatorname{diag}}

\newcommand{\Prb}{\mathbb P}

\BeforeBeginEnvironment{theorem}{\par\noindent\begin{minipage}{\linewidth}}
\AfterEndEnvironment{theorem}{\end{minipage}\par\addvspace{\topsep}}
\BeforeBeginEnvironment{lemma}{\par\noindent\begin{minipage}{\linewidth}}
\AfterEndEnvironment{lemma}{\end{minipage}\par\addvspace{\topsep}}
\BeforeBeginEnvironment{proposition}{\par\noindent\begin{minipage}{\linewidth}}
\AfterEndEnvironment{proposition}{\end{minipage}\par\addvspace{\topsep}}
\BeforeBeginEnvironment{corollary}{\par\noindent\begin{minipage}{\linewidth}}
\AfterEndEnvironment{corollary}{\end{minipage}\par\addvspace{\topsep}}

\title{Information Required to Preserve Past Learning}

\author{Pinang Xu\thanks{\protect\href{mailto:pinangxu01@gmail.com}{\protect\textcolor{black}{pinangxu01@gmail.com}}}}

\date{}

\begin{document}

\hypersetup{pageanchor=false}

\begin{titlepage}

\maketitle

\thispagestyle{empty}

\begin{abstract}In continual learning and post-training, a learner must preserve performance on old tasks while learning new ones, yet the future task is often unknown when history is compressed. We ask how much historical information is required at fine old-task accuracy while fitting a new query exactly, and how query timing and structural features change this cost.

Motivated by those questions, we introduce a shared-response framework that quantifies how large a collection of histories a single future response can simultaneously serve. For protective updates, the framework yields a general-rank fine-accuracy memory law tight within three logarithmic factors. For partially observed outputs, we obtain a sharp tolerance window, and at its center delaying the query until after compression raises the cost from $\Theta(N)$ to $\Theta(N^{3/2})$ bits for fixed rank $r\ge2$ and dimensions of order $N$. We also obtain sharp separations for shared associations, private loss metrics, and individual ($\Theta(Kn)$) versus average ($\Theta(n)$) protection of $K$ tasks with $n$-dimensional inputs.

The framework also applies beyond protective updates: (1) Viewing communication as a shared-response problem, we obtain a proof of the Jain--Klauck--Nayak strong direct-product theorem with a larger communication budget and without coordinate-wise extraction; (2) it characterizes the asymptotically exact memory--success tradeoff across the binary capacity window, resolving the critical-signal memorization conjecture of Brown, Bun, Feldman, Smith, and Talwar (STOC 2021). This also extends to Gaussian records and population learning: in the weak critical window, near-Bayes prediction for $k$ Gaussian records in $d$ dimensions requires $(1/4+o(1))kd\log_2\ln k$ bits of coordinate precision.\end{abstract}

\clearpage
\thispagestyle{empty}

\setcounter{tocdepth}{1}
\hypersetup{bookmarksdepth=2}

\begingroup

\normalsize

\setlength{\parskip}{0pt}

\makeatletter

\renewcommand{\l@section}{\@dottedtocline{1}{0em}{2.3em}}

\makeatother

\tableofcontents

\endgroup

\end{titlepage}

\pagenumbering{arabic}
\hypersetup{pageanchor=true}

\section{Introduction}\label{submission:sec:introduction}

\subsection{Motivation: What must a continual learner remember?}\label{submission:subsec:motivation}When a learner adapts a trained model to a stream of tasks, avoiding catastrophic forgetting requires a delicate balance: the update must satisfy the new task while preserving performance on past data. Suppose an initial least-squares model $W_0$ fits its historical data. A later task asks the learner to change its prediction on a target input, subject to a rank constraint on the parameter update---as in low-rank adaptation (LoRA) or rank-one factual editing (ROME) \cite{hu2021,meng2022}. We additionally impose a norm constraint on the update. Many candidate updates can achieve the new prediction, yet they can inflict very different damage on the old tasks. It is then natural to ask how much information about the past the learner must keep to choose a protective update.

Keeping only the fitted checkpoint $W_0$ is insufficient: two historical input covariances can induce the exact same fitted model and even the same optimal cost on the new task, yet require protective compensation along different directions (Appendix~\ref{response:sec:rome}). At the opposite extreme, storing the full historical covariance and gradient allows the learner to evaluate every candidate update, yet it may use many more bits than are needed to choose a successful low-rank update.

Crucially, this memory problem is governed by the order in which information is revealed: $\text{history} \;\longrightarrow\; \text{retained state } M \;\longrightarrow\; \text{query} \;\longrightarrow\; \text{response}$. Because the encoder must compress the history into a $B$-bit state $M$ \emph{before} seeing the query, we ask how much it must retain to protect the old tasks. The decoder and the full-history oracle obey the same rank and norm constraints. Motivated by this setup, we study two central questions for protective regression:\begin{enumerate}    \item Fine-accuracy compression vs.\ coefficient storage: To execute a general-rank update that fits the new query exactly, how much historical information is required to achieve fine old-task accuracy $\epsilon$? In particular, can retaining a common space of useful update directions be asymptotically cheaper than compressing the coefficients of the old loss?    \item Query timing and structural separations: Even when a full-history oracle serves as the benchmark, how does revealing the query \emph{after} compression rather than \emph{before} change the memory rate? How is this cost shaped by structural features, such as shared associations across outputs, the geometry of the old loss metric, and whether we protect each old task individually or only their average?\end{enumerate}

\paragraph{Why these questions call for $J_\lambda$ and $\mathcal{H}_n$.}Both questions reduce to a single underlying question: how strong can a single fixed response be across different possible histories? If any fixed response can succeed on at most a prior mass $p$ of histories, then selecting a working response with constant positive success probability requires $\Omega(\log(1/p))$ bits of information about the realized history. However, bounding $p$ via standard parameter distances (such as Frobenius or operator norm on historical matrices) overcounts differences in directions that the response can ignore. We could instead test directly whether pairs of histories can share a response, but this is too weak: for orthonormal unit histories under squared-distance loss, every pair fits in a ball of squared radius $1/2$, whereas $n$ such histories require squared radius $1 - 1/n$. A conflict may only emerge when many histories must be served simultaneously.

Inspired by this difficulty, we bypass parameter metrics and measure compatibility directly through the decision problem's own score $g_h(z)$, which measures how well action $z$ serves history $h$, with larger scores indicating better performance. We define the \emph{shared-response deficit} $J_\lambda(h_1, \dots, h_n)$ to quantify the exact value lost when a mixture $\lambda$ of $n$ histories is forced to share a single action $z$ instead of receiving tailored actions. We then define the \emph{source exponent} $\mathcal{H}_n(b; \mu)$ as the per-history exponential decay rate of the probability that $n$ independent histories achieve deficit at most $b$ across all nonempty subtuples. Together, $J_\lambda$ and $\mathcal{H}_n$ allow us to tightly bound the prior mass served by one response---and, under convexity and symmetry, to turn that same geometry into finite-width codes.

\subsection{The shared-response framework and core machinery}
\label{selected:sec:framework}

Formally, an encoder reads the history $H \sim \mu$ and writes a $B$-bit state $M$ before the query arrives. The decoder produces a response using $M$, the query, and public randomness $\mathcal{U}$ independent of $H$. A $B$-bit state takes at most $2^B$ values for each public seed and encompasses every history-dependent quantity available to the decoder. Computation and history-independent public codebooks are unrestricted; selecting a history-dependent codeword costs bits. Protective updates in Section~3 must succeed for each fixed history and promised query (with probability $1-\beta$ over protocol coins), whereas prediction success in Section~4 is averaged over the random database and noisy query.

\subsubsection{Shared-response deficit, source exponent, and information accounting}Fix a score function $g_h(z)$ for history $h$ and action $z \in \mathcal{B}$. For a probability vector $\lambda = (\lambda_1, \dots, \lambda_n)$, define the individual optimal value and the \emph{shared-response deficit} by\begin{equation}\label{framework:def:shared-deficit}V(h) = \sup_{z \in \mathcal{B}} g_h(z), \qquad J_\lambda(h_1, \dots, h_n) = \sum_{i=1}^n \lambda_i V(h_i) - \sup_{z \in \mathcal{B}} \sum_{i=1}^n \lambda_i g_{h_i}(z).\end{equation}The deficit $J_\lambda$ is a Bayes-value gap (cf.\ \cite[Sections 4.5--4.6]{reid2011}): if a single action $z_a \in \mathcal{B}$ achieves score loss $V(h) - g_h(z_a) \le b$ for every history in a set $E'_a$, then $J_\lambda \le b$ for every finite mixture supported on $E'_a$.

Let $\mu$ be the prior on histories, $\mathcal{T}$ a specified domain of histories, $n \ge 1$ an integer, and $b \ge 0$. Let $W_n(b) \subseteq \mathcal{T}^n$ denote the event that every nonempty subtuple of $(H_1, \dots, H_n)$ has uniform-mixture deficit at most $b$. We define the \emph{finite-order source exponent} (in nats) by\begin{equation}\label{framework:def:source-information}\mathcal{H}_n(b; \mu) = -\frac{1}{n} \ln \Pr_{\mu^n}\{W_n(b)\},\end{equation}where the probability is taken under the original source $\mu$ even when $\mathcal{T}$ is a typical subset. Because $n$ independent draws fall into a set of mass $p$ with probability $p^n$, dividing by $n$ measures the restriction per history. For instance, if each history requires a unique discrete label of prior mass $p_j$ under a $0$-$1$ score, $\mathcal{H}_n(0; \mu) = \frac{n-1}{n} H_n^{\mathrm{R\acute{e}nyi}}(p)$ for $n > 1$; definition~\eqref{framework:def:source-information} generalizes normalized Rényi entropy to overlapping sets of acceptable actions.

Our first theorem converts $\mathcal{H}_n$ into an upper bound on the prior mass of histories compatible with any single response.

\begin{theorem}[From shared-response deficit to compatible prior mass]\label{framework:thm:source-mass}Assume the scores and values are finite and measurable and the events above are measurable. Let $E_a$ be the measurable set of histories compatible with a response $a$. Suppose there exists a measurable subset $E'_a \subseteq E_a \cap \mathcal{T}$ with $\mu(E'_a) \ge \kappa \mu(E_a)$ ($0 < \kappa \le 1$) and a single action $z_a \in \mathcal{B}$ such that $V(h) - g_h(z_a) \le b$ for all $h \in E'_a$. Then\[\mu(E_a) \le \kappa^{-1} \exp\{-\mathcal{H}_n(b; \mu)\}.\]\end{theorem}\begin{proof}Substituting $z_a$ into the supremum in~\eqref{framework:def:shared-deficit} shows that every finite mixture drawn from $E'_a$ has deficit at most $b$. Thus $(E'_a)^n \subseteq W_n(b)$, so $(\kappa \mu(E_a))^n \le \Pr_{\mu^n}\{W_n(b)\}$. Taking logarithms and dividing by $n$ yields the claim.\end{proof}

To turn this compatible-mass bound into bit lower bounds for joint messages---including across multiple sequential history blocks---we use Lemma~\ref{framework:lem:information} (proved via data processing in Appendix~\ref{framework:app:information}). Write $h_2$ for binary entropy in bits and $\operatorname{kl}_2$ for binary relative entropy in bits.

\begin{lemma}[Fixed-action events and arbitrary messages]
\label{framework:lem:information}\label{selected:lem:information}
Let $V$ be independent of public randomness $\mathcal U$.
Given $\mathcal U$, a $B$-bit message has at most $2^B$ values.
Compare the actual joint law with the law making $V$ independent
of $M$ conditional on $\mathcal U$, using the same decoder channel.
If an event has actual probability $s$ and reference probability
at most $p$, $0<p<1$, then
\[
 B\ge I(V;M\mid\mathcal U)\ge s\log_2(1/p)-1.
\]
For $p<s$, also $I(V;M\mid\mathcal U)\ge\operatorname{kl}_2(s\|p)$.
More generally, put $C=(\mathcal U,H_{<i})$ and suppose a selected
compatible set for $H_i$ has conditional prior mass at most
$e^{-A_i(C)}$, $A_i(C)\ge0$, for every fixed response.
If its actual conditional membership probability is $s_i(C)$, then
\begin{equation}
 I(H_i;M\mid C)\ge
 \mathbb E\left[\frac{s_i(C)A_i(C)}{\ln2}-h_2(s_i(C))\right].
 \label{framework:eq:conditional-information}
\end{equation}
The information chain rule adds these component bounds.
\end{lemma}
Combining Theorem~\ref{framework:thm:source-mass} with Lemma~\ref{framework:lem:information} immediately gives \refstepcounter{equation}\label{framework:eq:structural-information}$B \ge \frac{s_0}{\ln 2}(\mathcal{H}_n(b; \mu) - \ln(1/\kappa))_+ - 1$~\eqref{framework:eq:structural-information}, where $(x)_+=\max\{x,0\}$ and $s_0$ is the probability that the actual history belongs to its selected compatible set. Crucially, the chain-rule bound~\eqref{framework:eq:conditional-information} allows us to add the conditional information bounds across history blocks using a single joint message $M$, without requiring the decoder to succeed on all queries under the same random seed.

\subsubsection{From compatible mass to finite response codes}Theorem~\ref{framework:thm:source-mass} and Lemma~\ref{framework:lem:information} provide our converse machinery. For achievability, we need $\mathcal{H}_n$ to recover the largest prior mass served by one action, and we need translates of a set attaining that mass to cover the history space.

\begin{theorem}[Exact compatible mass and group-symmetric response codes]\label{framework:thm:compact-cover}Let $\mathcal{T}$ be a nonempty compact metric space and $\mathcal{B}$ a nonempty compact convex subset of a Hausdorff locally convex space. Suppose $d_h(z) = V(h) - g_h(z)$ is nonnegative, jointly continuous, and convex in $z$. Put $E_z(b) = \{h \in \mathcal{T} : d_h(z) \le b\}, p_b = \max_{z \in \mathcal{B}} \mu(E_z(b))$. Then for every fixed $b \ge 0$, the limit of the finite-order source exponent recovers the largest compatible mass exactly:\begin{equation}\label{framework:eq:compact-limit}\mathcal{H}_\infty(b; \mu) := \lim_{n \to \infty} \mathcal{H}_n(b; \mu) = -\ln p_b.\end{equation}Suppose further that $\mu(\mathcal{T}) = 1$, and a compact group $G$ acts continuously and transitively on $\mathcal{T}$, preserves $\mu$ and the score losses $d_h(z)$, and acts continuously on $\mathcal{B}$. If each $z \in \mathcal{B}$ measurably realizes a complete legal policy succeeding on $E_z(b)$, then for any target success $s \in (0, 1)$ and $p_b > 0$, a query-blind public-coin code succeeds with probability at least $s$ for every fixed history and uses\begin{equation}\label{framework:eq:compact-code}B \le \frac{\mathcal{H}_\infty(b; \mu)}{\ln 2} + \log_2\!\left(1 + \ln\frac{1}{1-s}\right) + 1 \quad \text{bits}.\end{equation}\end{theorem}

\paragraph{Proof idea of Theorem~\ref{framework:thm:compact-cover} (full proof in Appendix~\ref{framework:app:information}).}Why does testing finite subtuples in $W_n(b)$ recover the single-action cell mass $p_b$ as $n \to \infty$? Partition $\mathcal{T}$ into fine bins. In a long tuple of $n$ histories belonging to $W_n(b)$, discarding sparsely occupied bins leaves a set $F$ of representatives of the frequently occupied bins. Because every subtuple of the original tuple has uniform deficit at most $b$, selecting subtuples with appropriate bin multiplicities allows us to approximate any rational probability weight vector $\lambda \in \Delta(F)$. Once every mixture $\lambda$ admits an action whose average score loss is at most $b$ up to the approximation error, Sion's compact-convex minimax theorem \cite{sion1958} exchanges $\max_\lambda$ and $\min_z$, guaranteeing a single action $z \in \mathcal{B}$ that simultaneously serves all representatives in $F$. Counting the number of action-net cells and then letting the approximation error vanish shows $\lim_{n\to\infty}-n^{-1}\ln\Pr_{\mu^n}\{W_n(b)\}=-\ln p_b$, proving~\eqref{framework:eq:compact-limit}. 

To obtain the finite code~\eqref{framework:eq:compact-code}, let $z_*$ maximize $\mu(E_z(b))$. By group transitivity and invariance, a Haar-random translate $g z_*$ ($g \sim G$) covers any fixed history $h \in \mathcal{T}$ with probability $\Pr_g\{h \in E_{g z_*}(b)\} = p_b = e^{-\mathcal{H}_\infty(b;\mu)}$. Sampling $\lceil \ln(\frac{1}{1-s}) / p_b \rceil$ independent translates via public randomness and storing the index of the first covering policy yields~\eqref{framework:eq:compact-code} (Lemma~\ref{framework:lem:balanced-policy-code} in Appendix~\ref{framework:subsec:cover-policy}).

\subsection{Overview of results and paper organization}
\label{selected:sec:results}

Before turning to continual learning, \textbf{Section~2} gives a short application of $\mathcal{H}_n$ to communication complexity. We show that when actions are density-capped measures on common valid inputs, $\mathcal{H}_r$ controls the $r \times r$ grid moment of $k$ independent tasks globally, recovering the Jain--Klauck--Nayak strong direct-product theorem \cite{jain2007subdistribution} with a larger communication budget and without coordinate-wise extraction (Theorem~\ref{dpt:thm:main}).

\textbf{Section~3} presents our two main results on protective regression updates:\begin{itemize}    \item In \textbf{Section~3.1 (Theorem~\ref{polylog:thm:full})}, we determine the fine-accuracy register size for general-rank updates on a complete regression task with $n$-dimensional inputs, update rank $r$, and failure probability $\beta$: $B_{\mathrm{full}} = \tilde{\Theta}(F_C + F_R)$ up to $O_\beta(\log_2^3(2/\epsilon))$ factors, where $F_C = n^2 \log_2(1 + \frac{1}{n\epsilon})$ and $F_R = nr \log_2(1 + \frac{1}{r\epsilon^2})$. Retaining a multiplier-uniform output subspace saves asymptotically over the coefficient construction compared in Section~3.1 at intermediate ranks.    \item In \textbf{Section~3.2 (Theorem~\ref{relaxation:thm:window})}, we establish a logarithm-free tolerance window around the maximum association-only gain $\epsilon = c^2/2$. At $\epsilon=c^2/2$, in balanced dimensions $k \asymp d \asymp N$ at fixed rank, revealing the query \emph{after} compression costs $\Theta(N^{3/2})$ bits, compared to $\Theta(N)$ when revealed \emph{before} compression.    \item In \textbf{Section~3.3}, we ask which features of the old tasks drive this cost. At the center of this window under the same fixed-rank scaling, Theorem~\ref{relaxation:thm:groups} shows that sharing association rows can reduce the cost to $\Theta(N\sqrt g)$ when there are at most $g$ distinct rows, while Theorem~\ref{geometry:thm:perturbation} shows that private loss metrics within operator-norm distance $\eta\le1/64$ of the identity can raise it to $\Theta(N^{3/2}+N^2\eta)$. For $K$ complete regression tasks, Theorem~\ref{selectedtask:thm:separation} gives a regime in which protecting each task individually costs $\Theta(Kn)$ bits and protecting their average costs $\Theta(n)$.\end{itemize}

\textbf{Section~4} shows that our framework adapts directly to database memorization and population learning under noisy queries. Applying Theorem~\ref{framework:thm:source-mass} to the log-likelihood score induced by a decoder's decision region yields the asymptotically exact memory--success tradeoff across the binary symmetric channel (BSC) capacity window (\textbf{Theorem~\ref{signal:thm:window}}). As an immediate corollary in the critical-signal regime (\textbf{Corollary~\ref{a3:thm:critical}}), we resolve the memorization conjecture of Brown, Bun, Feldman, Smith, and Talwar \cite[Conjecture 4.1]{brown2021}, showing that success $S$ requires $(2S - o(1))kd$ bits, while also proving a separation between whole-record information and raw-record reconstructibility (Appendix~\ref{signal:sec:extraction}). We then generalize this critical window to Gaussian records and population learning (\textbf{Theorem~\ref{gaussian:thm:critical}} and Appendix~\ref{a3:sec:population}), where coordinate precision introduces a $(1/4 + o(1))kd \log_2 \ln k$ scaling for near-Bayes Gaussian identification, while the leading cost in the Gaussian population model is driven entirely by singleton observations.

Detailed relations to prior continual learning, sketching, and identification literature are discussed in Section~\ref{prior:sec:relations}. Finally, \textbf{Section~\ref{submission:app:further-questions}} outlines some interesting problems and a broader research program on approximate new-query fitting and computational--information tradeoffs.

\section{A Short Application: Strong Direct Products}

To illustrate the power of the finite-order source exponent $\mathcal{H}_n$ before introducing coding and matrix geometry, we first give a short, self-contained application to two-party communication complexity: proving a strong direct-product theorem for $k$ independent instances of a relation $f \subseteq \mathcal{X} \times \mathcal{Y} \times \mathcal{Z}$.

\label{dpt:sec:main}

Let $f\subseteq\mathcal X\times\mathcal Y\times\mathcal Z$ be a total relation on finite sets,
and let $\mu=\mu_A\otimes\mu_B$.
Write $c=\operatorname{sub}^{[]}(f,\epsilon,\mu)$ for the minimum
$\log_2\max_{\lambda(x,y)>0}\lambda(x,y)/\mu(x,y)$ over product laws $\lambda$
under which some fixed output is valid with probability at least
$1-\epsilon$; this is the product subdistribution bound of
\cite{jain2007subdistribution}.
\begin{theorem}[Finite-order strong direct product]
\label{dpt:thm:main}
Suppose $0<\epsilon<1/6$ and $c\ge8$. Put
$C=c\ln2$, $a=-\ln(1-\epsilon)$, and $r=\lceil C/(2a)\rceil$.
For every integer $k\ge1$, a randomized two-party protocol on
$\mu^{\otimes k}$, with worst-case communication $B$ bits and output
determined by its transcript and coins, has all-coordinate success $s$
satisfying
\begin{equation}
 \ln s\le\frac{B\ln2}{r}-\frac{kC}{4r}+\frac{k\ln2}{r^2}.
 \label{dpt:eq:communication}
\end{equation}
In particular, $B\le kc/8$ implies $s\le(1-\epsilon)^{k/8}$,
with no restriction on the number of rounds.
\end{theorem}

\emph{Proof sketch.} The full proof appears in Appendix~\ref{dpt:app:proof}. A central obstacle in proving direct-product theorems is that a $B$-bit communication transcript can correlate the $k$ coordinates within Alice's input $X \in \mathcal{X}^k$ and within Bob's input $Y \in \mathcal{Y}^k$, preventing a naive multiplication of per-coordinate conditional success probabilities. The JKN proof overcomes this by conditioning on success on previously selected coordinates and bounding the conditional success probability on the next selected coordinate \cite{jain2007subdistribution}. Here we use $\mathcal{H}_r$ to bound all-coordinate success globally, without coordinate extraction. 

For a single coordinate and a fixed candidate output $z$, we view Alice's input $x \in \mathcal{X}$ as the history, and write $E_z(x) = \{y \in \mathcal{Y} : (x, y, z) \in f\}$ for the set of compatible Bob inputs. If $r$ independent copies of Alice's input $X_1, \dots, X_r \sim \mu_A$ are to be simultaneously satisfied by a large common set of Bob's inputs $B_r = \bigcap_{i=1}^r E_z(X_i)$, they must share a probability distribution $q$ supported on $B_r$ with bounded density ratio $q \le e^\tau \mu_B$. On the domain $\mathcal T=\{x:\mu_B(E_z(x))\ge e^{-\tau}\}$, taking such density-capped measures $q$ as the shared action with score $g_x(q)=-q(\mathcal Y\setminus E_z(x))$ in~\eqref{framework:def:shared-deficit}, the zero-deficit event $W_r(0)$ is equivalent to the common intersection $B_r$ having mass $\mu_B(B_r) \ge e^{-\tau}$. Thus $\mathcal{H}_r$ directly bounds the probability that $r$ random rows share a large common column set. For a fixed transcript rectangle with conditional success $s$ and density ratio at most $e^L$, testing an $r \times r$ grid of whole input blocks gives a grid-success probability at least $s^{r^2}$ by Jensen's inequality, while the change of measure back to the uncorrelated replica law pays for only $r$ copies ($e^{rL}$)---allowing the grid moment to factor cleanly across all $k$ coordinates.

For $0<\delta<1/6$ and $c>48/(\delta\epsilon)$, the same bound gives
$s<(1-\epsilon/2)^{(1-\delta)k}$ already at budget
$B\le(\delta/16)kc$. Appendix~\ref{dpt:app:proof} gives the budget calculation
and the corresponding subdistribution bound. The latter recovers
\cite[Theorem~5.1]{jain2007subdistribution}, whose budget is
$(\delta\epsilon/16)kc$.
Here the source exponent controls a grid moment. The learning
applications below use it to bound compatible mass.

\section{Two Memory Questions for Protective Updates}

Why do these two questions about protective updates matter for continual learning and post-training? Existing methods retain different information about past tasks. Methods such as EWC \cite{kirkpatrick2017} store diagonal Fisher penalties around the checkpoint $W_0$, and a diagonal-only summary cannot distinguish the equal-diagonal histories with different required compensation directions in Section~\ref{prior:sec:continual}; conversely, replay buffers and full-hessian methods \cite{gem,evron2023} store raw examples or full quadratic matrices without accounting for the rank and norm constraints of the update itself. In modern adaptation paradigms---such as LoRA \cite{hu2021}, which restricts updates to rank $r \ll \min(m, n)$, or ROME \cite{meng2022}, which applies a rank-one equality-constrained edit---the learner only ever executes constrained updates, making the rank and norm constraints central to the memory question. Understanding the exact bit complexity of selecting such updates reveals when parameter compression can exploit low update rank (Section~3.1) and when unknown future queries or individual-task guarantees force an unavoidable memory overhead (Sections~3.2--3.3).

To apply our shared-response converse (Theorem~\ref{framework:thm:source-mass} and Lemma~\ref{framework:lem:information}) to regression updates, we repeatedly reduce update success to recovering a hidden Haar-random orthonormal frame $U \in \mathbb{R}^{D \times t}$. Evaluating $\mathcal{H}_n$ under a quadratic score yields the following core geometric bound (proved via subgaussian quadratic-form linearization and conditional spherical caps in Appendix~\ref{parameter:sec:caps}), which drives the lower bounds in Theorems~\ref{polylog:thm:full}, \ref{relaxation:thm:window}, and~\ref{selectedtask:thm:separation}.

\begin{lemma}[Shared-response exponents for Haar frames; proof in Appendix~\ref{parameter:sec:caps}]\label{paired:hr:lem:cap}Let $\mu$ be the Haar law, namely the uniform rotation-invariant law, of an ordered orthonormal $t$-frame $U \in \mathbb{R}^{D \times t}$ ($D \ge t$); the columns of $U$ are $t$ orthonormal vectors. For the quadratic score $g_U(C) = 2\langle U, C \rangle - \|C\|_F^2$ over candidate approximations $C \in \mathbb{R}^{D \times t}$ to $U$, we have $V(U) = t$ and $V(U) - g_U(C) = \|U - C\|_F^2$.\begin{enumerate}    \item Constant-correlation regime: Put $\psi(z) = z - 1 - \ln z$. If $0 < \eta < 1$ and $z = n\eta(D - t + 1)/D > 1$, then \begin{equation}
 \mathcal H_n(t(1-\eta);\mu)
 \ge \frac{Dt}{2n}\psi(z).
 \label{paired:hr:eq:mixture-tail}
\end{equation} In particular, for an ambient dimension $d$ with $D - t + 1 \ge d/2$ and $D \le d$, choosing tuple order $n = \lceil 8/\eta \rceil$ gives    \refstepcounter{equation}\label{eq:frame-coarse-main}$\mathcal{H}_n(t(1-\eta); \mu) \ge \frac{dt\eta}{16}$~\eqref{eq:frame-coarse-main}.    \item Fine-accuracy regime: If $1 \le t \le D/2$ and $0 < e < 1/(2\sqrt{2})$, the two-history exponent at squared Frobenius error $te^2$ satisfies    \begin{equation}\label{parameter:eq:frame-profile}    \mathcal{H}_2(te^2; \mu) \ge \frac{t(D - t)}{4} \ln \frac{1}{2\sqrt{2}e} - \frac{t}{2}\ln 2.    \end{equation}\end{enumerate}
Here $te^2$ is the allowed squared Frobenius error of one response.

\end{lemma}

\label{polylog:sec:main}

\subsection{Fine accuracy: retaining useful directions}
\label{parameter:sec:regression}
Fix a public checkpoint $W_0\in\mathbb R^{m\times n}$. Each of the $K$
old tasks is a distribution of $(X,Y)$ satisfying
\refstepcounter{equation}\label{parameter:eq:energy}$\mathbb E\|X\|^2\le2, \mathbb E\|W_0X-Y\|^2\le1$~\eqref{parameter:eq:energy}.
Write $C_i=\mathbb E[XX^\top]$ and
$G_i=\mathbb E[(W_0X-Y)X^\top]$ for task $i$. For an update matrix $H$, which changes the checkpoint to $W_0+H$, its loss increment is
\begin{equation}
 f_i(H)=\langle G_i,H\rangle+
                  \tfrac12\operatorname{tr}(HC_iH^\top).
 \label{parameter:eq:increment}
\end{equation}
A later query reveals unit
vectors $x\in\mathbb R^n$ and $p\in\mathbb R^m$, and promises an update
$H_*$ with
\begin{equation}
 \operatorname{rank}(H_*)\le r,\quad \|H_*\|_{\mathrm F}\le R,\quad H_*x=p,\quad f_i(H_*)\le0\;(1\le i\le K).
 \label{parameter:eq:promise}
\end{equation}
Under Section~\ref{selected:sec:framework}'s retained-state convention,
the decoder must, with probability at least $1-\beta$ for each fixed
history and promised query,
return an update of rank at most $r$ and Frobenius norm at most $R$
satisfying
\begin{equation}
 \tfrac12\|Hx-p\|^2\le\xi,\quad \max_{i\le K}f_i(H)\le\epsilon.
 \label{parameter:eq:success}
\end{equation}
Let $B_{\mathrm{full}}(K,n,m,r;\epsilon,\xi,R,\beta)$ be the least such
register size. Logarithms in bit counts and relative entropies are base two.

For one old task, the rate has a covariance term and a response-rank
term.
\begin{theorem}[The complete regression class at general rank]
\label{polylog:thm:full}\label{main:thm:regression}
Fix $0<\beta<1/2$, and let $N_\beta$ be a sufficiently large constant
depending only on $\beta$, as specified in
\eqref{middle:eq:comparable-thresholds}. Suppose
$K=1, \xi=0, R=\sqrt3, n\ge N_\beta, 1\le r\le m\le n, 0<\epsilon\le2^{-28}$.
Define
\begin{equation}
 F_C=n^2\log_2\left(1+\frac1{n\epsilon}\right),\quad F_R=nr\log_2\left(1+\frac1{r\epsilon^2}\right),\quad \mathcal L=\log_2(2/\epsilon).
 \label{polylog:eq:scales}
\end{equation}
There are an absolute constant $C$ and a constant $c_\beta>0$ such that
\begin{equation}
 c_\beta(F_C+F_R)
 \le B_{\mathrm{full}}(1,n,m,r;\epsilon,0,\sqrt3,\beta)
 \le C\mathcal L^3(F_C+F_R).
 \label{polylog:eq:rate}
\end{equation}
The cutoff $2^{-28}$ ensures that the recovery bounds in
Appendix~\ref{selected:sec:lower} apply.
The lower bound permits arbitrary joint randomized messages. The upper
bound is deterministic: for every fixed history and every promised unit
query $(x,p)$, it returns $Hx=p$, $\operatorname{rank}H\le r$,
$\|H\|_{\mathrm F}\le\sqrt3$, and $f(H)\le\epsilon$.
\end{theorem}

To see how much we save by retaining useful response directions, compare our code with a standard coefficient code that approximates $C=C_1$ and $G=G_1$ uniformly over the rank-$r$, radius-$R$ feasible set (analyzed via Schatten-class metric entropy in Appendix~\ref{selected:sec:regression-benchmarks}). In the regime $m = n \ge \epsilon^{-2}$ and $r \asymp \epsilon^{-a}$ ($0 < a < 2$), this coefficient construction has a bound of order $n\sqrt{r}/\epsilon$ bits. By contrast, our upper bound in~\eqref{polylog:eq:code-rate} requires only $O((n/\epsilon+nr)\mathcal L^3)=o(n\sqrt r/\epsilon)$ bits: the ratio of these bounds is $O((\epsilon^{a/2}+\epsilon^{1-a/2})\mathcal L^3)$, which tends to zero for every $0<a<2$. The coefficient encoder spends bits approximating the gradient uniformly over the rank-$r$ feasible set, whereas our code uses the common response space to meet the same protective guarantee.

\emph{Proof sketch of Theorem~\ref{polylog:thm:full}.} For the lower bound (Appendix~\ref{selected:sec:lower}), we construct two families of valid regression histories where any successful update is forced to align with hidden orthonormal frames, allowing us to apply our Haar-frame source exponent bounds (Lemma~\ref{paired:hr:lem:cap}) and Theorem~\ref{framework:thm:source-mass}.

For the covariance term $F_C$, we plant a hidden row-isometry inside the input covariance, with $G=0$, so each coordinate query admits a zero-loss rank-one oracle. Running the decoder on coordinate queries from the same retained message allows us to recover a hidden frame from the successful responses. The two-history small-ball exponent $\mathcal H_2$ controls fine accuracy, while the constant-correlation exponent $\mathcal H_n$ controls coarser accuracy.

For the rank-dependent term $F_R$, using a single fixed query and completing the square on the loss increment forces any successful rank-$r$ response to approximate a hidden $q$-row normalized frame within squared error $O(\epsilon\sqrt q)$. Applying $\mathcal H_2$ with $q$ of order $\min\{r,\epsilon^{-2}\}$ gives this term.

For the upper bound (Appendices~\ref{middle:sec:duality}--\ref{polylog:sec:proof}), same-rank norm duality lets us compare the full and restricted output spaces uniformly over the norm multiplier. For $2\le r\le\epsilon^{-2}$, we retain the leading $O(\epsilon^{-1})$ eigenvalues of $C$ to obtain a covariance $C_h$ of rank $h$. Let $t=\alpha+z$, where $\alpha=\Theta(\epsilon)$ is the regularization parameter and $z\ge0$ is the norm multiplier. Before imposing the exact query, the quadratic form of $A_t=G(C_h+tI)^{-1}G^\top$ at a unit output direction is twice the best penalized improvement in that direction.

As $t$ varies, eigenvalues can cross at the rank cutoff. We choose $L=O(r+\epsilon^{-1})$, capped at $m$, so that every eigenvalue beyond the first $L$ is at most $\epsilon/256$, and it suffices to preserve the sum of the largest $L$ eigenvalues of $A_t$ to within $\epsilon/256$ for every $t\ge\alpha$ (Equations~\eqref{polylog:eq:query-trace} and~\eqref{polylog:eq:uniform-trace-tail}). Multiplying $A_t$ by $t$ separates a fixed matrix from a positive perturbation supported on a fixed space of dimension at most $h$. When $L<m$, Lemma~\ref{polylog:lem:fixed-tail} uses dyadic Neumann series expansions to construct a single query- and multiplier-blind output subspace $U$ of dimension $\tilde O(r+\epsilon^{-1})$ with this property. For $L=m$ we take $U=\mathbb R^m$. For every promised query $(x,p)$, the space $U+\operatorname{span}\{p\}$ then contains the range of a legal response with old-loss increment at most $\epsilon/64$. Quantizing the frame of $U$, the projected gradient, and the original coefficients completes the finite code. The detailed outline and the full proofs are in Appendix~\ref{polylog:sec:all-proofs}.

\subsection{A tolerance window and the timing of the query}
\label{paired:sec:critical}

Theorem~\ref{polylog:thm:full} addressed the worst-case complete regression class at fine accuracy $\epsilon \to 0$. In practice, however, multi-output models often observe different outputs on distinct input subpopulations, and we only require \emph{regret}---the difference between the old-loss increment of the chosen update and that of the optimal full-history legal update---to remain within a moderate tolerance $\epsilon$. Does the time at which the new task is revealed---before versus after history compression---change the fundamental memory scaling?

To isolate this effect, consider an even number $m = 2k$ of partially observed outputs, with $k$ denoting half the output dimension for the paired lower-bound construction, and $d+1$ inputs, where the first input coordinate is the queried direction and the remaining $d$ coordinates serve as compensation directions. Output $i$ has conditional input covariance $\Sigma_i = \begin{pmatrix} 1 & a_i^\top \\ a_i & I_d \end{pmatrix}$ with association vector $\|a_i\| \le c < 1$, stacked into $A \in \mathbb{R}^{m \times d}$, and historical gradient $[0, F]$ with $\|F\|_F \le \Gamma = 3c/2$. Both $A$ and $F$ are private history. When a unit query $p \in \mathbb{R}^m$ fixes the first column of the update $H = [p, -W]$, the old-loss increment becomes a quadratic form in the compensation block $W \in \mathbb{R}^{m \times d}$:
\begin{equation}
 q_{A,F}([p,-W])=\tfrac12+\tfrac12\|W\|_{\mathrm F}^2
                  -\langle T_p,W\rangle,
 \qquad T_p=F+\operatorname{diag}(p)A.
 \label{relaxation:eq:target}
\end{equation}

Because the association part of the target $\operatorname{diag}(p)A$ has squared Frobenius norm $\sum_i p_i^2 \|a_i\|^2 \le c^2$, compensating for the associations alone can reduce the loss by at most $c^2/2$. Thus, $\epsilon = c^2/2$ is the natural critical tolerance: near that tolerance, the gradient--association interaction determines how much more information the learner must retain.

Legal updates have $\operatorname{rank}[p,W]\le r$ and
$\|W\|_{\mathrm F}\le\sqrt8$, equivalently $\|H\|_{\mathrm F}\le3$.
The full-history comparator minimizes this increment over the legal set.
Using the retained-state convention of Section~\ref{selected:sec:framework},
require regret at most $\varepsilon$ with probability at least $1-\delta$.
Denote the minimum worst-case
length by $B_r^{\mathrm{after}}$, and the cost when $p$ is revealed before
encoding by $B_r^{\mathrm{before}}$.
Appendix~\ref{paired:sec:proof} gives \hyperref[paired:sec:finite-regression]{finite regression realizations} and the \hyperref[paired:sec:anchored-oracle]{exact oracle}.

\begin{theorem}[The bounded-association tolerance window]
\label{relaxation:thm:window}
Fix $0<c<1$ and $0<\delta\le1/4$. For $d\ge4$, $2\le k\le d$,
$2\le r\le\min\{2k,d+1\}$, and $t=\min\{r-1,k,d\}$, the preceding
class satisfies, uniformly over these parameters,
\begin{align}
 B_r^{\mathrm{after}}\!\left(\frac{c^2(1-\kappa)}2,\delta\right)
 &=\Theta_\delta(kd\kappa+d\sqrt{kt}),
 &&0\le\kappa\le\tfrac14,\nonumber\\
 B_r^{\mathrm{after}}\!\left(\frac{c^2(1+\Delta)}2,\delta\right)
 &=\Theta_\delta\!\left(d\min\{\sqrt{kt},t/\Delta\}\right),
 &&0<\Delta\le\tfrac14.
 \label{relaxation:eq:window}
\end{align}
Throughout this window,
$B_r^{\mathrm{before}}=\Theta_\delta(t(k+d))$.
\end{theorem}

When $k \asymp d \asymp N$ and the rank $r$ (hence $t = \min\{r-1, k, d\}$) is fixed, revealing the query $p$ \emph{before} compression allows the encoder to compute and quantize an optimal compensation block $\mathcal{A}_{p,r}(T_p)$ in $B_r^{\text{before}} = \Theta_\delta(t(k+d)) = \Theta(N)$ bits (Lemma~\ref{paired:lem:known-window}). When $p$ is revealed \emph{after} compression, however, the memory at the center $\epsilon = c^2/2$ jumps to $B_r^{\text{after}} = \Theta_\delta(d\sqrt{kt}) = \Theta(N^{3/2})$ bits:

\emph{Proof sketch of Theorem~\ref{relaxation:thm:window}.} It is natural to let the encoder store the top-$t$ singular directions of the historical gradient $F$, but a later query can amplify gradient directions that were individually weak. This amplification is what drives the lower bound. In the fixed-rank regime above, we take $N=\lfloor k/2\rfloor$ pairs of rows with opposite association vectors in each pair. We choose the $N$ association directions to form a Haar orthonormal frame, spread $\|F\|_F=\Gamma$ uniformly across the pairs, and let the query concentrate on a group of $t$ pairs. The cross term between $F$ and $\operatorname{diag}(p)A$ boosts the oracle's captured energy by order $c\Gamma\sqrt{t/N}\asymp c^2\sqrt{t/N}$. At the center of the window, matching this gain forces the response to correlate with the hidden frame on the queried group. More precisely, the response determines an estimate of the frame with squared Frobenius error at most $t(1-\eta_N)$, where $\eta_N\asymp\sqrt{t/N}$ by~\eqref{paired:hr:eq:block-threshold}. Conditional on the earlier groups, this frame is still Haar in the remaining directions, so Lemmas~\ref{framework:lem:information} and~\ref{paired:hr:lem:cap} charge $\Omega_\delta(dt\sqrt{t/N})$ bits for this group. The conditional chain rule sums these charges over $\Theta(N/t)$ disjoint groups for the same retained message, giving $\Omega_\delta(d\sqrt{kt})$ bits. Appendix~\ref{paired:subsec:rank-lower} optimizes $N$ and combines this argument with the known-query bound to obtain both branches of~\eqref{relaxation:eq:window}.

\emph{Achievability without logarithmic factors (Appendices~\ref{relaxation:subsec:decoder}--\ref{relaxation:subsec:conclusion}).} A naive net over all retained subspaces would multiply the rate by $\log(N)$. To eliminate all log factors, Lemma~\ref{relaxation:lem:code} uses a coding parameter $\lambda>0$ to leave a reserve of $c^2\lambda$ in the bound on twice the regret and combines three ideas: (i) a public random projection $P_0$ of dimension $\propto d(\kappa + 4\lambda)_+$ captures baseline association energy (while any shortfall $\| \operatorname{diag}(p)A \|_F^2 < c^2$ automatically contributes to our loss reserve); (ii) the remaining spectrum of $F$ is split into dyadic bands around scale $\tau \asymp c\sqrt{\lambda/r}$, retaining all strong directions and sampling a random subspace within each middle band; and (iii) the retained frame is quantized using a randomly rotated block-precision net (Lemma~\ref{paired:lf:lem:rotated-net}) with finer rounding on stronger bands (rounding error $\eta_j \propto 2^{-2j}$ on band $j$). Public Haar rotation spreads quantization leakage across orthogonal directions. The resulting variance bound ensures that, with high probability, the increase in loss from the cross term fits within the reserve. The decoder solves a certified pessimistic objective (Equation~\eqref{relaxation:eq:certified-comparison}) to control regret. At the center of the window, the code costs $O_\delta(r(k+d)/\lambda+kd\lambda)$ bits by~\eqref{relaxation:eq:code-cost}, and for sufficiently large $k$ we choose $\lambda=\sqrt{r/k}$ to balance the two terms at order $N^{3/2}$ in the fixed-rank regime above.

\subsection{Sharing, geometry, and the protection criterion}

Beyond query timing, three structural features of a continual learning problem determine how much historical information must be kept:

When all $m$ outputs share a single association direction $A = c \mathbf{1}_m v^\top$ (uniform $v \in S^{d-1}$, $d\ge2$) and $F = 0$, Theorem~\ref{framework:thm:compact-cover} yields an exact, dimension-$m$-free memory law for $0<\epsilon<c^2/2$ and success probability $s\in(0,1)$: success requires a unit vector $z$ in the spherical cap $\langle v, z \rangle \ge \theta = \sqrt{1 - 2\epsilon/c^2}$, so $\mathcal{H}_\infty(1-\theta) = -\ln \Pr\{\langle V, z \rangle \ge \theta\}$ and $B_s = \mathcal{H}_\infty(1-\theta)/\ln 2 + O_s(1)$ (Proposition~\ref{achiev:prop:shared-direction}). More generally, when $F$ is arbitrary and $A$ contains at most $g$ distinct private association rows (with unknown group memberships), one might still worry that storing gradient interactions across all $m = 2k$ outputs requires $\Theta(d\sqrt{kt})$ bits. Theorem~\ref{relaxation:thm:groups} shows this is not the case. The code encodes the associations once per distinct row and omits weak gradient coefficients. This gives the following memory bound.

\begin{theorem}[Memory with shared association rows]
\label{relaxation:thm:groups}
Under Theorem~\ref{relaxation:thm:window}'s assumptions, restrict the class
to at most $g$ distinct association rows, $1\le g\le2k$, and keep $F$
arbitrary within its original bound. At $\varepsilon=c^2/2$,
\begin{equation}
 B_{\le g}^{\mathrm{after}}
 =\Theta_\delta\!\left(t(k+d)+d\sqrt{g\min\{t,g\}}\right),
 \qquad B_{\le g}^{\mathrm{before}}=\Theta_\delta(t(k+d)).
 \label{relaxation:eq:groups}
\end{equation}
\end{theorem}

At fixed rank in balanced dimensions the cost is $\Theta(N\sqrt g)$,
interpolating between linear and $N^{3/2}$ memory.
Appendix~\ref{relaxation:sec:groups-proof} handles private memberships
and gives the general exponent interpolation.

In our baseline model, the free-block quadratic penalty is isotropic ($Q_i = I_d$). What happens when each output $i$ has its own metric $Q_i \succ 0$ in the loss $\frac{1}{2}\sum_i w_i^\top Q_i w_i - \langle F + \operatorname{diag}(p)A, W \rangle$, where $w_i^\top$ is row $i$ of $W$?

(1) For complete-output regression with one common covariance $\Sigma=\left(\begin{smallmatrix}\alpha&a^\top\\a&Q\end{smallmatrix}\right)$ satisfying Theorem~\ref{geometry:thm:shared}'s bounds, including $q_-I\preceq Q\preceq q_+I$ for fixed public constants $0<q_-\le1\le q_+$ (even when $Q$ and $a$ are private), a single $O(r)$-dimensional subspace of the original input space reduces the memory all the way down to the known-query rate $\Theta_{\delta,q_-,q_+}(t(k+d))$ throughout $3c^2/8\le\epsilon\le5c^2/8$.

(2) If private row metrics satisfy $\|Q_i - I\|_{\text{op}} \le \eta \le 1/64$, the cost at the original tolerance $c^2/2$ becomes $\Theta_\delta(kd\eta + d\sqrt{kt})$ (Theorem~\ref{geometry:thm:perturbation}), because even a scalar shift $Q_i = (1-\eta)I$ reduces the equivalent isotropic tolerance to $(1-\eta)c^2/2$.

(3) Most strikingly, private metric orientations alone can force quadratic memory (Proposition~\ref{geometry:thm:orientation}). In our rank-$2$ family, the associations $A$, gradient $F$, eigenvalues of each $Q_i$, and maximum association-only gain $c^2/2$ are all fixed and public. Each $Q_i$ has eigenvalues in $\{1,1001\}$, but each output $j\ge3$ has a private high-curvature direction $h_j$. On query $j$, a low-loss compensation row must correlate with the private component of $h_j$. Supporting these queries costs $\Theta_\delta(kd)$ bits.

\label{selectedtask:sec:aggregation}
Continual learning methods also differ in how they combine constraints from past tasks. GEM uses a separate gradient constraint for each past task, whereas A-GEM uses one constraint based on an average episodic-memory gradient \cite{gem,agem}. In our regression model, we compare individual and average protection under the same rank, radius, and new-task fit constraints. Let the promise be an exactly fitting update with nonpositive increment in the loss being protected, and allow new-task error $\|Hx-p\|^2/2\le\xi$. Under per-task feature and residual energy bounds $\mathbb E_i\|X\|^2\le T$ and $\mathbb E_i\|W_0X-Y\|^2\le S$, mixture linearity gives
$B_{\rm average}^{T,S}(K;\epsilon)=B_{\rm one}^{T,S}(\epsilon), B_{\rm sum}^{T,S}(K;\epsilon)=B_{\rm one}^{T,S}(\epsilon/K)$.
The mixture and repeated-task reductions are proved in Appendix~\ref{selectedtask:sec:proof}. Individual protection behaves completely differently:

\begin{theorem}[Individual versus average protection]
\label{selectedtask:thm:separation}\label{main:thm:protection}
There is an absolute $\gamma>0$ such that, for all sufficiently
large $n$, all $1\le r\le m\le n$, and all
$1\le K\le\exp(\gamma n)$, the complete regression class with
$\mathbb E_i\|X\|^2\le2$ and
$\mathbb E_i\|W_0X-Y\|^2\le1$ satisfies
\begin{equation}
 B_{\rm individual}=\Theta(Kn),\qquad
 B_{\rm average}=\Theta(n)
 \label{selectedtask:eq:separation}
\end{equation}
at $R=\sqrt2$, $\epsilon=201/20000$, $\xi=1/20000$, and $\beta=1/3$.
The constants do not depend on $K,n,m,r$. The upper bounds are
deterministic; the lower bounds allow arbitrary joint randomized
messages.
\end{theorem}

The intuition behind this $\Theta(Kn)$ vs. $\Theta(n)$ separation is geometric: in our hard construction, task $j$ has a private vector $v_j \in S^{d-1}$ coupled to a public key $u_j$. When query $i$ arrives and $K\ge4$, an update that ignores $v_i$ damages task $i$, but simultaneously improves the loss on the remaining $K-1$ tasks enough that the average loss increment across all $K$ tasks is nonpositive. Requiring $\max_{j \le K} f_j(H) \le \epsilon$ forbids this cross-task compensation and forces the decoder, on query $i$, to produce a direction correlated with $v_i$. The tolerances in Theorem~\ref{selectedtask:thm:separation} give first-coordinate lower bounds $99/100$ on the new query and $-1/100$ on the queried old example. With the norm bound, these force a large score against the requested private direction; Theorem~\ref{framework:thm:source-mass} charges each independent direction.

\section{Prediction and the precision of a retained record}\label{submission:sec:prediction}
\label{signal:sec:main}

We now show that the exact same shared-response framework can also answer a central question in statistical learning and privacy: when must a classifier memorize its training data to achieve near-optimal test accuracy?

Here, the history is a database $X = (X_1, \dots, X_k)$ of $k$ independent records, and the query $Z$ is a noisy observation generated from a randomly chosen record $X_J$ ($J \sim \operatorname{Unif}([k])$). An encoder compresses $X$ into a state $M$ before seeing $Z$, and the decoder predicts $\hat{J}(M, R, Z)$, where $R$ denotes independent public coins, with success probability $S = \Pr\{\hat{J} = J\}$. Just as protective regression required identifying which histories can share an update matrix, near-Bayes prediction requires identifying which candidate records $x$ can share a decoder decision region $A_j = \{z : \hat{J}(m,r,z) = j\}$ for a fixed message $m$ and public seed $r$.

\subsection{The experiment and the decision-region argument}
\label{signal:sec:model}
We use the nearest-of-$k$ experiment of
\cite[Definition~4.2, arXiv version~2]{brown2021}, with $k\ge2$ and
$0<\rho<1$. Write $u_+=\max\{u,0\}$, and let
$h_2(u)=-u\log_2u-(1-u)\log_2(1-u)$ denote binary entropy in bits.
\begin{definition}[Nearest-of-$k$ experiment]
\label{a3:def:experiment}
Let $X=(X_1,\ldots,X_k)$ consist of independent uniform points of
$\{-1,1\}^d$. An encoder observes $X$ and independent public coins $R$
and produces a possibly randomized message $M$. Independently, choose
$J$ uniformly from $\{1,\ldots,k\}$.
Conditional on $X_J$, generate $Z$ independently across coordinates with
$\Pr\{Z_i=X_{J,i}\mid X_J\}=\frac{1+\rho}{2}$.
The decoder observes $(M,R,Z)$ and predicts $J$. Its success probability is
$S=\Pr\{\widehat J=J\}$, and $S_*$ denotes the optimal success when the
decoder also has the full $X$. For $\epsilon\ge0$, a protocol is
$\epsilon$-suboptimal if
$S\ge S_*-\epsilon$.
\end{definition}

Write $I_{\min}(S)$ and $B_{\min}(S)$ for the least information
$I(X;M\mid R)$ and fixed register width achieving success at least $S$,
where $R$ denotes independent public coins. Exposing decoder coins as
an independent seed unused by the encoder makes decision regions
deterministic without changing either cost or success.

Let $Q$ be uniform on the cube and let $P_x$ denote the query law
given the true string $x$. Set $\theta=\operatorname{atanh}\rho$.
Write $\Phi$ for the standard normal distribution function.
Natural logarithms are used for likelihood ratios. In particular,
\begin{equation}
 L_x(z)=\frac{P_x(z)}{Q(z)}
       =\prod_{i=1}^d(1+\rho x_i z_i),\qquad
 \ln L_x(z)=\frac d2\ln(1-\rho^2)+\theta\langle x,z\rangle .
 \label{signal:eq:likelihood}
\end{equation}

\begin{conjecture}[Brown, Bun, Feldman, Smith, and Talwar \cite{brown2021}]
Writing the independent public coins $R$ explicitly, there is a concave function $\psi:[0,1]\to[0,1]$ with $\psi(\epsilon)\to0$ as $\epsilon\to0$ such that, for each fixed $a>1$, $k\to\infty$, and $d\ge k^{1/10}$ with
$\rho^2d=2\ln(ak)-\ln\ln k$,
every $\epsilon$-suboptimal nearest-of-$k$ protocol satisfies
\[
 I(X;M\mid R)\ge(1-\psi(\epsilon)-o(1))kd.
\]
\end{conjecture}

At the critical signal $\rho^2d=2\ln(ak)-\ln\ln k$, Corollary~\ref{a3:thm:critical} gives $S_*=1/2+o(1)$ for every fixed $a>1$. Since $2\ln a-\ln\ln k=o(\sqrt{\ln k})$, the parameter $z$ in Theorem~\ref{signal:thm:window} tends to zero. The resulting optimal error tends to $1/2$, which differs from the limit in Proposition~4.6 of \hyperlink{cite.brown2021}{BBFST} (arXiv v2). Appendix~\ref{signal:fb:sec:window} illustrates the slow convergence to $1/2$. Measured against $S_* = 1/2 + o(1)$, achieving $S \ge S_* - \epsilon$ requires retaining at least $((1 - 2\epsilon)_+ - o(1))kd$ bits of information, establishing $\psi(\epsilon) = \min\{2\epsilon, 1\}$ in [BBFST21, Conjecture 4.1].

In \cite[Lemmas~4.12 and~4.14]{brown2021}, their argument applies Fano's inequality to lower-bound the index information $I(J; M, Z \mid R) \ge S \log_2 k - 1$, and then applies the strong data-processing inequality (SDPI) to each record $X_j$ and averages over $j$ to bound $I(J; M, Z \mid R) \le \frac{\rho^2}{k} I(X; M \mid R)$. At the critical signal scale $\rho^2d=2\ln(ak)-\ln\ln k$, this Fano--SDPI argument gives $I(X;M\mid R)\ge(\frac{S}{2\ln2}-o(1))kd$, or about $0.36kd$ bits near optimal success. A decision region $A_j\subseteq\{-1,1\}^d$ must capture mass under the true query law $P_x$ while keeping its reference mass $Q(A_j)$ small, so the memory cost depends on the geometry of the entire region. Yet the Fano--SDPI chain charges for the $\log_2 k$ bits needed to identify $J$ and applies the SDPI to each record without using this geometry.

\emph{Proof outline for Theorem~\ref{signal:thm:window} and Corollary~\ref{a3:thm:critical}.} Fix a message, public seed, and label, let $A$ be the decision region on which that label is returned, let $\mu$ be the record prior and $\mathcal T$ its typical domain, and consider the compatible set $E=\mathcal T\cap\{x:P_x(A)\ge s\}$ of typical records that place query probability at least $s$ on $A$, where $s\in(0,1]$ is a success threshold. To bound $\mu(E)$, we use normalized densities $f$ with respect to $Q$ as actions and the log-likelihood score $g_x(f)=\mathbb E_{P_x}\ln f$, with value $V(x)=D(P_x\Vert Q)$. The shared-response deficit is then the mutual information $I_\lambda(X;Z)$ between a mixture's record and its noisy query. 

When $\mu(E)>0$, we draw $x$ from $\mu$ conditioned on $E$ and let $f$ be the density of the resulting query law with respect to $Q$. Since this law assigns mass at least $s$ to $A$, its density is at least $s/(2Q(A))$ on a subset of $A$ carrying at least half that mass. Concentration then gives a common lower bound on $g_x(f)$ for a subset of $E$ of relative prior mass at least $s/4$ (Lemma~\ref{prediction:lem:common-score}). This bounds the mutual information of every mixture on that subset, and hence the number of well-separated records it can contain. A maximal separated set covers the subset by affinity balls, so a bound on the prior mass of one such ball gives a bound on $\mu(E)$ (Lemma~\ref{prediction:lem:affinity-profile}, Appendix~\ref{signal:sec:proofs}).

In the binary capacity window, take $\mathcal T$ to be the whole cube and $s=1/\ln k$, and call a region small if $Q(A)\le(\ln k)/k$. Suppose each small region has compatible mass at most $2^{-a}$, and let $p$ be the expected fraction of records compatible with their own small regions. Splitting at a threshold on the log-likelihood ratio gives the ceiling $U=u+o(1)$ on success for one such record, where $u$ is the leading full-data success probability. Since at most $k/\ln k$ regions are large,~\eqref{signal:eq:success-coverage} gives $S\le Up+2/\ln k$, and Lemma~\ref{framework:lem:information} gives $I(X;M\mid R)\ge kap-k$. Thus the message must cover at least an $S/u-o(1)$ fraction of the records.

A matching code stores fine-cell indices for a designated fraction of records. The cells must match the source exponent to first order in coding cost and have within-cell KL divergence $o(\sqrt{\ln k})$, so their conditional query laws preserve the leading success term $u$. The full argument and coverage calculation are given in Appendix~\ref{signal:sec:proofs}; Appendix~\ref{prediction:sec:binary} proves the uniform bounds.

\subsection{Binary records}
\label{a3:sec:critical-information}
The relevant threshold compares the information in one noisy query
with the $\ln k$ nats needed to identify its source. Write
\refstepcounter{equation}\label{signal:eq:notation}$F(t)=\ln2-h_{\rm nat}((1+t)/2), 0\le t\le1, h_{\rm nat}=(\ln2)h_2$~\eqref{signal:eq:notation},
where $h_2$ is binary entropy in bits.
The mean $D$ and variance $V$ of the true log-likelihood ratio locate this
window. For every decision region $A$ with $Q(A)\le(\ln k)/k$, records satisfying $P_x(A)\ge1/\ln k$ have prior mass at most $2^{-d+o(d)}$. Storing the designated records in full attains the resulting memory lower bound to first order.
\begin{theorem}[Uniform BSC capacity window]
\label{signal:thm:window}
\label{signal:fb:thm:window}\label{signal:fb:cor:weak-window}
Fix $\rho_0<1$ and $T_0<\infty$. Let $k\to\infty$, allow
$0<\rho\le\rho_0$, and set
\begin{equation}
 \ell=\ln k,\quad D=dF(\rho),\quad V=d(1-\rho^2)\theta^2,\quad z=\frac{D-\ell}{\sqrt V},\quad |z|\le T_0.
 \label{signal:eq:window-parameters}
\end{equation}
Put $u=\Phi(z)$ and
$\omega_\ell=(\ln\ell)^{3/2}/\sqrt\ell$.
Uniformly over these parameters,
\begin{align}
 S_*&=u+O_{\rho_0,T_0}\!\left(\frac{\ln\ell}{\sqrt\ell}\right),
 \label{signal:eq:window-bayes}\\
 \frac{I_{\min}(S)}{kd}
 &=\frac{S}{u}+O_{\rho_0,T_0}(\omega_\ell),
 \qquad 0\le S\le S_* .
 \label{signal:eq:window-information}
\end{align}
The second assertion is uniform over all feasible target successes,
including targets that depend on the parameters.
The same law holds for fixed width:
\refstepcounter{equation}\label{signal:fb:eq:window-rate}$B_{\min}(S)/(kd)=S/\Phi(z)+O_{\rho_0,T_0}(\omega_\ell)$~\eqref{signal:fb:eq:window-rate}.
Its upper remainder is $O_{\rho_0,T_0}(\ln\ell/\sqrt\ell)$,
also at exact finite-model Bayes success.

\end{theorem}
At leading order, a retained record costs $d$ bits and contributes at
most $u$ conditional success; an $S/u$ fraction is optimal. For a fixed channel, the full-data limit agrees with Theorem~8 of~\cite{zhou2017identification}. Note that in Theorem~4 of~\cite{zhou2017identification} the encoder compresses each record separately, and here we allow the encoder to compress all $k$ records jointly into a single message. Our bounds on information and register width remain uniform as $\rho\to0$, with no polynomial lower bound on $d$.
Appendix~\ref{signal:fb:sec:window} proves the uniform bounds.

\begin{corollary}[The BBFST critical-signal conjecture]
\label{a3:thm:critical}\label{main:thm:prediction}
Fix $a>1$, let $k\to\infty$, and take integer $d\ge k^{1/10}$ with
\refstepcounter{equation}\label{a3:eq:critical-signal}$\rho^2d=2\ln(ak)-\ln\ln k$~\eqref{a3:eq:critical-signal}.
Uniformly in $d$ and the protocol, $S_*=1/2+o(1)$ and there is
$e_k\to0$ such that
\begin{align}
 I(X;M\mid R)&\ge(2S-e_k)kd,
 \label{a3:eq:information-success}
 \\
 I(X;M\mid R)&\ge\bigl((1-2\epsilon)_+-o(1)\bigr)kd,
 \label{a3:eq:information-excess}
 \\
 \inf_{S\ge S_*-\epsilon} I(X;M\mid R)
 &=\bigl((1-2\epsilon)_++o(1)\bigr)kd.
 \label{a3:eq:matched-information}
\end{align}
The second bound applies to every $\epsilon$-suboptimal protocol;
the equality holds for each fixed $\epsilon\in[0,1/2]$.
The remainders are uniform for $a$ in a fixed compact subset of
$(1,\infty)$.
\end{corollary}
\begin{proof}
Here $D=\rho^2d/2+O((\ln k)^2/d)$ and
$V=\rho^2d+O((\ln k)^2/d)$, so $z\to0$ uniformly and $u\to1/2$.
Apply Theorem~\ref{signal:thm:window}, including its endpoint code.
\end{proof}

Since near-Bayes prediction requires retaining $(1-o(1))kd$ bits of mutual information in the weak critical window, it is natural to ask whether this also permits reconstruction of the raw training records. Appendix~\ref{signal:sec:extraction} proves a sharp operational dichotomy: near-Bayes predictors admit subexponential candidate lists covering almost all records, but raw-record reconstruction can have vanishing success even at any fixed Hamming accuracy better than random guessing. The binary population reduction in Theorem~\ref{a3:thm:population} further shows that, for the uniform mixture of \cite{brown2021} at its critical signal scale, near-optimal learning retains nearly all singleton conditional entropy. The Gaussian analogue below measures the additional precision cost.

\subsection{Gaussian records and population learning}
\label{gaussian:sec:main}

For binary records, per-record memory saturates at the entropy of a uniform binary record, $d$ bits. When records are continuous, $X_j\sim\mathcal N(0,I_d)$, and the query is $Z=\rho X_J+\sqrt{1-\rho^2}G$ with independent standard Gaussian noise $G$, exact storage takes infinite bits. The memory cost therefore depends on the quantization precision required in the critical signal regime. Theorem~\ref{gaussian:thm:critical} in Appendix~\ref{gaussian:app:identification} shows that, for $d\ge k^{1/10}$ and $\rho^2d=2\ln k+\tau_k\sqrt{\ln k}$ with bounded $\tau_k$, near-Bayes prediction requires and can attain $(1/4+o(1))kd\log_2\ln k$ bits. In the equivalent model where the record and query are noisy observations of the same hidden Gaussian center, the same leading cost holds for total information, information conditional on the centers, and fixed register width. The appendix gives the full model, the memory--success tradeoff, and the precision argument.

\label{gaussian:sec:population-main}
For Gaussian population learning with $n$ classes sampled uniformly $n$ times, the leading cost is driven by singleton observations. In the corresponding window $d\ge n^{1/10}$ and $\rho^2d=2\ln n+\tau_n\sqrt{\ln n}$ with bounded $\tau_n$, Theorem~\ref{gaussian:thm:population} in Appendix~\ref{a3:sec:population} gives a near-Bayes cost of $(\mu_n/4+o(1))nd\log_2\ln n$, where $\mu_n=(1-1/n)^{n-1}$ is the expected test mass of singleton classes. Multiply-observed classes require only a lower-order memory budget; the full population model and tradeoff appear there.

\section{Relations to prior work}
\label{prior:sec:relations}
\subsection{Gaussian prediction and storage}
\label{gaussian:sec:prior}
Brown, Bun, Feldman, Smith, and Talwar \cite{brown2021} supply the identification and population
questions. Feldman--Kornowski--Lyu study sample-specific information
in Gaussian testing and mixture membership
\cite[Theorem 10 and Appendix B]{feldman2025}.
Tuncel's finite-alphabet identification--storage tradeoff
\cite[Theorem 1]{tuncel2009}, the Gaussian bottleneck
\cite[Theorem 3.1 and Section 5]{gaussian:chechik2005}, and operational
Gaussian storage curves \cite[Theorem 1, equation (20)]{gaussian:yachongka2021}
give the fixed-channel precedents. Expanding the Gaussian storage curve near
capacity suggests the $\tfrac14\ln\ln k$ precision scale.
Theorem~\ref{gaussian:thm:critical} gives a uniform lower bound for arbitrary joint encoders as the channel weakens. If $\tau_k\to\tau$ in~\eqref{gaussian:eq:window}, put $u=\Phi(\tau/(2\sqrt2))$. For every fixed $0<S<u$, the optimal coefficient is $S/(4u)$, and a finite register attains it. The population law adds
random labeled occupancy and one decoder for all occupancy types.
Typical-input image-size bounds \cite[Corollary 4.10]{gaussian:liu2019}
are a related converse tool; the compatible-mass argument here retains
concentration on the weak signal's $\sqrt{\ln k}$ scale.

\subsection{Learning models and their retained information}
\label{prior:sec:continual}\label{prior:sec:ssv}
Section~3 asks how many bits a protective update needs. The following examples show what information existing methods retain about past tasks.
EWC uses a diagonal-Fisher penalty \cite[eq.\ (3)]{kirkpatrick2017}.
The covariances $C_\pm=\left(\begin{smallmatrix}1&\pm c\\\pm c&1\end{smallmatrix}\right)$
have the same diagonal, but under $h_1=1$ their optimal second
coordinates are $\mp c$, with regret $(h_2\pm c)^2/2$.
Below tolerance $c^2/2$, no shared diagonal-only state succeeds above
probability $1/2$ on both.
Full quadratic statistics preserve individual tasks in favorable
classes. Peng--Giampouras--Vidal's ideal learner maintains intersections
of minimizers \cite[Definition 1; Propositions 1--5]{peng2023ideal};
in jointly realizable regression these are a solution and a common
nullspace. The full-Fisher penalty in \cite[Proposition 5.5]{evron2023}
preserves earlier tasks because, at an interpolating checkpoint $w_t$,
$ (w-w_t)^\top(\sum_{i\le t}X_i^\top X_i)(w-w_t)
=\sum_{i\le t}\|X_iw-y_i\|^2$, and the next jointly realizable
objective has minimum zero. For fixed linear features and the identity link, the full-memory K-prior of Khan and Swaroop \cite[Eq.~(8)]{khan2021kpriors} has gradient
$(\Phi^\top\Phi+\delta_0I)(w-w^*)$ \cite[Eqs.~(9)--(10)]{khan2021kpriors}. These exact real-arithmetic
interfaces leave the precision and retained-bit question open.

GEM uses a separate gradient constraint for each past task, whereas A-GEM uses one constraint based on an average episodic-memory gradient \cite{gem,agem}. Both store samples:
$q$ examples per task at $b$ bits each already cost $Kqb$ bits.
A-GEM's gradient-storage and computation saving therefore differs
from our $\Theta(n)$ average-protection law. Finite-step quadratic
protection also contains the curvature term:
$q(w-\eta g)-q(w)=-\eta\nabla q(w)^\top g+\eta^2g^\top Cg/2$
for $q(w)=w^\top Cw/2$.
The analyses in \cite{evron2022,evron2026} bound forgetting for specified
sequential regression rules. Chen--Papadimitriou--Peng
\cite[Theorems 1.1--1.3]{chen2022continual} prove an
$\Omega(kdb/\varepsilon)$ one-pass bound in a sequential PAC model;
Sharan--Sidford--Valiant \cite{sharan2019} limit workspace during
regression sampling. Here the encoder may inspect the whole history
with unrestricted workspace before retaining its finite query-blind state.

\subsection{Matrix approximation and response coding}
\label{prior:sec:product-entropy}
The proofs in Section~3.2 and Appendix~\ref{response:sec:linear} draw on the row-recovery and matrix approximation methods discussed below.
Clarkson--Woodruff \cite[Theorem 3.2]{clarkson2009} use
$O(d^2\eta^{-1}\log(1/\delta)\log(Nd))$ bits for turnstile
regression with multiplicative residual error, assuming input
entries are $O(\log(Nd))$-bit integers. Their Theorem 2.2 also
supports a late-query product: retain $S^\top Z$ and form
$S^\top L^\top$ after the query. With
$O(\eta^{-2}\log(1/\delta))$ rows its product error is
$\eta\sqrt E$. A constrained nearest-response decoder transfers it by
$\|LZ-\widehat W\|_F^2-\|LZ-W_*\|_F^2
\le2\langle LZ-\widehat Y,W_*-\widehat W\rangle
\le4\|LZ-\widehat Y\|_F$.
Woodruff's row-recovery method \cite[Theorem 4]{woodruff2014} precedes
our paired converse. That converse derives the same-rank success
threshold, charges the queried frame's conditional information,
sums over $N/t$ groups, and optimizes $N$ to obtain a fixed additive
threshold with a shrinking window.

The response-law upper bounds inherit the product code
\cite[Theorem 3, eq.\ (12)]{ordentlich2025quantization} and Schatten
entropy \cite[Theorem 1.1]{hinrichs2017entropy}.
The product code's Gaussian converse concerns expected product error,
whereas our contract is per fixed bounded history and query.
At fine precision, the operator-ball volume estimate
\cite[Lemma 2.1]{hinrichs2017entropy} also gives
$\Omega_\delta(dK\log(1+E/(K\alpha)))$: scale $j$ response
directions to energy $\lambda_j$ and compare successful
radius-$\sqrt\alpha$ coordinate-response balls with source volume.
The resulting bit lower bound loses an additive $O(jd)$ term. The conditional-cap bound
\eqref{response:eq:scaled-frame-lower} retains the cost as
$\lambda_j/\alpha\downarrow1$ and therefore reaches the zero-bit threshold.

\section{Further Questions}
\label{submission:app:further-questions}

The shared-response deficit $J_\lambda$ and source exponent $\mathcal{H}_n$ provide a general method for converting post-query decision constraints into pre-query memory bounds. Several concrete questions and broader directions seem interesting:

\textbf{Closing the logarithmic gap at fine accuracy.}     In Theorem~\ref{polylog:thm:full}, the general-rank protective regression rate $F_C + F_R$ is tight up to a factor of $\mathcal{L}^3 = \log_2^3(2/\epsilon)$. Two of these logarithmic factors come from the Neumann-series degree $q$ and the number of dyadic spectral bands $b_0$ used in Lemma~\ref{polylog:lem:fixed-tail} to construct a single output subspace $U$ that survives eigenvalue crossings uniformly across all norm-penalty multipliers $z \ge 0$; the third comes from net precision. Can a construction eliminate this $\mathcal{L}^3$ gap and determine the exact leading constant of fine-accuracy protection?

\textbf{Approximate new-query fitting.} The query-timing separation in Theorem~\ref{relaxation:thm:window} assumes exact fit. At the center of the tolerance window, its hard instances force the learner to retain extra information to capture a gradient--association gain of only order $N^{-1/2}$, for fixed rank and $k\asymp d\asymp N$. It's natural to ask whether this extra memory would still be necessary if the new task could be fitted with a small error.

Suppose both the decoder and the full-history oracle are allowed fitting error $\frac12\|Hx-p\|^2\le\xi$, with the same rank and norm constraints on $H$. How do $B_{\mathrm{before}}(\varepsilon,\xi)$ and $B_{\mathrm{after}}(\varepsilon,\xi)$ vary as $\xi$ increases from zero? At $\varepsilon=c^2/2$, in the same regime and at fixed failure probability, for which scales of $\xi$ does the $\Theta(N)$ versus $\Theta(N^{3/2})$ separation persist? Is there a threshold in $\xi$ beyond which revealing the query after compression requires only $\Theta(N)$ bits?

\textbf{Time- and space-efficient shared-response codes.}     Our upper bounds establish the information-theoretic limits of register width $B$, allowing unrestricted encoding/decoding computation and public codebooks. While the spectral-band codes in Section~3 use constrained optimization over compact response domains, the group-covering code of Theorem~\ref{framework:thm:compact-cover} and the supercritical codebook of Appendix~\ref{signal:sec:window} search over exponentially large public collections. Characterizing when polynomial-time encoding and decoding require strictly more retained bits than $\mathcal{H}_\infty / \ln 2$---or when structured random codes can replace exhaustive codebook search---connects our framework to streaming sketching and average-case complexity.

\begingroup

\raggedright

\paragraph{Statement of AI Use.}
\label{submission:ai-methodology}
The author formulated the research questions and models, established the
framing, and developed the main ideas, proof strategies, and many of the
proof outlines. In working through the proofs, the author used AI tools
to develop specific constructions, carry out detailed calculations,
choose constants, track parameter constraints, and locate relevant
mathematical literature. OpenAI Codex also helped check the proofs and
edit the manuscript, including polishing the prose and refining the word choice.
The author read the full manuscript and verified all arguments and calculations,
including the AI-assisted work.

\endgroup

\clearpage
\appendix
\section{Information accounting and response covers}
\label{framework:app:information}

We first turn a source-mass restriction into information.
The same comparison applies to a whole history or, conditionally, to
one block of a jointly encoded history.

\begin{proof}[Proof of Lemma~\ref{framework:lem:information}]
The actual/reference divergence is $I(V;M\mid\mathcal U)$.
Data processing through the decoder and event indicator bounds it
below by $\operatorname{kl}_2(s\|p_0)$, where $p_0\le p$ is the reference probability of the event.
This is at least $s\log_2(1/p_0)-h_2(s)$.
Monotonicity for $p<s$ gives the stronger bound, and
$I(V;M\mid\mathcal U)\le H(M\mid\mathcal U)\le B$.
Conditioning on $C=c$ and then averaging proves
\eqref{framework:eq:conditional-information}.
A reference-null event of positive actual probability has infinite
divergence; when $A_i(c)=0$, the bound follows from nonnegativity.
The probabilities are averaged over the conditioning, so no
pointwise conditional success assumption is needed.
\end{proof}

The squared-distance example in
Section~\ref{submission:subsec:motivation} uses
$g_h(z)=2\langle h,z\rangle-\|z\|^2$ on Euclidean space.
Completing the square gives
$J_\lambda=\sum_i\lambda_i\|h_i\|^2-\|\sum_i\lambda_i h_i\|^2$.
For $n$ orthonormal unit vectors, their mean attains squared distance
$1-1/n$ from each; every center has average squared distance at least
this large.

\subsection{Recovering the largest compatible mass}
\label{framework:app:compact-cover}
A tuple in $W_n$ tests only mixtures realized by its subtuples.
To recover all mixtures, we discard sparsely occupied bins and use the
remaining multiplicities to approximate arbitrary mixture weights.

\begin{proof}[Proof of \eqref{framework:eq:compact-limit}]
Write $D_0=\max_{h,z}d_h(z)$.
For $\eta>0$, compactness and continuity give a Borel partition
$\mathcal T=\bigsqcup_{j=1}^m T_j$ with representatives $h_j$
and a finite action list $z_1,\ldots,z_L$ such that
\[
 \sup_z|d_h(z)-d_{h_j}(z)|\le\eta\ (h\in T_j),\qquad
 \min_{\ell\le L}\sup_h|d_h(z)-d_h(z_\ell)|\le\eta.
\]
Indeed, the history and action score-loss profiles have compact images
in uniform norm; $\mathcal B$ itself need not be metrizable.
Choose $N\ge1$ with $2D_0m/N\le\eta$, and put $C=m(N-1)$.

For a tuple in $W_n(b)$ with $n>C$, remove bins occurring fewer than
$N$ times. This removes at most $C$ positions.
On the remaining bins $F$, every mixture $q_j=a_j/N$ is realized by
a subtuple. Hence
$\min_z\sum_{j\in F}q_jd_{h_j}(z)\le b+\eta$.
Every probability vector $\lambda$ on $F$ admits such a $q$ with
$\|q-\lambda\|_1\le2m/N$, so the bound becomes $b+2\eta$
for every $\lambda$. Compact-convex minimax
\cite[Theorem~3.4]{sion1958} now gives
\[
 \min_z\max_{j\in F}d_{h_j}(z)
 =\max_{\lambda\in\Delta(F)}\min_z\sum_j\lambda_jd_{h_j}(z)
 \le b+2\eta.
\]
Returning to the sampled histories and the action net costs $2\eta$
more. At least $n-C$ positions therefore lie in one
$E_{z_\ell}(b+4\eta)$.
Conversely $E_z(b)^n\subseteq W_n(b)$, whence
\begin{equation}
 p_b^n\le\Pr_{\mu^n}(W_n(b))
 \le L(C+1)n^C p_{b+4\eta}^{\,n-C},\qquad n>C.
 \label{framework:eq:compact-finite-order}
\end{equation}
Exceptional positions have mass at most one, so this uses the original
source also when $\mu(\mathcal T)<1$.

Finally, the compact action-profile set lies in $C(\mathcal T)$.
Uniform convergence $d_\cdot(z_k)\to d_\cdot(z)$ and $b_k\to b$
give
$\limsup_k\mathbf1\{d_h(z_k)\le b_k\}
 \le\mathbf1\{d_h(z)\le b\}$.
Reverse Fatou makes cell mass upper semicontinuous. Its maximum is
attained, and maximizing profiles at decreasing thresholds show
$p_{b+\xi}\downarrow p_b$.
Taking $-n^{-1}\ln$ in \eqref{framework:eq:compact-finite-order},
then $n\to\infty$ and $\eta\downarrow0$, proves the limit.
If $p_b=0$ the exponent diverges; if $\mu(\mathcal T)=0$ all event
masses vanish, with the convention $-\ln0=+\infty$.
\end{proof}
The finite-order constants $C,L$ depend on the score geometry.
Varying-dimensional applications must control this dependence before
interchanging limits.

\subsection{Executing a covering policy}
\label{framework:subsec:cover-policy}
\begin{lemma}[Balanced finite policy codes]
\label{framework:lem:balanced-policy-code}
Let $C_a$ be measurable certified-success sets of complete legal
policies. Suppose a history-independent law $\Pi$ satisfies
$\Pr_{A\sim\Pi}\{h\in C_A\}\ge q>0$ for every $h\in\mathcal T$,
with measurable membership and evaluation.
For $0<s<1$ and $0<q<1$, a public-coin code with
$B=\lceil\log_2M\rceil$ bits succeeds with probability at least $s$
for each fixed history, where
\[
 M=\left\lceil\frac{\ln(1-s)}{\ln(1-q)}\right\rceil
 \le\left\lceil\frac{\ln(1/(1-s))}{q}\right\rceil.
\]
For $q=1$ one message suffices.
Conversely, under a normalized source, if every actual deterministic
policy has success-cell mass at most $p$, a $B$-bit protocol has
average selected-cell membership probability at most $2^Bp$.
\end{lemma}
\begin{proof}
Sample $M$ policies independently using public randomness and store the first covering index,
or index one on failure. The later decoder executes that legal policy;
failure probability is at most $(1-q)^M$.
For the converse, condition on all independent randomness, including
decoder coins. The at most $2^B$ policies cover mass at most $2^Bp$.
Randomized encoding cannot enlarge their union; average over the coins.
\end{proof}

To prove the code in Theorem~\ref{framework:thm:compact-cover},
take a maximizing $z_*$ and Haar-random group element $g$.
Transitivity and invariance give
$\Pr_g\{h\in E_{gz_*}(b)\}
 =\Pr_g\{g^{-1}h\in E_{z_*}(b)\}=p_b$
for every $h$.
The lemma gives the upper bound, with $c_s=\ln(1/(1-s))$.
If these are actual success cells and every policy's cell has mass
at most $p_b$, it also gives
\begin{equation}
 \max\{0,\mathcal H_\infty/\ln2+\log_2s\}
 \le B_{\min}(s)
 \le\mathcal H_\infty/\ln2+\log_2(1+c_s)+1.
 \label{framework:eq:balanced-width}
\end{equation}
An all-query certificate supplies a per-query upper bound, while this
converse concerns cell membership. We prove per-query converses
in the applications.

Two source adjustments follow from the same construction.
On a domain of original mass $t>0$ with invariant conditional source,
the covering probability is $p_b/t$, giving width
$(\mathcal H_\infty+\ln t)/\ln2+O_s(1)$ and ambient success at least $ts$.
If instead a normalized source satisfies $\mu\le\kappa\nu$ for an
invariant probability $\nu$, a largest $\mu$-cell has
$\nu$-mass at least $p_b/\kappa$, adding at most $\log_2\kappa$
to the upper bound.

\section{Direct-product proof, budgets, and the JKN corollary}
\label{dpt:app:proof}

\begin{proof}[Proof of Theorem~\ref{dpt:thm:main}]
First consider a product law on whole input blocks. Let $\lambda=P\otimes Q$ on $\mathcal X^k\times\mathcal Y^k$ satisfy
$D_\infty(\lambda\|\mu^{\otimes k})\le L$, with natural logarithms.
For a fixed output vector, let $F$ be the event that it is valid and put
$s=\lambda(F)$. We will show
\refstepcounter{equation}\label{dpt:eq:block}$\ln s\le\frac Lr-\frac{kC}{4r}+\frac{k\ln2}{r^2}$~\eqref{dpt:eq:block}.
Coordinates within $P$ or $Q$ may be correlated. The quantities
$C,a,r$ are those in Theorem~\ref{dpt:thm:main}.

\emph{The shared response.}
Fix an output $z$ and write $E_z(x)=\{y:(x,y,z)\in f\}$.
For $\tau>0$, take actions to be probability laws
$q\le e^\tau\mu_B$ and use the score
$g_x(q)=-q(\mathcal Y\setminus E_z(x))$ on the domain
$\mathcal T=\{x:\mu_B(E_z(x))\ge e^{-\tau}\}$.
Conditioning $\mu_B$ on $E_z(x)$ gives value $\mathsf V(x)=0$.
For independent $X_1,\ldots,X_r\sim\mu_A$, put
$B_j=\bigcap_{i\le j}E_z(X_i)$, $B_0=\mathcal Y$, and
$\beta_j=\mu_B(B_j)$.
A zero-loss common action must be supported on $B_r$, so its density
cap requires $\beta_r\ge e^{-\tau}$. Conversely, under this inequality,
$\mu_B(\cdot\mid B_r)$ serves every row and every subtuple.
The action set is compact, so zero uniform deficit attains such an action.
Thus the existing definition~\eqref{framework:def:source-information},
with original source $\mu_A$, gives exactly
\refstepcounter{equation}\label{dpt:eq:sharing}$W_r(0)=\{\beta_r\ge e^{-\tau}\}, \Pr\{\beta_r\ge e^{-\tau}\} =e^{-r\mathcal H_{r,z,\tau}(0;\mu_A)}$~\eqref{dpt:eq:sharing}.
Here the subscripts $z,\tau$ specify the score and action set.

Now take $\tau=C/4$.
By the definition of $c$, any rectangle $A\times B$ with conditional
$z$-error at most $\epsilon$ has
$\mu_A(A)\mu_B(B)\le e^{-C}$.
For any $B$ of mass at least $e^{-C/4}$, it follows that
\[
 \mu_A\{x:\mu_B(E_z(x)\cap B)\ge(1-\epsilon)\mu_B(B)\}
 \le e^{-C}/\mu_B(B)\le e^{-3C/4}.
\]
Call a step slow if $\beta_{j-1}\ge e^{-C/4}$ and
$\beta_j\ge(1-\epsilon)\beta_{j-1}$.
Its probability, conditional on the previous rows, is at most
$e^{-3C/4}$. If $\beta_r\ge e^{-C/4}$, fewer than $C/(4a)$ steps
can decrease the mass by a factor below $1-\epsilon$.
Since $r\ge C/(2a)$, at least $r/2$ steps are slow.
For each specified set of $\lceil r/2\rceil$ slow positions, successive
conditioning bounds its probability by $e^{-3Cr/8}$.
A union bound therefore yields
\refstepcounter{equation}\label{dpt:eq:tail}$\mathcal H_{r,z,C/4}(0;\mu_A)\ge3C/8-\ln2$~\eqref{dpt:eq:tail}.

\emph{From the tail to a product bound.}
Let $t_r(z)$ be the probability that all $r^2$ crossed pairs of $r$
independent $\mu_A$ rows and $r$ independent $\mu_B$ columns accept $z$.
Conditioning on the rows and using~\eqref{dpt:eq:sharing} gives
\begin{equation}
 t_r(z)=\E\beta_r^r
 \le e^{-r\tau}+e^{-r\mathcal H_{r,z,\tau}(0;\mu_A)}
 \le2e^{-Cr/4},
 \label{dpt:eq:grid}
\end{equation}
where the last step uses $\tau=C/4$, \eqref{dpt:eq:tail}, and
$C\ge8\ln2$.
To apply this to whole blocks, use the event $F$ above.
Two applications of Jensen give
\[
 \E_{P^r}\left(\E_Q\prod_{i=1}^r\mathbf1_F(X_i,Y)\right)^r
 \ge\left[\E_Q\left(\E_P\mathbf1_F(X,Y)\right)^r\right]^r
 \ge s^{r^2}.
\]
The left side samples $r$ whole rows and $r$ whole columns.
Relative to independent rows from $\mu_A^{\otimes k}$ and columns from $\mu_B^{\otimes k}$, their joint density is at most $e^{rL}$:
the two marginal maximum density ratios multiply to at most $e^L$.
Under that original law the $k$ coordinate grids are independent.
Consequently
\begin{equation}
 s^{r^2}\le e^{rL}\prod_{t=1}^k t_r(z_t)
       \le e^{rL}2^k e^{-kCr/4},
 \label{dpt:eq:tensor}
\end{equation}
which proves~\eqref{dpt:eq:block}.
The change of measure pays for $r$ copies of the input law, although
the grid tests $r^2$ crossed pairs.

For a deterministic $B$-bit protocol, each positive-mass transcript
leaf is a rectangle of mass $w_\ell$. Its conditional law is a product
across parties, with maximum log density ratio $\ln(1/w_\ell)$.
Applying~\eqref{dpt:eq:block} at each leaf and summing gives
\[
 s\le e^{-kC/(4r)+k\ln2/r^2}\sum_\ell w_\ell^{1-1/r}
 \le\exp\!\left\{\frac{B\ln2}{r}-\frac{kC}{4r}
                         +\frac{k\ln2}{r^2}\right\},
\]
because there are at most $2^B$ leaves. Conditioning on the coins
and averaging proves~\eqref{dpt:eq:communication}.

For $B\le kc/8$, the decay exponent per coordinate is at least
$C/(8r)-\ln2/r^2$. Since $a<\ln(6/5)$ and $C\ge8\ln2$,
$C/r\ge4a/3$ and $\ln2/r^2\le a/24$; the exponent is at least $a/8$.
\end{proof}

For either $L\le\theta kC$ or $B\le\theta kc$, $0\le\theta<1/4$,
bounds~\eqref{dpt:eq:block} and~\eqref{dpt:eq:communication} give
$s\le e^{-kT_\theta}$, with the rounding of $r$ accounted for by
\begin{equation}
 T_\theta=\left(\tfrac14-\theta\right)\frac Cr-\frac{\ln2}{r^2}
 \ge\left(\tfrac12-2\theta\right)a
       -\frac{(1-4\theta)a^2}{C}-\frac{4a^2\ln2}{C^2}.
 \label{dpt:eq:tradeoff}
\end{equation}
Finally suppose $0<\delta<1/6$ and $c>48/(\delta\epsilon)$.
At $\theta=\delta/16$, \eqref{dpt:eq:tradeoff} implies
\[
 T_\theta\ge\frac a2-\frac{\delta a}{8}
                    -\frac{a^2}{C}-\frac{4a^2\ln2}{C^2}
       >(1-\delta/2)\frac a2
       >(1-\delta)\bigl[-\ln(1-\epsilon/2)\bigr].
\]
Indeed, $C>24/(\delta\epsilon)$ and $a\le6\epsilon/5$ give
$a/C<\delta/16$ and $4a\ln2/C^2<\delta/16$; also
$-\ln(1-\epsilon/2)\le a/2$.
Writing $q=(1-\epsilon/2)^{(1-\delta)k}$, we get $s<q$.
When $2q\le1$, this proves
\begin{equation}
 \operatorname{sub}^{[]}(f^{\otimes k},1-2q,\mu^{\otimes k})
       >\frac\delta{16}kc
       >\frac{\delta\epsilon}{16}kc.
 \label{dpt:eq:jkn}
\end{equation}
The minimum is attained on finite positive baseline supports; if its
feasible set is empty its value is $+\infty$.
Equation~\eqref{dpt:eq:jkn} contains the general-output conclusion of
\cite[Theorem~5.1]{jain2007subdistribution}. The protocol bound also
implies their Theorem~5.7's communication conclusion.

The subdistribution parameter and rectangle factorization come from
\cite{jain2007subdistribution}; their conditioned coordinate selection
is replaced here by a shared-response grid moment before the change of
measure. For strong direct products under the smooth rectangle bound,
see \cite{jain2013smooth}.

\section{Geometric tools and the complete regression class}
\label{polylog:sec:all-proofs}
A protective response need only preserve directions that a good update
can use. We first collect the finite covers and spherical estimates
needed to quantify this saving. The upper proof then constructs one
output space for every later query and norm multiplier; the converse
separates covariance information from rank-dependent response information.

\emph{Proof sketch of Theorem~\ref{polylog:thm:full}.} For the lower bound (Appendix~\ref{selected:sec:lower}), we construct two families of valid regression histories where any successful update is forced to align with hidden orthonormal frames, allowing us to apply our Haar-frame source exponent bounds (Lemma~\ref{paired:hr:lem:cap}) and Theorem~\ref{framework:thm:source-mass}.

\emph{The covariance term $F_C$:} We plant a hidden row-isometry $V \in \mathbb{R}^{q \times d}$ inside the input covariance $C = \frac{1}{q}(-I_q, V)^\top(-I_q, V)$ with $G = 0$, where each coordinate query $x = e_j$ admits a zero-loss rank-one oracle. Running the decoder on $\Theta(n)$ coordinate queries from the same retained message $M$ ensures that with probability at least $1 - 2\beta$, half the queries succeed. At fine accuracy ($n\epsilon \ll 1$), SVD extraction (Equation~\eqref{parameter:eq:frame-recovery}) produces a fixed orthonormal frame $W$ such that the decoded responses approximate $VW$ within average squared Frobenius error $O(n\epsilon)$ per column. By Haar invariance, $VW$ follows the same frame law for every fixed $W$ from a fixed decoded collection; applying the two-history small-ball exponent $\mathcal{H}_2$ (Equation~\eqref{parameter:eq:frame-profile}) and union-bounding over query subsets yields $\Omega_\beta(n^2 \log(1/(n\epsilon)))$ bits. At coarser accuracy, conditioning row by row and applying the constant-correlation exponent $\mathcal{H}_n$ (Equation~\eqref{paired:hr:eq:mixture-tail}) across $q = \Theta(1/\epsilon)$ rows yields $\Omega_\beta(n/\epsilon)$ bits.

\emph{The rank-dependent term $F_R$:} Using a single fixed query and completing the square on the loss increment (Equation~\eqref{parameter:eq:square-completion}), we force any successful rank-$r$ response to approximate a hidden $q$-row normalized frame within squared error $e^2 = O(\epsilon\sqrt{q})$. Applying $\mathcal{H}_2$ at $q = \Theta(r)$ when $\epsilon\sqrt{r} \ll 1$ gives $\Omega_\beta(nr \log(1/(\epsilon\sqrt{r})))$, while choosing $q = \Theta(\epsilon^{-2})$ when $\epsilon\sqrt{r}$ is larger gives $\Omega_\beta(n/\epsilon^2)$.

\emph{For the upper bound (Appendices~\ref{middle:sec:duality}--\ref{polylog:sec:proof}),} to encode without knowing the query $(x,p)$ or the norm-constraint Lagrange multiplier $z \ge 0$, we first prove a same-rank norm duality lemma (Lemma~\ref{middle:lem:duality}): constraining the output range of $H$ to a subspace $Q \ni p$ preserves strong duality with the $z$-penalized unconstrained problem. Next, retaining the leading $h_0=O(\epsilon^{-1})$ eigenvalues gives a covariance $C_h$ of rank $h\le h_0$ with $0\preceq C-C_h\preceq\alpha I$, where $\alpha=\Theta(\epsilon)$. For $t=\alpha+z$, let $A_t=G(C_h+tI)^{-1}G^\top$. Then $tA_t=A_0+T_t$ decomposes into a fixed tail operator $A_0$ plus a positive perturbation $T_t$ supported on a subspace of dimension at most $h$. We choose $L=O(r+\epsilon^{-1})$ so that $\lambda_{L+1}(A_t)\le\epsilon/256$ whenever $L<m$. If $L\ge m$, we take $U=\mathbb R^m$. Otherwise eigenvalues can cross at the cutoff as $t$ varies, preventing standard Davis--Kahan gap bounds. Lemma~\ref{polylog:lem:fixed-tail} flattens the spectrum of $A_0$ near the cutoff $L$ and uses dyadic Neumann series expansions to construct a single query- and multiplier-blind output subspace $U$ of dimension $\tilde{O}(r+\epsilon^{-1})$ that captures the top-$L$ trace of $A_t$ within $\epsilon/256$ for all $t\ge\alpha$ simultaneously. Quantizing this subspace frame and the projected operators, using multiscale nuclear-ball nets (Lemma~\ref{parameter:lem:multiscale}) for $C$ and $G$ and Euclidean nets for the frame and projected gradient, completes the finite code.

\subsection{Finite codes for quadratic increments}
\label{selected:sec:rank-prerequisites}
\label{parameter:sec:codes}
The same finite covers will be used for the complete regression class and for the row-covariance models below. The energy assumptions give
\begin{equation}
 C_i\succeq0,\qquad \operatorname{tr}C_i\le2,\qquad
 \|G_i\|_*\le\mathbb E[\|W_0X-Y\|\|X\|]\le\sqrt2.
 \label{parameter:eq:coefficient-bounds}
\end{equation}
\label{tools:para:finite-nets}%
We use the following covers here and in later appendices. A subset
of a radius-$L$ ball in a $D$-dimensional normed space has an internal
$\eta$-net of size at most $(1+2L/\eta)^D$: compare the disjoint
radius-$\eta/2$ balls of a maximal separated set with the enclosing
radius-$(L+\eta/2)$ ball. Rank-at-most-$s$ matrices in
$\mathbb R^{a\times b}$ of operator or Frobenius norm at most $L$
have an $\eta$-cover of size $(1+6L/\eta)^{s(a+b+1)}$.
For this cover, approximate the two SVD frames in operator norm to
$\eta/(3L)$ and the singular values in the relevant norm to $\eta/3$,
then telescope. Radial projection into a Frobenius ball preserves
rank and cannot increase Frobenius distance to a target in that ball.

\begin{lemma}[A multiscale nuclear-ball code]
\label{parameter:lem:multiscale}
Let $A\in\mathbb R^{a_0\times b_0}$ satisfy $\|A\|_*\le L$, where $L\ge0$,
and put $k=\min(a_0,b_0)$. For $p=1$ measure reconstruction error in
operator norm, and for $p=2$ measure it in Frobenius norm. For $\delta>0$,
a deterministic public code achieves error at most $\delta$ using
$N_p(a_0,b_0,L,\delta)$ bits, where $N_p=0$ if $\delta\ge L$.
If $0<\delta<L$, put
\[
 h=\min\{k,\lceil(4L/\delta)^p\rceil\},\quad
 J=\lfloor\log_2h\rfloor,\quad
 r_j=\min\{2^j,h-2^j+1\},
\]
\[
 S_j=L2^{-j/p},\qquad
 \eta_j=\frac{\delta}{8}2^{-(J-j)/2}\quad(0\le j\le J).
\]
One may take
\begin{equation}
 N_p(a_0,b_0,L,\delta)=
 \left\lceil(a_0+b_0+1)
       \sum_{j=0}^Jr_j\log_2(1+6S_j/\eta_j)\right\rceil.
 \label{parameter:eq:explicit-code}
\end{equation}
For $z=L/\delta>1$, define
\[
 E_p(k,z)=
 \begin{cases}
 z^p,&1<z\le k^{1/p},\\
 k\log_2(2+z/k^{1/p}),&z>k^{1/p}.
 \end{cases}
\]
There is an absolute constant $C$ such that
\begin{equation}
 N_p(a_0,b_0,L,\delta)\le C(a_0+b_0+1)E_p(k,z).
 \label{parameter:eq:code-rate}
\end{equation}
\end{lemma}

\begin{proof}
The singular-value bound $\sigma_i\le L/i$ makes the rank-$h$ tail at
most $L/(h+1)$ in operator norm and $L/\sqrt{h+1}$ in Frobenius norm.
Thus truncation costs at most $\delta/4$. Cover the dyadic block
starting at $2^j$, of rank $r_j$ and norm at most $S_j$, to error
$\eta_j$. The errors sum to less than $\delta/2$, and the index
length is~\eqref{parameter:eq:explicit-code}. For $\ell=J-j$,
\[
 \log_2(1+6S_j/\eta_j)
 \le\log_2(1+48z/2^{J/p})+(1/p+1/2)\ell,\qquad r_j\le2^{J-\ell}.
\]
Summing gives $O(h[1+\log_2(1+Cz/h^{1/p})])$.
If $h<k$, then $h=O(z^p)$; if $h=k$, separate $z>k^{1/p}$
from $k\le(4z)^p+1=O(z^p)$. This proves both branches of
\eqref{parameter:eq:code-rate}, including the one-bit rounding;
for $\delta\ge L$ use the zero code.
\end{proof}

\begin{theorem}[A complete-class finite upper bound]
\label{parameter:thm:upper}
Let $K\ge1$, $1\le r\le m$, $R\ge1$, $\epsilon>0$, and $\xi\ge0$.
Then
\begin{align}
 B_{\mathrm{full}}\le K\bigl[&N_1(n,n,2,\epsilon/(2R^2))\nonumber\\
 &+\min\{N_1(m,n,\sqrt2,\epsilon/(4R\sqrt r)),
          N_2(m,n,\sqrt2,\epsilon/(4R))\}\bigr].
 \label{parameter:eq:general-upper}
\end{align}
The code is deterministic and supports every promised query.
\end{theorem}

\begin{proof}
Encode $C_i$ in operator norm to $\epsilon/(2R^2)$ and $G_i$
either in Frobenius norm to $\epsilon/(4R)$ or in operator norm
to $\epsilon/(4R\sqrt r)$, choosing the shorter public code.
On $\|H\|_{\mathrm F}\le R$, $\operatorname{rank}H\le r$,
the covariance and gradient errors are each at most $\epsilon/4$,
using $\|H\|_*\le\sqrt rR$ for the operator-gradient code. Hence
$|f_i(H)-\widehat f_i(H)|\le\epsilon/2$ on the rank-and-radius feasible set.
Given the query, minimize $\max_i\widehat f_i(H)$ on
$\{H:\operatorname{rank}H\le r,\ \|H\|_{\mathrm F}\le R,
\ \|Hx-p\|^2/2\le\xi\}$. This set is compact and contains
the promised oracle. Its reconstructed objective is at most
$\epsilon/2$, so the decoder's true objective is at most $\epsilon$.
\end{proof}

\subsection{Spherical information bounds}
\label{parameter:sec:caps}
For $D\ge2$, let $p_D(\theta)=\Pr\{V_1\ge\theta\}$ for $V$
uniform on $S^{D-1}$. We use binary divergence
$\operatorname{kl}_2(s\|p)=s\log_2(s/p)+(1-s)\log_2((1-s)/(1-p))$.
For $0<\beta<1/2$,
\begin{equation}
 \operatorname{kl}_2(1-\beta\|p)\ge[1-h_2(\beta)]\log_2(1/p),
 \qquad 0<p\le1/2.
 \label{parameter:eq:binary-rate}
\end{equation}
Indeed, $g(x)=\operatorname{kl}_2(1-\beta\|2^{-x})$ is convex on
$x\ge1$, with $g(1)=1-h_2(\beta)$ and $g'(1)=1-2\beta\ge g(1)$.

\begin{lemma}[Spherical and Stiefel caps]
\label{parameter:lem:stiefel-cap}\label{selected:lem:small-ball}
For a vector $V$ uniform on a $D$-dimensional unit sphere and a fixed
vector $w$,
\[
 \mathbb E e^{z\langle V,w\rangle}
       \le \exp(z^2\|w\|^2/(2D))\qquad(z\in\mathbb R).
\]
In particular $p_D(\theta)\le e^{-D\theta^2/2}$ for $\theta\ge0$.
If $V\in\mathbb R^{q\times d}$ is uniform on the row-Stiefel manifold,
$U=V/\sqrt q$, and $\|T\|_{\mathrm F}\le1$, then
\begin{equation}
 \Pr\{\langle U,T\rangle\ge\theta\}
 \le \min\{1/2,\exp[-q(d-q+1)\theta^2/2]\}
 \qquad(\theta>0).
 \label{parameter:eq:stiefel-cap}
\end{equation}
Moreover, for a uniform unit vector $Z$ in a $D$-dimensional space,
$D\ge2$, every center $z_0$ and $0<\eta<1$ satisfy
\begin{equation}
 \Pr\{\|Z-z_0\|\le\eta\}\le\eta^{D-1}.
 \label{parameter:eq:sphere-small-ball}
\end{equation}
\end{lemma}

\begin{proof}
Odd spherical moments vanish, while
$\mathbb E\langle V,w\rangle^{2j}
=\|w\|^{2j}(2j-1)!!/[D(D+2)\cdots(D+2j-2)]$
is at most the corresponding centered Gaussian moment of variance
$\|w\|^2/D$. Expanding the exponential and optimizing Chernoff's
bound proves the spherical assertions.
Conditioned on the first $\ell-1$ Stiefel rows, row $\ell$ is uniform
in their orthogonal complement of dimension $d-\ell+1$.
Successively applying the spherical bound gives
\[
 \mathbb E\exp\left(z\sum_{\ell=1}^q\langle V_\ell,T_\ell\rangle\right)
 \le\exp\left(\frac{z^2\sum_\ell\|T_\ell\|^2}{2(d-q+1)}\right).
\]
Chernoff optimization at $\theta\sqrt q$ gives the exponential
bound; symmetry gives $1/2$.
For the small ball, project $z_0$ into the spherical space. If its
norm is $a>0$, the event forces correlation at least
$(1+a^2-\eta^2)/(2a)\ge\sqrt{1-\eta^2}$; if $a=0$ it is empty.
In the cap integral, substituting $u=\eta v$ gives
\[
 \frac{\int_0^\eta u^{D-2}(1-u^2)^{-1/2}\,du}
 {2\int_0^1u^{D-2}(1-u^2)^{-1/2}\,du}
 \le\eta^{D-1}/2.
\]
\end{proof}

\begin{lemma}[Two low-rank cap priors]
\label{tools:lem:low-rank-priors}
Let $1\le t\le\min\{k,d\}$. There are two priors on matrices
$Y=Z/\sqrt k$, with unit rows of $Z\in\mathbb R^{k\times d}$
and $\rank Y\le t$, such that every fixed $\|D_0\|_F=1$ obeys
\[
 \Pr_1\{\langle Y,D_0\rangle\ge\theta\}
 \le\min\{1/2,e^{-kt\theta^2/2}\},\qquad
 \Pr_2\{\langle Y,D_0\rangle\ge\theta\}
 \le\min\{1/2,e^{-td\theta^2/4}\}
 \quad(\theta>0).
\]
Consequently, if $0<\delta<1/2$ and success with probability at least
$1-\delta$ for each history forces a decoded unit matrix to have
correlation at least a fixed $\theta>0$ with $Y$, the message requires
$\Omega_{\delta,\theta}(t(k+d))$ bits.
\end{lemma}
\begin{proof}
For the first prior, use independent unit rows in a fixed $t$-space
(independent signs when $t=1$). The preceding moment bound is
$\mathbb E e^{u\langle Y,D_0\rangle}\le e^{u^2/(2kt)}$.
For the second, partition the rows into $t$ nonempty groups of size
at most $2k/t$, each repeating an independent uniform $d$-vector.
The coefficients $b_g=k^{-1/2}\sum_{i\in g}(D_0)_i$ satisfy
$\sum_g\|b_g\|^2\le2/t$, giving the moment bound $e^{u^2/(td)}$.
Chernoff optimization and symmetry prove the cap bounds.
Lemma~\ref{selected:lem:information} and~\eqref{parameter:eq:binary-rate}
then give $\Omega(kt)$ and $\Omega(td)$; their maximum is at least
half their sum.
\end{proof}

\paragraph{A projection bound for Haar frames.} Let $U$ be the Haar frame from Lemma~\ref{paired:hr:lem:cap}.
For any positive contraction $\Pi\in\mathbb R^{D\times D}$, meaning $0\preceq\Pi\preceq I_D$, of rank at most $t$ and
$0<\theta<1$, the same source satisfies
\begin{equation}
 \Pr\{\operatorname{tr}(U^\top\Pi U)\ge t\theta\}
 \le \exp\left\{-\frac{(D-t+1)t\theta}{4}
                            +\frac{t^2\log2}{2}\right\}.
 \label{paired:hr:eq:cap}
\end{equation}
If $D-t+1\ge d/2$ and $d\theta\ge32t$, this is at most
$\exp(-dt\theta/16)$.

\begin{proof}[Proof of Lemma~\ref{paired:hr:lem:cap} and the projection bound]
Write $a=D-t+1$. Successive conditional spherical moments, integrating
the last column first, give, for every fixed matrix $A$,
\[
 \E e^{\langle U,A\rangle}
 \le \exp\{\|A\|_F^2/(2a)\}.
\]
Indeed, every conditional sphere has dimension at least $a$, and
projecting a column of $A$ into that sphere's span cannot increase its
norm. For independent copies $U_1,\ldots,U_n$, their mean
$\overline U$ consequently has the same bound with variance factor
$1/(na)$. We now use Gaussian linearization for subgaussian quadratic
forms~\cite[Theorem~1 and Remark~2]{hsu2011}.
Let $Z$ be an independent standard Gaussian matrix of the
same shape. For $0<\lambda<na/2$,
\[
 \E e^{\lambda\|\overline U\|_F^2}
 =\E_Z\E e^{\sqrt{2\lambda}\langle Z,\overline U\rangle}
 \le (1-2\lambda/(na))^{-Dt/2}.
\]
The full-tuple deficit is
$J_{\operatorname{Unif}([n])}=t-\|\overline U\|_F^2$.
Thus $W_n(t(1-\eta))$ is contained in
$\{\|\overline U\|_F^2\ge t\eta\}$.
Chernoff's bound at
$\lambda=(na/2)(1-1/z)$ proves
\eqref{paired:hr:eq:mixture-tail}. For the stated choice of $n$,
$z\ge4$ and $\psi(z)\ge z/4$, proving the simpler bound.

For \eqref{parameter:eq:frame-profile}, the two-history deficit is
$\|U_1-U_2\|_F^2/4$. Thus $W_2(te^2)$ requires at least
$h=\lceil t/2\rceil$ columns to differ by at most $2\sqrt2e$.
Condition on $U_1$. For any specified $h$ columns of $U_2$,
successive conditional spheres and
\eqref{parameter:eq:sphere-small-ball} give probability at most
$(2\sqrt2e)^{h(D-h)}$.
There are at most $2^t$ column subsets, and
$h(D-h)\ge t(D-t)/2$.
Taking minus one half of the logarithm proves the bound.

For the projection assertion, Gaussian linearization instead gives
\[
 \E e^{\lambda\operatorname{tr}(U^\top\Pi U)}
 \le \det(I-2\lambda\Pi/a)^{-t/2}
 \le (1-2\lambda/a)^{-t^2/2}.
\]
Apply Markov at $\lambda=a/4$ to obtain
\eqref{paired:hr:eq:cap}; the final bound follows by substitution.
\end{proof}

\subsection{Norm duality under one exact query}
\label{middle:sec:duality}

\begin{lemma}[Same-rank norm duality]
\label{middle:lem:duality}
Let $C_0\succ0$, $G\in\mathbb R^{m\times n}$, $R>1$, and let $x,p$
be unit vectors. Put
\[
 g(H)=\langle G,H\rangle+\tfrac12\operatorname{tr}(HC_0H^\top),
 \qquad {\cal F}_r=\{H:Hx=p,\ \operatorname{rank}H\le r\},
\]
where $1\le r\le\min\{m,n\}$. Then
\begin{equation}
 \min_{\substack{H\in{\cal F}_r\\\|H\|_{\mathrm F}\le R}}g(H)
 =\max_{z\ge0}\min_{H\in{\cal F}_r}
       \left[g(H)+\frac z2(\|H\|_{\mathrm F}^2-R^2)\right].
 \label{middle:eq:duality}
\end{equation}
Both extrema are attained. The same equality holds when every
matrix is also required to have range in a fixed subspace $Q$
containing $p$.
\end{lemma}

\begin{proof}
For each $z\ge0$, we turn the penalized objective into a squared
Frobenius distance while preserving rank. Its minimizers can then be
found by low-rank approximation. Put $F=G(C_0+zI)^{-1/2}$,
$\theta=\|(C_0+zI)^{-1/2}x\|$ and $u=(C_0+zI)^{-1/2}x/\theta$.
The change of variables $A=H(C_0+zI)^{1/2}$ gives $Au=p/\theta$
and objective
\begin{equation}
 \tfrac12\|A+F\|_F^2-\tfrac12\|F\|_F^2-\tfrac z2R^2.
 \label{middle:eq:whitening}
\end{equation}
Every feasible $A$ uniquely decomposes as $pu^\top/\theta+pa^\top+W$,
with $a\perp u$, $p^\top W=0$, $Wu=0$ and
$\operatorname{rank}A=1+\operatorname{rank}W$.
For $P_p=pp^\top$, $P_u=uu^\top$, the minimizers are exactly
\begin{equation}
 A=pu^\top/\theta-P_pF(I-P_u)-T,\qquad
 T\in\underset{\operatorname{rank}T'\le r-1}{\arg\min}
       \|(I-P_p)F(I-P_u)-T'\|_F .
 \label{middle:eq:minimizers}
\end{equation}
With a range constraint $Q$, replace $F$ by $P_QF$ and approximate
inside $Q\cap p^\perp$; the discarded component is constant.

The set of best rank-$(r-1)$ approximants in this expression is
connected. At a positive cutoff singular value $s$, each approximant
consists of the fixed above-cutoff part plus $sU_sPV_s^\top$, where
$P$ ranges over projectors of the required rank in the $s$-singular
subspace. This Grassmannian is connected, since the special orthogonal
group acts transitively; zero cutoffs, targets of rank at most $r-1$
and endpoint ranks give singletons.
Thus the original-coordinate minimizers $\mathcal M_z$ are compact
and connected, and their squared norms fill an interval. This interval
allows the derivative conditions at an optimal multiplier to give
primal feasibility and complementary slackness, as shown below.

Let $\phi(z)$ be the inner value. Positive definiteness and comparison
with $px^\top$ bound minimizers uniformly on bounded multiplier intervals.
The minimizing inequalities and limits of minimizers give
\begin{align}
 \phi'_+(z)&=\min_{H\in\mathcal M_z}\tfrac12(\|H\|_F^2-R^2),\nonumber\\
 \phi'_-(z)&=\max_{H\in\mathcal M_z}\tfrac12(\|H\|_F^2-R^2)\quad(z>0).
 \label{middle:eq:derivatives}
\end{align}
The function is continuous and concave, and
$\phi(z)\le g(px^\top)+z(1-R^2)/2\to-\infty$, so a maximum $z_*$ exists.
If $z_*>0$, the derivative conditions place $R^2$ in the interval of squared norms;
if $z_*=0$, the right derivative supplies a minimizer of norm at most $R$.
Either case gives primal feasibility and complementary slackness,
proving equality and attainment. The same proof works in $Q$ because
$px^\top$ remains available.
\end{proof}

\subsection{A common space for a fixed spectral tail}
\label{polylog:sec:fixed-tail}
For a symmetric matrix let $\mathcal K_L(A)$ be the sum of its
largest $L$ eigenvalues; $\mathcal K_L(A|_U)$ denotes the sum after
compression to $U$. The encoder knows a tail operator and the space
supporting a later positive perturbation. A single retained space
must work through crossings at the eigenvalue cutoff.

\begin{lemma}[Fixed tail and positive low-rank perturbations]
\label{polylog:lem:fixed-tail}
Let $A_0\succeq0$ act on $\mathbb R^m$, with
$\|A_0\|_{\mathrm{op}}\le M_0$, and let $S$ be an $s$-dimensional
subspace. Fix $1\le L<m$ and $0<\delta\le\min\{1,M_0\}$. Put
\begin{align}
 \eta&=\frac{\delta}{4L},\qquad
 b_0=\left\lceil\log_2\max\{1,M_0/\eta\}\right\rceil,
 \nonumber\\
 q&=\max\left\{1,
 \left\lceil\frac12\log_3
       \frac{4\max\{M_0+\eta,1\}L}{\delta}\right\rceil\right\}.
 \label{polylog:eq:krylov-parameters}
\end{align}
Here $\eta$ sets the flattening scale, $b_0$ counts the spectral bands,
and $q$ is the polynomial length.
There is a subspace $U$, depending only on $A_0,S,L,\delta,M_0$, with
\begin{equation}
 \dim U\le\min\{m,L+s(1+qb_0)\},
 \label{polylog:eq:krylov-dimension}
\end{equation}
such that every $T\succeq0$ satisfying
$\operatorname{range}T\subseteq S$ and
$\|A_0+T\|_{\mathrm{op}}\le M_0$ obeys
\begin{equation}
 \mathcal K_L(A_0+T)-\mathcal K_L((A_0+T)|_U)\le\delta.
 \label{polylog:eq:krylov-trace}
\end{equation}
\end{lemma}

\begin{proof}
We flatten the spectrum of $A_0$ just below the cutoff and use polynomials on the remaining bands to construct $U$. Each step costs at most $\delta/4$ in the trace
comparison below.
Let $E$ be a leading $L$-dimensional eigenspace of $A_0$,
$a=\lambda_L(A_0)$, and $R_0=aI-A_0|_{E^\perp}$. Thus
$0\preceq R_0\preceq M_0I$. Flatten $R_0$ to zero on its spectral
space $F_{\mathrm{flat}}$ for $[0,\eta]$, obtaining $\overline A_0$ with
$0\preceq\overline A_0-A_0\preceq\eta I$.
Partition the remaining spectrum into bands
$F_j$ for $(2^j\eta,2^{j+1}\eta]$, $0\le j<b_0$, set
$m_j=3\cdot2^j\eta/2$, and take the span
\begin{equation}
 U=\operatorname{span}\left\{E,\ P_{F_{\mathrm{flat}}}S,
 (R_0-m_jI)^\ell P_{F_j}S: 0\le j<b_0, 0\le\ell<q\right\}.
 \label{polylog:eq:krylov-space}
\end{equation}
This space contains $S$, and its dimension is bounded by
\eqref{polylog:eq:krylov-dimension}. The polynomial powers defining $U$
are common to every shift $\lambda-a\ge0$ in the Neumann expansion below;
only their coefficients depend on the shift.

Fix $T$ and put $\overline A=\overline A_0+T$.
The space $F_{\mathrm{flat}}\cap(P_{F_{\mathrm{flat}}}S)^\perp$
is annihilated by $T$ and is an $a$-eigenspace of $\overline A$.
Its orthogonal complement contains $E$, where all Rayleigh quotients
are at least $a$. Consequently a leading orthonormal $L$-frame $Y$
of $\overline A$ can be chosen in that complement, with eigenvalues
$\lambda_i\ge a$. At a cutoff tie, intersect $E$ with the
orthogonal complement of the eigenspaces above $a$; the required
remaining directions have Rayleigh quotient exactly $a$.

For a column $y$ of $Y$ with eigenvalue $\lambda$, its band component
$x_j=P_{F_j}y$ solves $(R_0+\lambda-a)x_j=P_{F_j}Ty$. Since the
right side lies in $P_{F_j}S$, the truncated Neumann expansion gives
\begin{equation}
 x_j-\frac1{m_j+\lambda-a}\sum_{\ell=0}^{q-1}
 \left(\frac{m_jI-R_0}{m_j+\lambda-a}\right)^\ell P_{F_j}Ty
 =\left(\frac{m_jI-R_0}{m_j+\lambda-a}\right)^q x_j.
 \label{polylog:eq:neumann-residual}
\end{equation}
Because every selected column $y$ has perturbed eigenvalue $\lambda\ge a$
while the spectrum of $R_0$ lies in $(2^j\eta,2^{j+1}\eta]$ on band $F_j$,
the denominator $m_j+\lambda-a$ is at least $m_j$. The operator in parentheses therefore
has norm at most $(2^{j-1}\eta)/(3\cdot2^{j-1}\eta)=1/3$,
uniformly for all $\lambda\ge a$. The polynomial
term and the $E$ and flat components belong to $U$. Orthogonality
of the bands therefore yields $\|(I-P_U)Y\|_{\mathrm F}^2\le L3^{-2q}$.
This bound is less than one, so $P_UY$ has rank $L$. An orthonormal frame
$Z$ for its range satisfies $P_ZY=P_UY$. The PSD spectral
decomposition, with $\Lambda=\operatorname{diag}(\lambda_i)$, gives
\[
 \operatorname{tr}(Z^\top\overline A Z)
 \ge\operatorname{tr}(\Lambda Y^\top P_ZY)
 \ge\mathcal K_L(\overline A)-(M_0+\eta)L3^{-2q}
 \ge\mathcal K_L(\overline A)-\delta/4.
\]
Returning to $A_0+T$ costs at most $L\eta=\delta/4$ in the
restricted trace, whereas its full leading trace is no larger.
The deficit is thus at most $\delta/2$, proving the lemma.
\end{proof}

\paragraph{Transferring the trace bound to a query.}
\label{polylog:sec:query}
For $M\succeq0$ and a space $Q\ni p$, with $\|p\|=1$ and $\dim Q\ge r$,
write $\Gamma_r(M;p,Q)=p^\top Mp+\mathcal K_{r-1}(M|_{Q\cap p^\perp})$.
This is the maximum trace captured by an $r$-dimensional subspace
of $Q$ containing the prescribed direction $p$. It measures the
part of the penalized improvement available after that direction
has been fixed.
Suppose $A=FF^\top$, $v=Fu$ for unit $u$, $M=A-vv^\top$,
and $V$ has dimension $L$ with $r+1\le L<m$. With
$\Delta_V=\mathcal K_L(A)-\operatorname{tr}(P_VA)$,
$\tau=\lambda_{L+1}(A)$ and $Q=V+\operatorname{span}\{p\}$, we claim
\begin{equation}
 \Gamma_r(M;p,\mathbb R^m)-\Gamma_r(M;p,Q)\le2(\Delta_V+\tau).
 \label{polylog:eq:query-trace}
\end{equation}
\label{polylog:lem:query-trace}%
To control the rank-$1$ query term via eigenvalue interlacing, we split
$A$ at the $(L+1)$-st eigenvalue threshold $\tau$. The split tracks both
the excess trace above $\tau$ missed by $V$ and the cost on $V$ of lifting
the spectrum below $\tau$. Set $X_+=(A-\tau I)_+$, $X_-=(\tau I-A)_+$,
$\overline A=\tau I+X_+$ and $\overline M=\overline A-vv^\top$.
Then $\overline M\succeq M\succeq0$, $\overline M\succeq\tau I-vv^\top$, and
\begin{equation}
 \Delta_V=\operatorname{tr}(P_{V^\perp}X_+)+\operatorname{tr}(P_VX_-).
 \label{polylog:eq:trace-deficit}
\end{equation}
On $p^\perp$, all but at most one eigenvalue of $\overline M$
are at least $\tau$. If $\alpha_i,\gamma_i$ are the decreasing
eigenvalues on $p^\perp$ and $Q\cap p^\perp$, with dimensions
$a_1=m-1$ and $b_1$, interlacing yields, for $k=r-1$,
\[
 \sum_{i=1}^k(\alpha_i-\gamma_i)
 \le\operatorname{tr}(P_{Q^\perp}\overline M)
       -\sum_{i=b_1+1}^{a_1}\alpha_i
 \le\tau+\operatorname{tr}(P_{Q^\perp}X_+)\le\tau+\Delta_V.
\]
The case $a_1=b_1$ is immediate. The mandatory $p$ term cancels.
Returning from $\overline M$ to $M$ inside $Q$ costs at most
$\operatorname{tr}(P_QX_-)\le\Delta_V+\tau$, since $Q$ adds one
direction and $X_-\preceq\tau I$; increasing the full-space operator
only increases its gain. This proves~\eqref{polylog:eq:query-trace}.

\subsection{A finite response space at general rank}
\label{polylog:sec:proof}
\begin{proof}[Proof of Theorem~\ref{polylog:thm:full}]
The lower bound is proved in Section~\ref{selected:sec:lower}.
For the upper bound first suppose $2\le r\le\epsilon^{-2}$.
The energy bounds give $\operatorname{tr}C\le2$, $\|G\|_*\le\sqrt2$.

\paragraph{One space for every multiplier.}
We construct a query-independent output space $U$ such that, after
adding the query direction $p$, a response with range in
$U+\operatorname{span}\{p\}$ satisfies the exact query, rank and
norm constraints with old-loss increment at most $\epsilon/64$.
To obtain this guarantee for every promised query, we bound the loss in
optimal penalized value uniformly over the norm multiplier; the preceding
duality lemma then returns the norm-constrained guarantee.
To ensure that the restricted subspace solution $H_Q$ incurs old-loss
increment at most $\epsilon/64$ in~\eqref{polylog:eq:safe-witness},
we split this $\epsilon/64$ budget equally between the covariance
regularization slack ($\epsilon/128$) and the subspace-restriction
error ($\epsilon/128$). Specifically, set
\[
 \alpha=\frac{\epsilon}{192}
 \quad\text{(so }\alpha R^2/2=\epsilon/128\text{)},\qquad
 h_0=\left\lceil\frac{384}{\epsilon}\right\rceil
 \quad\text{(so }\operatorname{tr}C/h_0\le\alpha\text{)},
\]
\[
 \ell=\max\left\{r+1,\left\lceil\frac{512}{\epsilon}\right\rceil\right\}
 \quad\text{(so }\frac{2}{\alpha(\ell+1)^2}\le\frac{\epsilon}{256}\text{)}.
\]
Let $C_h$ retain the leading $h_0$ eigenvalues of $C$
(or all of $C$ if $n\le h_0$), put $h=\operatorname{rank}C_h$
and $C_0=C_h+\alpha I$, and let $P$ project onto
$\operatorname{range}C_h$.
\begin{equation}
 0\preceq C-C_h\preceq\alpha I,\qquad 0\preceq C_0-C\preceq\alpha I.
 \label{polylog:eq:covariance-surrogate}
\end{equation}
For $t\ge\alpha$, the quadratic form of $A_t$ at a unit output
direction is twice the best penalized improvement in that direction, before
imposing the exact query. Multiplying by $t$ separates a fixed
matrix from a perturbation whose range is generated by $G$ applied
to the retained input directions:
\begin{align}
 A_t&=G(C_h+tI)^{-1}G^\top,\quad J_t=tA_t=A_0+T_t,\nonumber\\
 A_0&=G(I-P)G^\top,\quad T_t=GP\,t(C_h+tI)^{-1}PG^\top .
 \label{polylog:eq:head-tail}
\end{align}
The positive perturbation $T_t$ is supported on
$S=\operatorname{range}(GP)$, of dimension at most $h$, and
\begin{equation}
 0\preceq J_t\preceq GG^\top,\qquad\|J_t\|_{\mathrm{op}}\le2.
 \label{polylog:eq:uniform-head}
\end{equation}
To keep the trace-capture error at most $\epsilon/256$, take
$L=h+\ell$, $\delta_J=\alpha\epsilon/256$.
If $L\ge m$, use $U=\mathbb R^m$.
Otherwise Lemma~\ref{polylog:lem:fixed-tail}, with $M_0=2$,
gives the same $U$ for all $t$.
Since $\|G(I-P)\|_*\le\sqrt2$,
$\lambda_{\ell+1}(A_0)\le2/(\ell+1)^2$; rank-$h$ interlacing gives
$\lambda_{L+1}(J_t)\le2/(\ell+1)^2$.
When $L<m$, an $L$-dimensional trace maximizer $V_t\subseteq U$ for $A_t$ satisfies
\begin{align}
 \mathcal K_L(A_t)-\operatorname{tr}(P_{V_t}A_t)&\le\epsilon/256,\nonumber\\
 \lambda_{L+1}(A_t)&\le2/[\alpha(\ell+1)^2]\le\epsilon/256.
 \label{polylog:eq:uniform-trace-tail}
\end{align}
As $h=O(\epsilon^{-1})$, $L=O(\epsilon^{-2})$ and the band count
and polynomial length are both $O(\mathcal L)$,
\begin{equation}
 \dim U\le\min\{m,C(r+\epsilon^{-1})\mathcal L^2\}.
 \label{polylog:eq:common-dimension}
\end{equation}
Pad to a public dimension $d$ using $h\le h_0$, $L\le h_0+\ell$.

After the query, put $Q=U+\operatorname{span}\{p\}$ and
$f_0(H)=\langle G,H\rangle+\operatorname{tr}(HC_0H^\top)/2$.
For multiplier $z\ge0$, let $t=\alpha+z$,
$F_t=G(C_h+tI)^{-1/2}$ and
$u_t=(C_h+tI)^{-1/2}x/\|(C_h+tI)^{-1/2}x\|$.
Let $\phi(z)$ and $\phi_Q(z)$ be the minima of
$f_0(H)+z(\|H\|_F^2-R^2)/2$ under the exact-query and rank
constraints, respectively without and with $\operatorname{range}H\subseteq Q$.
The decomposition in Lemma~\ref{middle:lem:duality} writes the
penalized optimum as a common query term minus
$\Gamma_r(A_t-F_tu_tu_t^\top F_t^\top;p,\cdot)/2$.
Equations~\eqref{polylog:eq:query-trace} and
\eqref{polylog:eq:uniform-trace-tail} therefore give
\begin{equation}
 \phi_Q(z)\le\phi(z)+\epsilon/128\qquad(z\ge0).
 \label{polylog:eq:uniform-dual-gap}
\end{equation}
For $U=\mathbb R^m$ the comparison is exact.
The same $Q$ works for every multiplier, so same-rank norm duality gives
\begin{equation}
 \min_{\substack{Hx=p,\ \operatorname{rank}H\le r,\ \|H\|_F\le R\\
                         \operatorname{range}H\subseteq Q}}f_0(H)
 \le\min_{\substack{Hx=p,\ \operatorname{rank}H\le r\\\|H\|_F\le R}}
 f_0(H)+\epsilon/128 .
 \label{polylog:eq:primal-gap}
\end{equation}
The promised $H_*$ has $f_0(H_*)\le\alpha R^2/2=\epsilon/128$.
Hence a restricted minimizer satisfies
\begin{equation}
 H_Qx=p,\quad\operatorname{rank}H_Q\le r,\quad
 \|H_Q\|_F\le R,\quad\operatorname{range}H_Q\subseteq Q,\quad
 f(H_Q)\le f_0(H_Q)\le\epsilon/64 .
 \label{polylog:eq:safe-witness}
\end{equation}

\paragraph{Finite execution.}
We now encode the response space and its coefficients for a decoder
that retains the original legality constraints. The precisions below
keep the uniform error in its objective below $\epsilon/4$.
For an orthonormal frame $V$ of $U$, retain four indices with
\[
 \|V-\widehat V\|_F\le\delta,\quad
 \|\widehat V^\top G-\widehat B\|_F\le\delta_B,\quad
 \|G-\widehat G\|_{\mathrm{op}}\le\delta_G,\quad
 \|C-\widehat C\|_{\mathrm{op}}\le\delta_C,
\]
where $\delta=\epsilon/128$,
$\delta_B=\delta_G=\epsilon/(32R)$, $\delta_C=\epsilon/(16R^2)$.
Choose $\widehat V$ orthonormal, $\|\widehat G\|_*\le\sqrt2$ and
$\widehat C\succeq0$, $\operatorname{tr}\widehat C\le2$.
The last two covers come from Lemma~\ref{parameter:lem:multiscale};
recenter half-radius covers at admissible points to keep these constraints,
and pad all fields to public maximum lengths.
The decoder minimizes
\begin{equation}
 \widehat f(A,J,E)=\langle\widehat B,A\rangle+
 \langle\widehat G,J+E\rangle+\tfrac12\operatorname{tr}(H\widehat CH^\top)
 \label{polylog:eq:decoded-objective}
\end{equation}
on the compact set
\begin{align}
 H&=\widehat VA+J+E,\quad\|A\|_F\le R,\quad
 \operatorname{rank}J\le1,\quad\|J\|_F\le R,\nonumber\\
 \|E\|_F&\le\delta R,\quad Hx=p,\quad
 \operatorname{rank}H\le r,\quad\|H\|_F\le R .
 \label{polylog:eq:decoder-domain}
\end{align}
It contains $H_Q$: use $A=V^\top H_Q$, $J=(I-VV^\top)H_Q$,
$E=(V-\widehat V)A$. The residual range of $J$ is at most one-dimensional
and orthogonal projection gives its norm bound.
The three gradient errors are controlled in different norms: the projected
part uses the Frobenius-norm approximation $\widehat B$, the rank-one residual
uses the operator-norm approximation $\widehat G$, and the small frame error
uses the Frobenius bound on $G-\widehat G$.
Throughout this domain $\|J\|_*\le R$,
$\|G-\widehat G\|_F\le2\sqrt2$, so
\begin{align}
 |\widehat f-f(H)|
 &\le\delta_BR+\delta_GR+2\sqrt2\delta R+\tfrac12\delta_CR^2\nonumber\\
 &=\left(\frac3{32}+\frac{\sqrt6}{64}\right)\epsilon<\epsilon/4 .
 \label{polylog:eq:uniform-code-error}
\end{align}
Comparison with $H_Q$ gives $f(H)<\epsilon$ with the original legality.

The operator fields cost $O(F_C)$, padding $G$ to $n\times n$.
The other two covers have at most
$(1+2\sqrt d/\delta)^{md}$ and $(1+2\sqrt2/\delta_B)^{nd}$ points.
Since $d\le C\epsilon^{-2}\mathcal L^2$, their log factors are
$O(\mathcal L)$, and
\begin{equation}
 B\le CF_C+Cn\min\{m,r+\epsilon^{-1}\}\mathcal L^3
 \le C\mathcal L^3(F_C+nr).
 \label{polylog:eq:code-rate}
\end{equation}
Use $n\min\{m,r+\epsilon^{-1}\}\le nr+n\min\{n,\epsilon^{-1}\}$
and $F_C\ge c n\min\{n,\epsilon^{-1}\}$; also $F_R\ge nr$
on this rank range.
For $r>\epsilon^{-2}$, the Frobenius-gradient branch of
Theorem~\ref{parameter:thm:upper} costs $O(F_C+F_F)$ with
$F_F=nm\log_2(1+1/(m\epsilon^2))\le n/((\ln2)\epsilon^2)\le2F_R$.
For $r=1$, its operator-gradient branch costs $O(F_C)$.
Both use the same constrained decoder.
\end{proof}

\subsection{The lower bound over the complete class}
\label{selected:sec:lower}
Covariance histories below have zero residual and rank-one safe
oracles. Gradient histories have bounded nonzero residual and use
the allowed rank. Both force a successful response to reveal
private directions, even when the retained message encodes them jointly.
We verify the constructions and their recovery conditions, then apply
the two frame source bounds used in the main-text proof.
The dimension threshold $N_\beta$ absorbs the subtraction in the
covariance information bound. For gradient information, $\delta_0$
marks the branch where $v=\log_2(1/(\epsilon\sqrt r))\ge25$.
In the other branch the auxiliary frame rank is
$q=\lfloor b_1/\epsilon^2\rfloor$; the choices of $b_1$ and
$\epsilon_1$ below keep $q\ge b_1/(2\epsilon^2)$ and
$\epsilon\sqrt{q+1}\le1/4096$, as verified at the end of the proof.
Fix $0<\beta<1/2$ and constants
\begin{gather}
 s_\beta=1-2\beta,\qquad A_0=4,\qquad\delta_0=2^{-25},\qquad
 b_1=\min\{\delta_0^2/(8A_0),8192^{-2}\}=2^{-55},\nonumber\\
 \epsilon_1=\min\{8192^{-1},\sqrt{b_1/2}\}=2^{-28},\qquad
 N_\beta=\left\lceil\max\{8192,512/\sqrt{s_\beta}\}\right\rceil.
 \label{middle:eq:comparable-thresholds}
\end{gather}

\label{middle:cor:uniform-lower}
\begin{proof}[Proof of the lower bound in Theorem~\ref{polylog:thm:full}]
We prove $B_{\rm full}\ge c_\beta(F_C+F_R)$ under the theorem's
assumptions, in fact for every $\sqrt2\le R\le\sqrt3$.
The constant is uniform in $m/r$, and the argument permits arbitrary
joint randomized messages with success for each fixed history and
promised query. It suffices to use $m=r$:
embed an $r$-output history in $m$ outputs with zero extra residual
and target coordinates, then restrict each decoded answer to its
first $r$ rows. Rank and norm decrease, exact fit remains valid,
and old loss decreases by the discarded nonnegative quadratic term.
The oracle embeds unchanged.

All constructions have $C\succeq0$, $G\ker C=0$,
$\operatorname{tr}C\le2$ and
$\operatorname{tr}(GC^\dagger G^\top)\le1$.
They are finite regression histories: for positive eigenpairs
$(\lambda_j,e_j)$ of $C$, choose $j$ uniformly among its $s_0$
positive eigenvalues and set
$X=\sqrt{s_0\lambda_j}e_j$, $Y=W_0X-GC^\dagger X$.
These give the required covariance, gradient, and energy bounds.

\paragraph{Covariance information.}
For a row isometry $V\in\mathbb R^{q\times d}$, with $q+d\le n$,
use the common family
\begin{equation}
 C=\frac1q\begin{pmatrix}I_q&-V\\-V^\top&V^\top V\end{pmatrix}
   =\frac1q(-I_q,V)^\top(-I_q,V),\qquad G=0.
 \label{parameter:eq:graph-covariance}
\end{equation}
It has trace two. Each fixed query $(x,p)=(e_j,e_1)$ in the first
input block admits the rank-one, zero-loss oracle with first row
$(e_j,V^\top e_j)$ and norm $\sqrt2$. A successful answer's first row
$(a,b)$ satisfies
\begin{equation}
 a_j=1,\qquad\|a\|^2+\|b\|^2\le R^2,\qquad
 \|a-Vb\|\le\delta:=\sqrt{2q\epsilon}.
 \label{parameter:eq:graph-recovery}
\end{equation}

At fine precision, take $q=d=2\lfloor n/4\rfloor$ and Haar
orthogonal $V$. Run the decoder on the $q$ coordinate queries,
adjoining independent decoder coins to the auxiliary randomness.
If $N_s$ counts successes, $\mathbb E(q-N_s)\le\beta q$, hence
$\Pr\{N_s\ge q/2\}\ge1-2\beta=s_\beta$.
Fix a decoded collection and $g=q/2$ successful queries $J$, and
stack their first-row blocks into $A,B$. The selector with columns
$e_j$, $j\in J$, has operator norm one and inner product $g$ with $A$.
Therefore
\[
 \|A\|_*\ge g,\quad\|B\|_{\mathrm F}\le R\sqrt g,\quad
 \|A-VB\|_{\mathrm F}\le\delta\sqrt g,\quad
 \|B\|_*\ge g(1-\delta).
\]
For $\delta\le1/2$, singular values at most $(1-\delta)/2$
contribute at most $g(1-\delta)/2$ to $\|B\|_*$.
Cauchy--Schwarz forces at least $g/(16R^2)$ singular values above
$1/4$. Set $k=\lfloor g/(32R^2)\rfloor$, which is at least
$g/(64R^2)$ for $q\ge2048$. A fixed choice of $k$ singular
directions supplies a frame $W$ and a matrix $D$ with
\begin{equation}
 \|VW-D\|_{\mathrm F}\le4\delta\sqrt g.
 \label{parameter:eq:frame-recovery}
\end{equation}
Explicitly, $W$ is the left singular frame of $B$ and $D$ is
$A$ times its corresponding right frame and inverse singular values.
For each fixed decoded collection and $J$, set
$e^2=16\delta^2g/k$. The quadratic score of $VW$ has value $k$,
and the common response $D$ has deficit at most $ke^2$.
For every fixed $W$, Haar invariance gives the same frame law
for $VW$, so \eqref{parameter:eq:frame-profile} is uniform in
the extracted $W$. Apply Theorem~\ref{framework:thm:source-mass}
separately to each $J$, then union over at most $2^q$ such subsets.
Equation~\eqref{framework:eq:structural-information} gives
\begin{equation}
 B\ge s_\beta\left[
 \frac{k(q-k)}4\log_2\frac1{2\sqrt2e}-\frac k2-q\right]-1.
 \label{parameter:eq:fine-information}
\end{equation}
For $\epsilon\le2^{-32}/n$, put
$v=\log_2(1/(n\epsilon))\ge32$.
Since $e^2\le3072n\epsilon$,
$\log_2(1/(2\sqrt2e))\ge v/4$.
The bounds $q/384\le k\le q/128$ and $q\ge2048$ make the
bracket in \eqref{parameter:eq:fine-information} at least
$q^2v/24576$.
The threshold $N_\beta$ also gives $q\ge n/4$ and
$q\ge128/\sqrt{s_\beta}$, absorbing the remaining subtraction.
Thus $B=\Omega_\beta(n^2\log(1/(n\epsilon)))=\Omega_\beta(F_C)$.

For $1/(1024n)\le\epsilon\le1/8192$, use the same family with
$q=\lfloor1/(4096\epsilon)\rfloor$, $d=n-q$, and Haar row isometry $V$.
Now $1/(8192\epsilon)\le q\le n/4$ and $d-q+1\ge n/2$.
Equation~\eqref{parameter:eq:graph-recovery} and
$\|b\|\le\sqrt{R^2-1}\le\sqrt2$ force
\[
 \left\langle V_j,\frac b{\|b\|}\right\rangle
 \ge\frac{1-\sqrt{2q\epsilon}}{\sqrt2}>\frac25.
\]
Conditioning on preceding rows leaves a sphere of dimension at least
$d-q+1$. Project the decoded unit direction into this space and
multiply it by $2/5$; the quadratic-score deficit is at most $21/25$.
Lemma~\ref{paired:hr:lem:cap}, with $t=1$, $\eta=4/25$ and
tuple size $50$, gives a conditional source exponent of at least
$(d-q+1)/100$ per row.
The source-mass theorem and conditional information chain rule give
\[
 B\ge q\left[\frac{(1-\beta)(d-q+1)}{100\ln2}-1\right]
   =\Omega_\beta(n/\epsilon)=\Omega_\beta(F_C).
\]
At $\epsilon_c=1/(1024n)$ this is $\Omega_\beta(n^2)$;
monotonicity fills the intervening interval
$2^{-32}/n<\epsilon<\epsilon_c$, where $F_C=O(n^2)$.

\paragraph{Rank-dependent information.}
Use one fixed query and a family indexed by
$1\le q\le\min\{r,(n-2)/2\}$. We choose the covariance and gradient
so that every successful response must approximate a hidden $q$-row frame.
The full-history response will have zero old-loss increment; completing the
square will bound every successful response's distance from it. Put
$d=n-2$, $\rho=\sqrt{R^2-1}$, $a=1/1024$,
$c=\sqrt3/2$, $s=1/2$, and for a Haar $q$-row isometry $V$ set
\[
 U=V/\sqrt q,\quad Z=(ce_1,sU),\quad
 P=\operatorname{diag}(1,V^\top V),\quad
 \lambda=a/(q+1),\quad\gamma=\sqrt\lambda,
\]
\[
 \alpha=2\gamma\rho-\lambda\rho^2,\qquad
 C=\operatorname{diag}(\alpha,\lambda P),\qquad G=(0,-\gamma Z).
\]
The input blocks have dimensions $1,1,d$; pad unused output rows
with zeros. Here $\|Z\|_{\mathrm F}=1$, $ZP=Z$, $\alpha>0$,
$\operatorname{tr}C=\alpha+a<2$, and
$\operatorname{tr}(GC^\dagger G^\top)=1$.
For $x=e_{\rm key}$, $p=e_1$, the oracle has key column $e_1$
and response block $\rho Z$. Its rank is at most $q$, its norm is
$R$, and it has exact fit and old increment zero.

For a successful answer with response block $A$, the exact query
fixes the key column to $e_1$. Since $\gamma-\lambda\rho>0$,
square completion gives
\begin{equation}
 f(H)=\frac\lambda2\|AP-\rho Z\|_{\mathrm F}^2
       +(\gamma-\lambda\rho)(\rho-\langle Z,A\rangle).
 \label{parameter:eq:square-completion}
\end{equation}
Since $\|A\|_{\mathrm F}\le\rho$,
$\rho-\langle Z,A\rangle\ge\|A-\rho Z\|_{\mathrm F}^2/(2\rho)$, and hence
\begin{equation}
 \|A-\rho Z\|_{\mathrm F}^2\le\frac{2\rho\epsilon}{\gamma-\lambda\rho}.
 \label{parameter:eq:square-error}
\end{equation}
Take the submatrix of $A$ in its first $q$ rows and last $d$ columns and divide it by
$\rho s$. The decoded $T$ satisfies
$\|U-T\|_{\mathrm F}\le e$, where
\[
 e^2=\frac{8\epsilon}{\rho(\gamma-\lambda\rho)}
 \le272\epsilon\sqrt{q+1}\le512\epsilon\sqrt q;
 \qquad \gamma-\lambda\rho\ge\frac1{34\sqrt{q+1}}.
\]
The unnormalized frame $V^\top$ has the common response
$\sqrt qT^\top$ with squared error at most $qe^2$.
For $q\le d/2$ and $e<1/(2\sqrt2)$,
\eqref{parameter:eq:frame-profile} and
Theorem~\ref{framework:thm:source-mass} therefore give
\begin{equation}
 B\ge(1-\beta)\left[
 \frac{q(d-q)}4\log_2\frac1{2\sqrt2e}-\frac q2\right]-1.
 \label{parameter:eq:intermediate-lower}
\end{equation}

If $\epsilon\sqrt r\le\delta_0$, take
$q_0=\min\{r,\lfloor(n-2)/2\rfloor\}$ and
$v=\log_2(1/(\epsilon\sqrt r))\ge25$.
Then $q_0\ge r/4$, $d-q_0\ge n/4$, and
$\log_2(1/(2\sqrt2e))\ge v/4$. These bounds absorb the subtractions in
\eqref{parameter:eq:intermediate-lower} and give
$B=\Omega_\beta(nrv)=\Omega_\beta(F_R)$, using
$\log_2(1+1/(r\epsilon^2))\le3v$.

Otherwise take $q=\lfloor b_1/\epsilon^2\rfloor$.
The constants in~\eqref{middle:eq:comparable-thresholds} ensure
$b_1/(2\epsilon^2)\le q\le b_1/\epsilon^2$,
$q<r/(8A_0)$, $q\le n/32$, and
$\epsilon\sqrt{q+1}\le\sqrt{2b_1}\le1/4096$.
Now $e^2\le512\epsilon\sqrt q\le512\sqrt{b_1}=2^{-18.5}$,
so the same bound \eqref{parameter:eq:intermediate-lower} gives
$B=\Omega_\beta(q(d-q))
=\Omega_\beta(n/\epsilon^2)=\Omega_\beta(F_R)$.
The two cases exhaust the gradient precision range. All histories
have the same original rank, norm, fit, and safe-oracle promise;
taking the larger of the $F_C$ and $F_R$ bounds loses at most a
factor two against their sum.
\end{proof}

The recovery conditions also give a direct proof: for each fixed
decoded response, apply the conditional spherical small-ball or cap
bounds to its compatible histories, union over the query subsets,
and use Lemma~\ref{selected:lem:information}. This yields the same rates.

\subsection{Comparison with coefficient encoders}
\label{selected:sec:regression-benchmarks}
All codes here retain their state before the query and satisfy the
same fit, rank and radius constraints. Direct Euclidean nets cost
$O((n^2+mn)\log(2/\epsilon))$.

Zero-padding rectangular matrices, the Schatten entropy estimate
of \cite[Theorem~1.1]{hinrichs2017entropy} gives the sharper coefficient bound
\begin{equation}
 U_{\rm coeff}=O\!\left[
 F_C+\min\left\{
 n^2\log_2\left(1+\frac{\sqrt r}{n\epsilon}\right),
 n^2\log_2\left(1+\frac1{n\epsilon^2}\right)
 \right\}\right].
 \label{selected:eq:coefficient-rate}
\end{equation}
The accuracies and decoder of Theorem~\ref{parameter:thm:upper}
give its protective guarantee. For $m=n\ge\epsilon^{-2}$ and
$r\asymp\epsilon^{-a}$, $0<a<2$, this is $n\sqrt r/\epsilon$.
The ratio of our common-space bound to it is
$O(\epsilon^{a/2}\mathcal L^3+\epsilon^{1-a/2}\mathcal L^3)=o(1)$;
the ratio to direct storage $n^2\mathcal L$ also vanishes.
The other coefficient codes remain available outside this regime.

Avron--Clarkson--Woodruff~\cite[Theorem~52 and Lemma~51]{avron2017regularized}
also use an output space for regularized multiresponse regression,
governed by design rank $\operatorname{rank}C$, which may equal $n$
independently of executed rank $r$.
Woodruff~\cite[Theorem~4]{woodruff2014} studies low-rank projection
for relative Frobenius approximation. Here the common space handles
later queries and every norm multiplier; the matching lower constructions
concern those same executed-response requirements.

\section{Anchored responses and the tolerance-window converse}
\label{paired:sec:oracle-proof}\label{paired:sec:proof}
The tolerance window concerns the gain available from associations
after one output direction is prescribed. We first compute this
anchored oracle. The same calculation will later compare an encoded
response space with the full-history optimum.

\subsection{The anchored quadratic oracle}
\label{paired:sec:anchored-oracle}
For a unit anchor $h$, let $P_h=hh^\top$ and
$s=\min\{r-1,m-1,d\}$. For $G\succeq0$ define
\[
 \Phi_{h,r}(G)=h^\top Gh+
 \sum_{j=1}^{\min\{r-1,m-1\}}
 \lambda_j\!\left((I-P_h)G(I-P_h)|_{h^\perp}\right).
\]
Put $\mathcal A_{h,r}(T)=P_hT+((I-P_h)T)_s$ and
$q_{h,r}(T)^2=\Phi_{h,r}(TT^\top)=\|\mathcal A_{h,r}(T)\|_F^2$.
As before, a subscript $s$ denotes best rank-$s$ approximation.
Write $\psi_b(z)=z^2/2$ for $z\le b$ and
$\psi_b(z)=bz-b^2/2$ otherwise.

\begin{proposition}[Anchored oracle and response-space loss]
\label{paired:prop:oracle}\label{relaxation:prop:oracle}
For $f_T(W)=\|W\|_F^2/2-\langle T,W\rangle$, the minimum over
$\operatorname{rank}[h,W]\le r$, $\|W\|_F\le b$ is
$-\psi_b(q_{h,r}(T))$, attained by
$\min\{1,b/q_{h,r}(T)\}\mathcal A_{h,r}(T)$; use zero if $q_{h,r}(T)=0$.
If $\|T\|_F\le\beta<\sqrt8$ and $b=\sqrt8$, an optimal output
projection $L_*$ containing $h$ has rank at most $r$ and
$W_*=L_*T=\mathcal A_{h,r}(T)$.
For every input projection $\Pi$, set
\begin{equation}
 v_{T,h}(\Pi)=\Phi_{h,r}(TT^\top)-\Phi_{h,r}(T\Pi T^\top).
 \label{relaxation:eq:value-loss}
\end{equation}
The least regret under $W=W\Pi$ is $v_{T,h}(\Pi)/2$, and
\begin{equation}
 2\{f_T(L_*T\Pi)-f_T(W_*)\}
 =\|L_*T(I-\Pi)\|_F^2\ge v_{T,h}(\Pi).
 \label{relaxation:eq:projection-regret}
\end{equation}
\end{proposition}
\begin{proof}
The anchor spends one rank, since
$\operatorname{rank}[h,W]=1+\operatorname{rank}((I-P_h)W)$.
Among anchored output spaces of dimension at most $r$, the largest
captured energy is $\Phi_{h,r}(TT^\top)$, attained by the displayed
truncation. At free-block norm $u$, the largest inner product with
$T$ is $u q_{h,r}(T)$; minimizing $u^2/2-uq_{h,r}(T)$ on $[0,b]$
gives the clipped oracle. In the inactive-radius case apply the
same calculation to $T\Pi$. Finally
$\langle T,L_*T\Pi\rangle=\|L_*T\Pi\|_F^2$; orthogonal splitting
over $\Pi$ and $I-\Pi$ gives~\eqref{relaxation:eq:projection-regret}.
\end{proof}

In the inactive-radius case, for the quadratic score
$g_T(W)=2\langle T,W\rangle-\|W\|_F^2$,
the common framework therefore has
\[
 J_\lambda(T_1,\ldots,T_n)
 =\sum_i\lambda_i\Phi_{h,r}(T_iT_i^\top)
       -\Phi_{h,r}(\overline T\overline T^\top),
 \qquad \overline T=\sum_i\lambda_iT_i.
\]
Thus a retained input space is useful precisely when it preserves
the anchored gain; the maximizing output plane may change.

\subsection{Paired histories and the known-query baseline}
\label{paired:sec:finite-regression}
The hard histories repeat the requested output on two rows whose
associations have opposite signs. Let
$\Sigma_{i,\pm}=\left(\begin{smallmatrix}1&\pm cz_i^\top\\
\pm cz_i&I_d\end{smallmatrix}\right)$, $\|z_i\|=1$, $0<c<1$,
$Z=[z_i^\top]$, and $G=[g_0,F]$.
Set $S=2^{-1/2}[I_k;I_k]$, $J=2^{-1/2}[I_k;-I_k]$.
A unit query $v\in\mathbb R^k$ prescribes $p=Sv$, with
\begin{align}
 q_{Z,G}(H)&=\langle G,H\rangle+
 \tfrac12\sum_{i,\pm}h_{i,\pm}^\top\Sigma_{i,\pm}h_{i,\pm},
 \label{paired:eq:increment}\\
 \mathcal F_{v,r,R}&=\{H=[p,X]:\operatorname{rank}H\le r,\ \|H\|_F\le R\}.
 \label{paired:eq:feasible}
\end{align}
Put $P_p=pp^\top$, $T_v=F+cJ\operatorname{diag}(v)Z$,
$\mathcal A_r=\mathcal A_{p,r}$, $q_r=q_{p,r}$ and
$b=\sqrt{R^2-1}$. For arbitrary $G$, $R\ge1$ and $r\ge1$,
the proposition gives
\begin{align}
 H_r^*&=[p,-\lambda_r\mathcal A_r(T_v)],
 &\lambda_r&=\min\{1,b/q_r(T_v)\},\nonumber\\
 q_r^*(v)&=\tfrac12+g_0^\top p-\psi_b(q_r(T_v)),
 &q_r^*(v)-q_\infty^*(v)&=\psi_b(\|T_v\|_F)-\psi_b(q_r(T_v)).
 \label{paired:eq:oracle}
\end{align}
The free block is zero when $q_r(T_v)=0$.
Here $P_pT_v=P_pF$: the parallel component uses the mandatory rank.
For the memory bounds take
\begin{equation}
 \mathcal B_{c,\Gamma}
 =\{(Z,G):\|z_i\|=1,\ g_0=0,\ \|F\|_F\le\Gamma\},
 \qquad\Gamma=3c/2,\quad R=3,\quad\beta=c+\Gamma.
 \label{paired:eq:class}
\end{equation}
The oracle's free block has norm at most $\beta<\sqrt8$. Write
$B_r^{\mathrm{after}}$ and $B_r^{\mathrm{before}}$ for the
paired-class costs under the common timing convention, requiring
\begin{equation}
 \Pr\{q_{Z,G}(H)-q_r^*(v)\le\varepsilon\}\ge1-\delta
 \quad\text{for every fixed history and unit }v.
 \label{paired:eq:guarantee}
\end{equation}
Both costs compare with the oracle's full gain.

\paragraph{Finite realization.}
\label{paired:sec:known-task}
Choose output row $j$ uniformly, observe through $a_j=\sqrt{2k}\,e_j$,
and choose $x=\pm\sqrt{d+1}\Sigma_j^{1/2}e_\ell$ uniformly over signs
and $\ell=0,\ldots,d$. With $\theta_j=\Sigma_j^{-1}g_j$, set
$y=a_j^\top W_0x-\sqrt{2k}\theta_j^\top x$.
Expanding the half-squared residual gives~\eqref{paired:eq:increment}
at the same public $W_0$. This construction also realizes arbitrary
positive-definite row covariances used below.

\begin{lemma}[Known tasks throughout the critical window]
\label{paired:lem:known-window}
For the class \eqref{paired:eq:class}, $d\ge4$, $k\ge1$,
$2\le r\le\min\{2k,d+1\}$, $t=\min\{r-1,k,d\}$, and
$3c^2/8\le\varepsilon\le5c^2/8$,
\[
 B_r^{\mathrm{before}}(\varepsilon,\delta)
       =\Theta_\delta(t(k+d)),\qquad 0<\delta\le1/4.
\]
\end{lemma}
\begin{proof}
Encode $W_*=\mathcal A_r(T_v)$ by separately rounding its parallel
vector and rank-$s$ perpendicular block, then projecting radially into
the radius-$\beta$ ball. The norm-ball and rank covers in
Section~\ref{parameter:sec:codes} have total exponent
$d+s(2k+d)$ and give error $\|W-W_*\|_F\le c/100$.
The rounded center satisfies $\operatorname{rank}[p,W]\le r$ and has regret at most
$2\beta(c/100)<3c^2/8$. Since $s\le2t$ and $\beta/c=5/2$,
its width is $O(t(k+d))$. Execute $[p,-W]$.
For the converse fix $v=\mathbf1/\sqrt k$, choose unit-row $Z$ of
rank at most $t$, and put $Y=Z/\sqrt k$, $F=\Gamma JY$.
The optimal response $W$ is $T=\beta JY$.
For a decoded response $W$, put $V=J^\top W/\beta$. Success forces
$1+\|V\|_F^2-2\langle Y,V\rangle\le2\varepsilon/\beta^2=1-\zeta$
with $\zeta\ge4/5$, hence
$\langle Y,V/\|V\|_F\rangle\ge\sqrt\zeta$.
Lemma~\ref{tools:lem:low-rank-priors} gives the lower bound.
\end{proof}

\subsection{The rank-dependent information lower bound}
\label{paired:subsec:rank-lower}
\begin{theorem}[Rank-dependent lower bounds]
\label{paired:hr:thm:lower}
For the class \eqref{paired:eq:class}, $d\ge4$, $k\ge1$,
$2\le r\le\min\{2k,d+1\}$, $t=\min\{r-1,k,d\}$,
and fixed $0<\delta\le1/4$,
\begin{align}
 B_r^{\mathrm{after}}(c^2(1-\kappa)/2,\delta)
 &\ge c_\delta\{t(k+d)+kd\kappa+d\sqrt{kt}\},
 &&0\le\kappa\le1/4, \label{paired:hr:eq:lower-strict}\\
 B_r^{\mathrm{after}}(c^2(1+\Delta)/2,\delta)
 &\ge c_\delta\left\{t(k+d)+
                 d\min\{\sqrt{kt},t/\Delta\}\right\},
 &&0<\Delta\le1/4. \label{paired:hr:eq:lower-relaxed}
\end{align}
The constants are independent of rank and aspect ratio.
\end{theorem}

The known-query bound supplies
\begin{equation}
 B_r^{\mathrm{after}}\ge B_r^{\mathrm{before}}\ge c_\delta t(k+d).
 \label{paired:hr:eq:known-lower}
\end{equation}
For the additional cost, each query will require a different hidden
frame. The finite-mixture calculation in Lemma~\ref{paired:hr:lem:cap}
then supplies the source exponent.
\begin{proof}[Proof of Theorem~\ref{paired:hr:thm:lower}]
First suppose $t\le\min\{k,d\}/8$, so $r-1=t$.
Choose an active-row count $N\ge2t$ as follows. When $N\le d/2$,
the first $N$ rows of $Z$ form a Haar orthonormal frame. Otherwise
$N$ is a multiple of $d$, and these rows are independent Haar
orthogonal $d\times d$ blocks. Fix the remaining rows and put
$h=\Gamma/\sqrt N$, $F=hJE_NZ$, where $E_N$ selects the active
rows. Then $\|F\|_F=\Gamma$.

Query disjoint groups $I$ of $t$ active rows using
$v_I=\mathbf1_I/\sqrt t$. In the orthonormal case there are at
least $N/(2t)$ groups. In each full-basis block use only its first
$\lfloor d/(2t)\rfloor$ groups, giving at least $N/(4t)$ overall.
The queries are fixed independently of the hidden directions.
Conditional on earlier queried groups, each current group remains a
Haar $t$-frame with $D-t+1\ge d/2$.

\paragraph{Regret forces a common center for the queried frame.}
Write $P_I=Z_I^\top Z_I$, $a=c^2/t+2ch/\sqrt t$ and
$T_I=F+cJ\operatorname{diag}(v_I)Z$. Its right Gram is
\[
 T_I^\top T_I=
 \begin{cases}
 h^2P_{\mathrm{active}}+aP_I,&N\le d/2,\\
 (\Gamma^2/d)I_d+aP_I,&N\text{ is a multiple of }d.
 \end{cases}
\]
With $\lambda_0=h^2$ or $\Gamma^2/d$, respectively, the rank-$r$
oracle energy is
\begin{equation}
 \Phi_{p,r}(T_IT_I^\top)=t\lambda_0+c^2+2ch\sqrt t.
 \label{paired:hr:eq:block-oracle}
\end{equation}
Indeed, $T_I$ lies in the $J$ output space, perpendicular to the
mandatory column $p=Sv_I$, and its leading $t$ singular directions
are the queried frame. Its norm is at most $c+\Gamma$.

For any legal response $W$, put $B=J^\top W$. The mandatory
column and $J^\top p=0$ imply $\operatorname{rank}B\le t$.
Projection to the $J$ output space preserves the target inner
product and decreases the squared norm. In these coordinates,
the queried target block is $a_0Z_I$, where $a_0=h+c/\sqrt t$.
The remaining target block has right Gram at most
$\lambda_0 I_d$. Its gain against a rank-at-most-$t$ matrix is
therefore at most $t\lambda_0$, by completing the square on that
matrix's row space. Hence
\[
 2\langle T_I,W\rangle-\|W\|_F^2
 \le t\lambda_0+2a_0\langle Z_I,B_I\rangle-\|B_I\|_F^2.
\]
Subtract this bound from the oracle energy. Regret at most
$c^2(1-\kappa)/2$ forces
\begin{equation}
 \|Z_I-B_I/a_0\|_F^2\le t(1-\eta_N),\qquad
 \eta_N=
 \frac{\kappa+3\sqrt{t/N}}
      {1+3\sqrt{t/N}+(9/4)t/N},
 \label{paired:hr:eq:block-threshold}
\end{equation}
whenever $\eta_N>0$.

For $U=Z_I^\top$, take the quadratic score of
Lemma~\ref{paired:hr:lem:cap} and action $C=B_I^\top/a_0$.
The preceding inequality gives deficit at most $t(1-\eta_N)$.
The other-row gain bound holds for every completion, so all current
blocks compatible with this response lie in this same score ball.

\paragraph{The groups accumulate information.}
After conditioning on earlier groups, project the score action into
the remaining input space. This increases its score and leaves a
Haar source with $D-t+1\ge d/2$, $D\le d$.
Lemma~\ref{paired:hr:lem:cap}, at $n=\lceil8/\eta_N\rceil$, and
Theorem~\ref{framework:thm:source-mass} give source mass at most
$e^{-dt\eta_N/16}$ for the entire success set.
Lemma~\ref{framework:lem:information} charges each group
$(1-\delta)dt\eta_N/(16\ln2)-1$ bits.
For $dt\eta_N\ge64$, summing over $N/(4t)$ groups yields
\begin{equation}
 B\ge c_\delta Nd\eta_N.
 \label{paired:hr:eq:effective-lower}
\end{equation}
For $dt\eta_N<64$, the known-query baseline gives the same order
because $Nd\eta_N<64k\le64t(k+d)$.
This conditional accounting uses one joint message and averaged
per-query success; no common successful random seed is required.

\paragraph{Choosing the active rows.}
For every $n_0\in[8t,k]$ there is an admissible
$N\in[n_0/3,n_0]$: take $\lfloor n_0\rfloor$ if
$n_0\le d/2$, $\lfloor d/2\rfloor$ if $d/2<n_0<d$, and
$d\lfloor n_0/d\rfloor$ if $n_0\ge d$.
For $\kappa\ge0$, choose $n_0=k$ in
\eqref{paired:hr:eq:effective-lower}. Since
$N\ge(8/3)t$, the denominator in $\eta_N$ is bounded above
by an absolute constant, and
$\eta_N\gtrsim\kappa+\sqrt{t/k}$. This gives
$\Omega_\delta(kd\kappa+d\sqrt{kt})$.
For $\kappa=-\Delta$, choose $n_0=\min\{k,t/\Delta^2\}$.
It lies in $[8t,k]$, and $x=\sqrt{t/N}$ satisfies
$\Delta\le x$ and $N\ge(8/3)t$. Therefore
\[
 \eta_N\ge\frac{2x}{1+3x+(9/4)x^2}\gtrsim x,
\]
which gives
$\Omega_\delta(d\min\{\sqrt{kt},t/\Delta\})$.
Combining either bound with~\eqref{paired:hr:eq:known-lower} proves
the claim in this range. If $t>\min\{k,d\}/8$, the baseline already
exceeds $kd/8$, while all additional terms are $O(kd)$.
\end{proof}

The general code below, restricted to $A=c[Z;-Z]$ and $p=Sv$,
matches these bounds in the range of
Theorem~\ref{relaxation:thm:window}. At the endpoint $k=1$, $r=2$
and $t=1$, constant-precision coding of the full history and
Lemma~\ref{paired:lem:known-window} give $\Theta_\delta(d)$
throughout the window.

\section{Finite codes for the tolerance window and shared rows}
\label{relaxation:sec:proof}
Appendix~\ref{paired:sec:proof} established the memory lower bound.
For the matching upper bound, we retain an input space whose best legal
response has regret strictly below the required tolerance, then use that
margin to pay for rounding its directions and coefficients.

Use Theorem~\ref{relaxation:thm:window}'s parameters:
$m=2k$, $\Gamma=3c/2$, $\beta=5c/2$ and $t=\min\{r-1,k,d\}$.
More generally allow
$\Sigma_i=\left(\begin{smallmatrix}\nu_i&a_i^\top\\a_i&I_d\end{smallmatrix}\right)$,
$\nu_i>\|a_i\|^2$, and $G=[g_0,F]$, with $A$ having rows $a_i^\top$. Then
\begin{align}
 q_{A,G}([p,-W])&=K(p)+f_{T_p}(W),
 &f_T(W)&=\tfrac12\|W\|_F^2-\langle T,W\rangle,\nonumber\\
 T_p&=F+C_p,\quad C_p=\operatorname{diag}(p)A,
 &K(p)&=g_0^\top p+\tfrac12\sum_i\nu_i p_i^2.
 \label{relaxation:eq:quadratic}
\end{align}
The finite realization in Appendix~\ref{paired:sec:proof} uses
$2m(d+1)$ signed examples. The constant $K(p)$ cancels from regret,
so neither $g_0$ nor the $\nu_i$ need be stored. Moreover,
$\|C_p\|_F^2=\sum_i p_i^2\|a_i\|^2\le c^2$ and $\|T_p\|_F\le\beta$.
Proposition~\ref{relaxation:prop:oracle} gives the comparator value
$K(p)-\Phi_{p,r}(T_pT_p^\top)/2$.

\subsection{A decoder that spends the retained gain}
\label{relaxation:subsec:decoder}
Suppose a finite message specifies an input projection $\Pi$, an estimate
$\widetilde T$, and a continuous nonnegative certificate $\mathcal P$
such that $|\langle\widetilde T-T,W\rangle|\le\mathcal P(W)$ for $W=W\Pi$.
For a unit rank anchor $h$, let $\overline W$ maximize
$2\langle\widetilde T,W\rangle-\|W\|_F^2-2\mathcal P(W)$
over that input space, $\operatorname{rank}[h,W]\le r$ and
$\|W\|_F\le\beta$, fixing a measurable selection on this compact set.
Comparing its certified objective with the true restricted optimum
$W^\Pi=L_\Pi T\Pi$, where $L_\Pi$ is an optimal output projection
containing $h$, shows that the true gain of $\overline W$
is at least that of $W^\Pi$ minus $4\mathcal P(W^\Pi)$.
Relative to the full-space oracle $W_*$, this gives
\begin{equation}
 2\{f_T(\overline W)-f_T(W_*)\}
 \le v_{T,h}(\Pi)+4\mathcal P(W^\Pi).
 \label{relaxation:eq:certified-comparison}
\end{equation}
The same comparison with any feasible $W^\circ=W^\circ\Pi$ replaces
$v_{T,h}(\Pi)$ by its twice-regret. In particular one may use
$\|L_*T(I-\Pi)\|_F^2+4\mathcal P(L_*T\Pi)$.
Every output obeys the rank and norm constraints.

If $\Pi,F\Pi,A\Pi$ are public and $v_{T_p,p}(\Pi)\le2\varepsilon$
for all histories and queries, this is a zero-bit code.
Private projected coefficients must instead be encoded.
Two boundary codes will be useful: the known-query action net costs
$O(t(k+d))$ for regret below $3c^2/8$; rounding every association row
and the gradient to $\eta=c^2/(12\beta)$ gives target error at most
$2\eta$ and, by~\eqref{relaxation:eq:certified-comparison},
regret at most $4\beta\eta=c^2/3$ at width $O(kd)$, uniformly in $c$.

\subsection{A rotated finite frame}
Block-dependent precision controls gradient error. Public rotation
then spreads leakage into the omitted directions, so the cost of
rounding depends on captured energy rather than a uniformly fine net.

\begin{lemma}[Randomly rotated block nets]
\label{paired:lf:lem:rotated-net}
Let $V=[V_0,\ldots,V_m]\in\R^{D\times q}$ have orthonormal columns,
with block sizes $n_j$, $q<D$, and $0<\eta_j<1$. There is an indexed
net of orthonormal frames of size
$N\le\prod_j(1+4/\eta_j)^{Dn_j}$. Rotate it by an independent Haar
orthogonal matrix and select its first center $\widehat V$ satisfying
$\|V_j-\widehat V_j\|_\op\le\eta_j$ for every $j$.
Put $\Pi=VV^\top$, $\widehat\Pi=\widehat V\widehat V^\top$.
For fixed compatible $X=X\Pi$, $Y=Y(I-\Pi)$, and $B$,
\begin{align}
 \E\langle X\widehat\Pi,Y\rangle&=0,\nonumber\\
 \E\langle X\widehat\Pi,Y\rangle^2
 &\le\frac{\|Y\|_F^2}{D-q}\E\|X(I-\widehat\Pi)\|_F^2,
 \label{paired:lf:eq:rotation-moment}\\
 \E\|B(I-\Pi)\widehat\Pi\|_F^2
 &\le\frac{\sum_jn_j\eta_j^2}{D-q}\|B(I-\Pi)\|_F^2.
 \label{paired:lf:eq:rotation-capture}
\end{align}
Expectations are over the final rotation, with $V,X,Y,B$ fixed.
\end{lemma}
\begin{proof}
A maximal Stiefel packing for
$\max_j\|V_j-\widetilde V_j\|_{\mathrm{op}}/\eta_j$, at separation
greater than one, is a cover. Disjoint ambient product balls of radii
$\eta_j/2$ lie in balls of radii $1+\eta_j/2$, giving the cardinality.
An orthogonal map fixing $V$ preserves both the selection distances
and the chosen index, so the law of $\widehat\Pi$ is invariant on
$V^\perp$. Average over an additional Haar rotation $O$ there.
With $A=X\widehat\Pi(I-\Pi)$, the cross term becomes
$\langle AO^\top,Y\rangle$, of mean zero and variance
$\|Y^\top A\|_F^2/(D-q)\le\|Y\|_F^2\|A\|_F^2/(D-q)$.
On $\operatorname{range}\Pi$,
$(I-\Pi\widehat\Pi\Pi)^2\succeq0$ gives
$\|A\|_F^2\le\|X(I-\widehat\Pi)\|_F^2$.
Finally $\mathbb E[(I-\Pi)\widehat\Pi(I-\Pi)]$ is scalar on
$V^\perp$, with trace at most
$\|(I-\Pi)\widehat V\|_F^2\le\sum_jn_j\eta_j^2$.
These are the two asserted moments.
\end{proof}

\subsection{The finite code for the tolerance window}
\begin{lemma}[Finite code with separate coefficient weights and rank anchor]
\label{relaxation:lem:code}\label{geometry:lem:decoupled}
Let $|\kappa|\le1/4$ and
$\sqrt{r/k}\le\lambda\le\lambda_{\max}=1/100$.
A query-blind encoder uses at most
\begin{equation}
 C_\delta\left\{\frac{r(k+d)}{\lambda}
                   +kd(\kappa+4\lambda)_+\right\}
 \label{relaxation:eq:code-cost}
\end{equation}
bits. Given unit vectors $(p,h)$, its decoder returns
$\overline W$ with $\operatorname{rank}[h,\overline W]\le r$
and $\|\overline W\|_F\le\beta$. For each fixed history and pair
$(p,h)$, with probability at least $1-\delta$,
\begin{equation}
 2\left\{f_{T_p}(\overline W)
       -\min_{\substack{\operatorname{rank}[h,W]\le r\\
                         \|W\|_F\le\sqrt8}}f_{T_p}(W)\right\}
       \le c^2(1-\kappa)-c^2\lambda.
 \label{relaxation:eq:code-reserve}
\end{equation}
The encoder receives neither vector. The anchor may also be a
deterministic function of history, query, and a separately charged
message fixed before this code's independent randomness.
\end{lemma}

\begin{proof}
Fix a history and $(p,h)$, write $C=C_p$, $T=T_p$,
$n=\|C\|_F^2\le c^2$, and let $L$ be the oracle projection.
Public capture and gradient-band sampling first leave the reserve in
\eqref{relaxation:eq:unrounded-credit}. Rounding the directions will
retain $2c^2\lambda$ of reserve in
\eqref{relaxation:eq:finite-frame-credit}; coefficient rounding then
leaves the $c^2\lambda$ required by the lemma. We use the certified decoder to charge these coefficient errors.

\paragraph{Capture and gradient bands.}
The public capture target includes $4c^2\lambda$ for the later
approximation steps. Put $b=\delta/80$ and $\gamma=\kappa+4\lambda$.
The coefficient $2b$ sets the reserve proportional to the captured association energy in
\eqref{relaxation:eq:unrounded-credit}. Part of that reserve remains
after rounding in \eqref{relaxation:eq:finite-frame-credit}.
For $\gamma\le0$ take $P_0=0$, $q_0=0$; otherwise use an independent
public Haar projection of rank
$q_0=\lceil\max\{80/\delta,2d\gamma/(1-2b)\}\rceil$.
If $q_0>d/4$, use the full-history fallback.
For $q_0>0$, projection moments (Lemma~\ref{response:lem:projection-moments})
and Chebyshev give
$\Pr\{\|CP_0\|_F^2<q_0n/(2d)\}\le8/q_0\le\delta/10$.
On the complementary event $\mathcal E_1$,
$c^2-n+(1-2b)\|CP_0\|_F^2\ge c^2\gamma$:
for $\gamma>0$ the left side is at least $c^2-n+\gamma n$;
for $\gamma\le0$ it is nonnegative. Thus unused association energy
$c^2-n$ contributes to the same reserve as public capture.

The two thresholds separate fully retained directions, sampled middle
bands, and the omitted tail. In $P_0^\perp$ set
$F'=F(I-P_0)$, $C'=C(I-P_0)$ and
\[
 \tau=\frac{c\sqrt\lambda}{100\sqrt r},\qquad
 \tau_-=\frac{c\lambda}{1000\sqrt r}.
\]
Thus $r\tau^2=c^2\lambda/10000$ in the later coefficient budget,
and the omitted tail has norm at most $c\lambda/1000$ after projection
by $L$.
Retain all right singular directions of $F'$ at least $\tau$.
Partition $(\tau_-,\tau)$ into $M=O(\log(2/\lambda))$ dyadic bands
of dimensions $m_j$ and upper endpoints $a_j$, retaining independent
Haar subspaces of dimensions
\[
 q_j=\min\left\{m_j,\left\lceil\max\{80M/\delta,
                   2000m_jra_j^2/(c^2\lambda)\}\right\rceil\right\}.
\]
The sampling floor controls the failure probability across the $M$
bands; the other term gives the trace allowance $c^2\lambda/500$
used below.
The sampled middle subspaces together with the high directions have
projection $\Pi_*$ and dimension $q\le C_\delta r/\lambda$, by
summing gradient energies and using $M^2=O(1/\lambda)$ for the
sampling floors.
If $q>d/4$, use the fallback.

Set $R=I$ on high or fully retained bands, $R=q_jI/(2m_j)$ on other
middle bands, and $R=0$ on singular values at most $\tau_-$.
Projection moments and a union bound give an event $\mathcal E_2$,
of failure cost $\delta/10$, on which
$\|LT(I-P_0-\Pi_*)\|_F^2
 \le\|L(F'+C')(I-R)^{1/2}\|_F^2$.
Let $F_1$ omit the singular values of $F'$ at most $\tau_-$.
Completing the square on the cross term between $LC'$ and $LF_1$
gives a negative squared-norm term for the captured association energy and a positive trace term for the gradient.
The algebraic identity is
\begin{align*}
 &\|LC'\|_F^2-\tfrac12\|LC'R^{1/2}\|_F^2
 +2\operatorname{tr}\{LF_1(I-R)R^\dagger F_1^\top L\}\\
 &\qquad-\|L(F_1+C')(I-R)^{1/2}\|_F^2\\
 &=\|LC'R^{1/2}/\sqrt2-\sqrt2 LF_1(I-R)R^{\dagger/2}\|_F^2
 +\|LF_1(I-R)^{1/2}\|_F^2\ge0,
\end{align*}
which immediately yields
\begin{equation}
 \|L(F_1+C')(I-R)^{1/2}\|_F^2
 \le\|LC'\|_F^2-\tfrac12\|LC'R^{1/2}\|_F^2
 +2\operatorname{tr}\{LF_1(I-R)R^\dagger F_1^\top L\}.
 \label{paired:lf:eq:weighted-credit}
\end{equation}
The trace contribution is at most $c^2\lambda/500$; restoring
$F'-F_1$, whose image under $L$ has norm at most $c\lambda/1000$,
raises the total error bound to $c^2\lambda/100$.
Also $\mathbb E\|LC'\Pi_*\|_F^2\le2\|LC'R^{1/2}\|_F^2$, so Markov,
at cost $\delta/10$, gives an event $\mathcal E_3$ on which
$\|LC'\Pi_*\|_F^2\le(20/\delta)\|LC'R^{1/2}\|_F^2$.
With $\Pi=P_0+\Pi_*$ and $U=\|C\Pi\|_F^2$, these estimates yield
\begin{align}
 \|LT(I-\Pi)\|_F^2
 &\le c^2-[c^2-n+(1-2b)\|CP_0\|_F^2]-2bU+c^2\lambda/100\nonumber\\
 &\le c^2(1-\kappa)-(4-1/100)c^2\lambda-2bU .
 \label{relaxation:eq:unrounded-credit}
\end{align}
Here $2b\le1$ permits adding the association component outside $L$.
Retaining the negative term $-2bU$ provides an energy-proportional
reserve: the direction-rounding and relative-shell coefficient errors
below have terms proportional to the captured association energy.
This reserve absorbs those terms.

\paragraph{Finite directions.}
Split high singular values into $[2^{j-1}\tau,2^j\tau)$, of dimensions
$n_j$, and put the retained middle directions in block zero.
Then $\sum_{j\ge1}4^jn_j\le90000r/\lambda$ and
$n_0\le C_\delta r/\lambda$.
Apply Lemma~\ref{paired:lf:lem:rotated-net} with
$\eta_0=\alpha$, $\eta_j=\alpha2^{-2j}$ and sufficiently small
$\alpha=\alpha(\delta)>0$. The frame index costs $O_\delta(dr/\lambda)$.
For its decoded projection $\widehat\Pi_*$, put $D=d-q_0$;
then $D-q\ge d/2$. If $X=LT\Pi_*$,
\[
 e=\|X(I-\widehat\Pi_*)\|_F^2\le C\alpha^2(c^2\lambda+U):
\]
the gradient leakage has norm at most
$\sqrt r(\tau\eta_0+\sum_{j\ge1}2^j\tau\eta_j)$ and the association
leakage at most $2\alpha\sqrt U$.
Conditioning on $(P_0,\Pi_*)$ (assuming the capture events
$\mathcal E_1,\mathcal E_2,\mathcal E_3$ above hold, each having
failure probability at most $\delta/10$), we now take expectations
over the independent Haar rotation defining $\widehat\Pi_*$.
Put $\widehat\Pi=P_0+\widehat\Pi_*$.
\begin{itemize}
 \item \emph{Event $\mathcal E_4$ (Cross-term leakage):}
 Against $Y=LT(I-P_0-\Pi_*)$,
 Lemma~\ref{paired:lf:lem:rotated-net},
 \eqref{paired:lf:eq:rotation-moment}, bounds the cross-term variance
 by $\beta^2\mathbb E[e]/(D-q)$.
 Since $d\lambda\ge1$ and $\alpha(\delta)$ is small, Chebyshev's
 inequality ensures that with probability at least $1-\delta/10$,
 the cross term increases $\|LT(I-\widehat\Pi)\|_F^2$ by at most
 $(b/4)(c^2\lambda+U)$.
 \item \emph{Event $\mathcal E_5$ (Captured association energy stability):}
 Lemma~\ref{paired:lf:lem:rotated-net},
 \eqref{paired:lf:eq:rotation-capture}, gives
 \[
  \mathbb E\|C'(I-\Pi_*)\widehat\Pi_*\|_F^2
  \le C\alpha^2qc^2/(D-q)\le C_\delta\alpha^2c^2\lambda
 \]
 (since $\lambda^2\ge r/k\ge r/d$).
 By Markov's inequality, with probability at least $1-\delta/10$,
 $\widehat U:=\|C(P_0+\widehat\Pi_*)\|_F^2\le2U+c^2\lambda$.
\end{itemize}
By a union bound, $\mathcal E_1\cap\cdots\cap\mathcal E_5$ holds with
probability at least $1-5(\delta/10)=1-\delta/2$, and on this
intersection $\widehat\Pi=P_0+\widehat\Pi_*$ satisfies
\begin{equation}
 \|LT(I-\widehat\Pi)\|_F^2
 \le c^2(1-\kappa)-2c^2\lambda-\tfrac b2\widehat U .
 \label{relaxation:eq:finite-frame-credit}
\end{equation}
The five events use $L$ only through its rank and contraction properties.

\paragraph{Finite coefficients.}
The decoded space admits an orthonormal block basis $Q_j$, with $N_j$
columns in block $j$, such that
\begin{equation}
 \|FQ_j\|_{\mathrm{op}}\le3\cdot2^j\tau,\qquad
 N_0\le q_0+C_\delta r/\lambda,\quad
 \sum_{j\ge1}4^jN_j\le90000r/\lambda.
 \label{relaxation:eq:blocks}
\end{equation}
To construct the block basis $Q_j$ satisfying~\eqref{relaxation:eq:blocks},
observe first that on the rounded adaptive subspace $\widehat\Pi_*$,
the high-band rounding leakage is at most
$\sum_l2^l\tau\eta_l\le\alpha\tau$, while the non-high block has
operator norm at most $\tau$.
On the public subspace $P_0$ (with fixed public basis $V_0$),
we apply the same dyadic high-band decomposition to $FV_0$,
encode its high-singular-value frame at cost $O_\delta(q_0r/\lambda)$,
and complete the basis deterministically---which leaves the projection
$P_0$ itself unchanged.
Finally, merging blocks of equal dyadic index $j$ from $P_0$ and
$\widehat\Pi_*$ yields the combined orthonormal blocks $Q_j$;
taking $\alpha$ sufficiently small ensures
$\|FQ_j\|_{\mathrm{op}}\le3\cdot2^j\tau$, while the gradient-energy
bound $\|F\|_F^2\le\Gamma^2$ bounds the weighted dimension
$\sum_{j\ge1}4^jN_j$ by $4\Gamma^2/\tau^2\le90000r/\lambda$.

For small $a=a(\delta)>0$, put $d_j=a\tau2^{-2j}$,
$e_j=a2^{-2j}$. Encode $FQ_j$ in its operator ball to error $d_j$.
For each association row $z_i=a_i/c$, use an absolute
$e_j\sqrt\lambda$-net below norm $\sqrt\lambda$ and relative
$e_j$-nets on larger dyadic shells, obtaining
\begin{equation}
 \|z_i^\top Q_j-\widetilde z_{ij}\|\le E_{ij}
       \le e_j(\|z_i^\top Q_j\|+\sqrt\lambda).
 \label{relaxation:eq:annular}
\end{equation}
The row/block cost is
$O(N_j\log(1+1/e_j)+\log(2+\log(1/\lambda)))$.
The bounds $\sum_jN_j(j+1)\le q_0+C_\delta r/\lambda$ and
$J_{\rm bands}\log(2+\log(1/\lambda))\le Cr/\lambda$,
where $J_{\rm bands}=O(\log(2+r/\lambda))$, absorb shell indices,
dimensions and prefixes. Frames and all $m=2k$ rows cost
\[
 O_\delta\{dr/\lambda+q_0r/\lambda+m(q_0+r/\lambda)\}
 =O_\delta\{(k+d)r/\lambda+kd(\kappa+4\lambda)_+\}.
\]
Pad to this worst-case width.

Write $\widetilde F_j$ for the decoded $FQ_j$ and let
$\widetilde Z_j$ have rows $\widetilde z_{ij}$. Reconstruct
$\widetilde T_j=\widetilde F_j+c\operatorname{diag}(p)\widetilde Z_j$.
For $W=W\widehat\Pi$, $W_j=WQ_j$, use
\begin{equation}
 \mathcal P(W)=\sum_jd_j\|W_j\|_*
             +c\sum_{i,j}|p_i|E_{ij}\|e_i^\top W_j\|.
 \label{relaxation:eq:penalty}
\end{equation}
Operator--nuclear duality and the row certificates verify its validity.
For the restricted optimum $W^\circ=L_{\widehat\Pi}T\widehat\Pi$,
let $u_j=\|CQ_j\|_F$, so $\sum_ju_j^2=\widehat U$ and
$\|W^\circ Q_j\|_F\le3\sqrt r\,2^j\tau+u_j$.
Cauchy--Schwarz and Minkowski give
\begin{equation}
 c\sum_i|p_i|E_{ij}\|e_i^\top W^\circ Q_j\|
 \le e_j(u_j+c\sqrt\lambda)(3\sqrt r\,2^j\tau+u_j).
 \label{relaxation:eq:row-certificate}
\end{equation}
Summing, with $r\tau^2=c^2\lambda/10000$, yields
$\mathcal P(W^\circ)\le Ca(c^2\lambda+\widehat U)$.
Choose $4Ca\le\min\{1,b/4\}$. The first bound controls the $c^2\lambda$ term in the coefficient error, and the second lets the remaining reserve absorb the term proportional to $\widehat U$.
Equations~\eqref{relaxation:eq:projection-regret},
\eqref{relaxation:eq:finite-frame-credit} and
\eqref{relaxation:eq:certified-comparison} then give the claimed reserve.

If $q_0>d/4$, either $d=O_\delta(1)$ or $\gamma$ is bounded below;
if $q>d/4$, then $r/\lambda\gtrsim_\delta d$.
In either case the stated rate pays for the $O(kd)$ fallback,
whose regret $c^2/3<c^2(1-\kappa-\lambda)/2$ suffices.
A separately charged deterministic header fixes the anchor before the
independent seed, so the same proof applies to that case.
\end{proof}

\subsection{Conclusion of the tolerance-window proof}
\label{relaxation:subsec:conclusion}
\begin{proof}[Proof of Theorem~\ref{relaxation:thm:window}]
On the strict side use Lemma~\ref{relaxation:lem:code} with $h=p$
and $\lambda=\sqrt{r/k}$ when this is at most $\lambda_{\max}$.
Since $k+d\le2d$ and $r\le2t$, its cost is
$O_\delta(kd\kappa+d\sqrt{kt})$.
Otherwise $t>k\lambda_{\max}^2/2$, and the $O(kd)$ fallback has
the same order. For $\kappa=-\Delta$, keep this center code or take
$\lambda=\min\{\Delta/8,\lambda_{\max}\}$ when
$\Delta\ge8\sqrt{r/k}$. The association term vanishes and the rate is
$O_\delta(dt/\Delta)$. If $\Delta<8\sqrt{r/k}$ the center rate
already has that order; if no admissible scale exists then $t\gtrsim k$,
and the fallback is bounded by both rates.

For the converse embed the paired histories through
\begin{equation}
 A=c[Z;-Z],\qquad p=Sv=2^{-1/2}[v;v],\qquad \nu_i=1,\quad g_0=0.
 \label{relaxation:eq:paired-embedding}
\end{equation}
The loss, comparator and legal set agree exactly, because
$\operatorname{diag}(p)A=cJ\operatorname{diag}(v)Z$.
Theorem~\ref{paired:hr:thm:lower} applies to every decoded response;
its baseline $t(k+d)$ is absorbed since $t\le k\le d$,
$\Delta\le1/4$. Lemma~\ref{paired:lem:known-window} and the
known-query action code prove the before-query rate.
\end{proof}

\subsection{Shared associations with public or private partitions}
\label{relaxation:sec:groups-proof}
Suppose a public partition has $g$ nonempty groups, with private
prototype $a_\ell$ in group $\ell$. The gradient remains arbitrary.
Let $P_\ell$ project onto that group's output coordinates, and put
$\omega_\ell=\|P_\ell p\|$, $u_\ell=P_\ell p/\omega_\ell$.
At zero weight choose any fixed unit vector supported on the group.
Then $U_p=[u_1,\ldots,u_g]$ has orthonormal columns, $\|\omega\|=1$,
and
\begin{equation}
 C_p=U_p\operatorname{diag}(\omega)A_{\mathrm{proto}},\qquad
 A_{\mathrm{proto}}=[a_\ell^\top],\qquad \|C_p\|_F\le c.
 \label{relaxation:eq:group-factorization}
\end{equation}
The zero-weight choices disappear from the target. This factorization
reduces the association code to $g$ rows. To save bits overall, however,
we must also omit weak gradient coefficients instead of storing them
separately for all $m$ outputs.

\begin{lemma}[Finite code for a public partition]
\label{relaxation:lem:public-groups}
Uniformly over partitions into $1\le g\le m$ nonempty groups,
\begin{equation}
 B_g^{\mathrm{after}}(c^2/2,\delta)
 =\Theta_\delta\left(t(k+d)+d\sqrt{g\min\{t,g\}}\right).
 \label{relaxation:eq:public-groups}
\end{equation}
The known-query cost is $\Theta_\delta(t(k+d))$.
\end{lemma}
\begin{proof}
A prototype-aware fallback is useful when only a few directions matter.
With $\xi=c/(100\sqrt r)$ and $\zeta=1/1000$, span the prototypes
and all right singular directions of $F$ above $\xi$.
Its frame $V$ has $q\le\min\{d,g+\Gamma^2/\xi^2\}=O(g+r)$ columns.
Encode $V$ to operator error $\zeta$, and $FV,a_\ell^\top V$
to Frobenius/Euclidean error $\zeta c$, at cost
$O(dq+mq+gq)=O(d(g+r))$.
For its decoded projection $\widehat\Pi$, $LT\widehat\Pi$ loses
at most $(\sqrt r\,\xi+\beta\zeta)^2$ in energy, while its
coefficient error is at most $(\Gamma+3c)\zeta$.
Equation~\eqref{relaxation:eq:certified-comparison} therefore bounds
twice-regret by
$c^2(1/100+(5/2)\zeta)^2+4\beta(\Gamma+3c)\zeta<2c^2/3$.

\paragraph{The change to the window code.}
We prove
\begin{equation}
 B_g^{\mathrm{after}}(c^2/2,\delta)
 \le C_\delta\{r(m+d)/\lambda+gd\lambda\},
 \qquad\sqrt{r/d}\le\lambda\le1/100 .
 \label{relaxation:eq:group-code-cost}
\end{equation}
The lower-scale condition in the frame and block proof of
Lemma~\ref{relaxation:lem:code} needs only
$d\lambda\ge1$ and $r/(\lambda d)\le\lambda$. Both inequalities follow from~\eqref{relaxation:eq:group-code-cost}.
We will omit the weak-gradient coefficients. To fit their additional
error within the $c^2\lambda/4+(b/16)\|C_pQ_0\|_F^2$ allowance in
\eqref{relaxation:eq:weak-gradient}, apply the construction at
$\kappa=0$, with
$\tau=c\sqrt\lambda/(H\sqrt r)$, $\tau_-=c\lambda/(10H\sqrt r)$,
where $H\ge100$, $H^2\ge4608/b$ and $b=\delta/80$.
With the smaller thresholds, the five events in the proof of Lemma~\ref{relaxation:lem:code} give, with failure
probability at most $\delta/2$,
\begin{equation}
 \|LT(I-\widehat\Pi)\|_F^2
 \le c^2-2c^2\lambda-\tfrac b2\widehat U,\qquad
 \text{where }\widehat U=\|C_p\widehat\Pi\|_F^2 .
 \label{relaxation:eq:group-credit}
\end{equation}

Use the same $d_j=a\tau2^{-2j}$ and annular certificates
$E_{\ell j}$ from~\eqref{relaxation:eq:annular} for the $g$ normalized
prototypes $a_\ell/c$. Retain the high-gradient blocks and set
$\widetilde F_0=0$, certified by $\|FQ_0\|_{\rm op}\le3\tau$.
The inherited frame/high-gradient cost is $O_\delta(r(m+d)/\lambda)$;
the $g$-row cost is $O_\delta(g(d\lambda+r/\lambda))$.
Since $g\le m$, this proves~\eqref{relaxation:eq:group-code-cost}.
The certificate becomes
\begin{equation}
 \mathcal P_g(W)=3\tau\|WQ_0\|_*+\sum_{j\ge1}d_j\|WQ_j\|_*
       +c\sum_{\ell,j}\omega_\ell E_{\ell j}\|u_\ell^\top WQ_j\|.
 \label{relaxation:eq:group-penalty}
\end{equation}
At $W^\circ=LT\widehat\Pi$, orthonormal $U_p$ and unit $\omega$
let~\eqref{relaxation:eq:row-certificate} bound the prototype and
high-gradient terms by $Ca(c^2\lambda+\widehat U)$.
The additional weak-block error,
with $x=c\sqrt\lambda$, $y=\|C_pQ_0\|_F$, satisfies
\begin{equation}
 12\tau\|W^\circ Q_0\|_*
 \le(36/H^2)x^2+(12/H)xy
 \le\tfrac14x^2+\tfrac b{16}y^2 .
 \label{relaxation:eq:weak-gradient}
\end{equation}
The final inequality uses Young's bound
$(12/H)xy\le x^2/8+(288/H^2)y^2$.
Taking $4Ca\le\min\{1/2,3b/16\}$ gives
$4\mathcal P_g(W^\circ)\le3c^2\lambda/4+b\widehat U/4$;
\eqref{relaxation:eq:certified-comparison} leaves reserve
$c^2\lambda+(b/4)\widehat U$.

If $q_0>d/4$, either $d=O_\delta(1)$ or $\lambda\gtrsim_\delta1$;
if $q>d/4$, then $r/\lambda\gtrsim_\delta d$.
In each case~\eqref{relaxation:eq:group-code-cost} pays for the
prototype fallback and its reserve $c^2\lambda$.
For $g<r$ the fallback costs $O(dr)$; for $g\ge r$, take
$\lambda=\sqrt{2r/g}\ge\sqrt{r/d}$ to get $O_\delta(d\sqrt{rg})$.
If $\lambda>1/100$, then $g=O(r)$ and the fallback has the same order.

For the lower bound, set all prototypes to zero and take
$p=S\mathbf1/\sqrt k$, $F=\Gamma JY$ with $\|Y\|_F=1$,
$\operatorname{rank}Y\le t$. Success implies
$\|J^\top W/\Gamma-Y\|_F^2\le4/9$, hence correlation at least
$\sqrt5/3$. Lemma~\ref{tools:lem:low-rank-priors} gives
\begin{equation}
 B_g^{\mathrm{before}}(c^2/2,\delta),\
 B_g^{\mathrm{after}}(c^2/2,\delta)\ge c_\delta t(k+d).
 \label{relaxation:eq:gradient-baseline}
\end{equation}
The known-query code matches it. For $g\le3$ this absorbs the
association term. For $g\ge4$, choose one representative per group
and embed the paired family on $2n=2\lfloor g/2\rfloor$ representatives,
with $r'=\min\{r,2n\}$, $t'=\min\{r-1,n\}$.
Copy associations through each group and support the gradient and query
on representatives. Deleting other response rows decreases loss and
preserves legality; every source response embeds, so the comparator
also agrees, even if $r>2n$.
Theorem~\ref{paired:hr:thm:lower} gives $\Omega_\delta(d\sqrt{nt'})$.
Since $n\ge g/3$ and $t'\ge\min\{t,g\}/3$, this is the required
association term. Taking the maximum with the baseline loses at most
a factor two.
\end{proof}

\paragraph{Private group labels.}
\begin{proof}[Proof of Theorem~\ref{relaxation:thm:groups}]
Enumerate the actual $g\le g_{\max}$ prototypes by first occurrence,
including zero if present, and send $g-1$ and each row's label.
For $g_{\max}\ge2$ this costs at most
$(m+1)\lceil\log_2g_{\max}\rceil$ bits; for $g_{\max}=1$ it costs zero.
Since $m\le2d$, $t\ge1$ and $\log g_{\max}=O(\sqrt{g_{\max}})$,
the header is absorbed in $d\sqrt{g_{\max}\min\{t,g_{\max}\}}$.
Apply Lemma~\ref{relaxation:lem:public-groups} and pad to the largest
body length. Independent public seed coordinates for the finitely
many partitions keep the selected seed independent of its header,
so the fixed-query guarantee is preserved.
A fixed partition into $g_{\max}$ groups supplies the lower bound,
even when some prototypes coincide. Known queries need no labels;
the action code and~\eqref{relaxation:eq:gradient-baseline} match.
\end{proof}

\subsection{Source profiles for executable protective policies}
\label{achiev:app:protection}

Use the bounded-association model of
\eqref{relaxation:eq:target}, with $\Gamma=3c/2$ and
$\beta_0=\Gamma+c<\sqrt8$. For history $h=(F,A)$ and unit query $p$,
write $\operatorname{Reg}_{h,p}(W)$ for regret relative to the exact
legal oracle. The following three constructions retain complete
policies before $p$ is revealed. They differ in how the score produces
an executable response.

\paragraph{A shared association direction.}
Let $F=0$, $A=c\mathbf1_mv^\top$, and $v\in S^{d-1}$, $d\ge2$.
At every allowed rank $r\ge1$, $cpv^\top$ is feasible and is the
unrestricted quadratic minimizer. Hence, for every legal $W$,
\begin{equation}
 \operatorname{Reg}_{v,p}(W)=\tfrac12\|W-cpv^\top\|_F^2.
 \label{achiev:eq:shared-direction-regret}
\end{equation}
For $0<\varepsilon<c^2/2$, put $\theta=\sqrt{1-2\varepsilon/c^2}$.
The cap mass under uniform spherical measure is
\[
 p_d(\theta)
 =\frac{\int_\theta^1(1-x^2)^{(d-3)/2}\,dx}
        {\int_{-1}^1(1-x^2)^{(d-3)/2}\,dx}.
\]

\begin{proposition}[Same-tolerance width for a shared direction]
\label{achiev:prop:shared-direction}
Let $B_s$ be the least width achieving regret at most $\varepsilon$
with probability at least $s\in(0,1)$ for every fixed history and
unit query in this family. For the score $g_v(z)=\langle v,z\rangle$
on the closed unit ball,
$\mathcal H_\infty(1-\theta)=-\ln p_d(\theta)$, and
\[
 \max\!\left\{0,\frac{\mathcal H_\infty(1-\theta)}{\ln2}
                         +\log_2s\right\}
 \le B_s
 \le\frac{\mathcal H_\infty(1-\theta)}{\ln2}
       +\log_2\!\left(1+\ln\frac1{1-s}\right)+1.
\]
For $\varepsilon\ge c^2/2$, zero bits suffice. At
$\varepsilon=0$, every positive success probability requires unbounded
width.
\end{proposition}
\begin{proof}
Put $w=W^\top p$. Success gives
$2c\langle v,w\rangle-\|W\|_F^2\ge c^2\theta^2$.
Since $\|W\|_F\ge\|w\|$, necessarily $w\ne0$ and
$\langle v,w/\|w\|\rangle
 \ge(\|w\|^2+c^2\theta^2)/(2c\|w\|)\ge\theta$.
Conversely a unit $z$ in this cap gives the complete policy
$W_z(p)=c\theta pz^\top$, of rank one and norm $c\theta$,
with regret at most $\varepsilon$ for every unit $p$ and with the
prescribed first column unchanged.

A nonempty score cell of a ball action is contained in the cap with
the same unit direction; a unit action attains mass $p_d(\theta)$.
Theorem~\ref{framework:thm:compact-cover} identifies the exponent,
and uniform directions give the balanced code of
Lemma~\ref{framework:lem:balanced-policy-code}.
The retained index depends only on $v$ and the public codebook.
For the converse fix one query and all independent randomness:
each of the $2^B$ messages succeeds on at most cap mass $p_d(\theta)$,
so $s\le2^Bp_d(\theta)$.
At zero tolerance these masses vanish; at $\varepsilon\ge c^2/2$
use $W=0$.
\end{proof}

\paragraph{The full rank-one class.}
For arbitrary fields in
$K=\{(F,A):\|F\|_F\le\Gamma,\ \max_i\|a_i\|\le c\}$, define
\[
 u_h(p)=F^\top p+A^\top(p\odot p),\qquad
 \rho(h)=\sup_{\|p\|=1}\|u_h(p)\|.
\]
Write $f_i^\top$ for row $i$ of $F$.
The queries $e_i$ and $-e_i$ show that $\rho$ is a norm: if it
vanishes, both $f_i+a_i$ and $-f_i+a_i$ vanish for every row.
At rank one the anchor forces $W=pw^\top$. Completing the square
gives the oracle $w=u_h(p)$ and, for every proxy $z\in K$,
\begin{equation}
 \operatorname{Reg}_{h,p}\bigl(pu_z(p)^\top\bigr)
 =\tfrac12\|u_h(p)-u_z(p)\|^2.
 \label{achiev:eq:rank-one-policy}
\end{equation}
Both the oracle and every proxy response have norm at most $\beta_0$.
Thus $d_h(z)=\rho(h-z)^2/2$ is the worst-query regret of a legal
complete policy. Write $\mathcal H_\infty^\rho$ for its source
exponent under normalized Lebesgue measure on $K$.

\begin{proposition}[A volumetric code for all rank-one histories]
\label{achiev:prop:rank-one-volume}
Set $D=2md$, $a=\sqrt{2\varepsilon}>0$, and
$E=K\cap aB_\rho$, where $B_\rho$ is the unit ball of $\rho$. Then
\begin{equation}
 \mathcal H_\infty^\rho(\varepsilon)
 =\ln\frac{\operatorname{vol}K}{\operatorname{vol}E},\qquad
 B_1^{\mathrm{after}}(\varepsilon,\delta)
 \le\frac{\mathcal H_\infty^\rho(\varepsilon)}{\ln2}
       +D\log_2 3+1.
 \label{achiev:eq:rank-one-volume}
\end{equation}
The upper code succeeds deterministically for every history and query.
If $a\le\min\{\Gamma/\sqrt m,c\}$ and $0<\delta<1/2$, the original
randomized per-query contract also satisfies
\begin{equation}
 B_1^{\mathrm{after}}(\varepsilon,\delta)
 \ge(1-2\delta)md\log_2\frac{\Gamma c}{\sqrt m\,a^2}-m.
 \label{achiev:eq:rank-one-lower}
\end{equation}
\end{proposition}
\begin{proof}[Proof sketch]
Symmetry gives $(E_z-E_z)/2\subseteq E$ for
$E_z=K\cap(z+aB_\rho)$. Brunn--Minkowski bounds
$\operatorname{vol}E_z\le\operatorname{vol}E$, with equality at zero;
Theorem~\ref{framework:thm:compact-cover} gives the exponent.
For a maximal set $z_j\in K$ separated by the interior of $E$,
the translates $z_j+E/2$ have disjoint interiors in $3K/2$.
Thus there are at most $3^D\operatorname{vol}K/\operatorname{vol}E$
centers, and maximality makes $z_j+E\subseteq z_j+aB_\rho$ cover $K$.
Store the index and execute~\eqref{achiev:eq:rank-one-policy}.
If $K\subseteq aB_\rho$, the zero center needs no bits.

For the lower bound use independent uniform rows
$f_i\in B_d(\Gamma/\sqrt m)$ and $a_i\in B_d(c)$.
The same message answers $e_i,-e_i$ successfully together with
probability at least $1-2\delta$. Half-sums and half-differences
recover $a_i,f_i$ within radius $a$.
Each fixed estimate pair has reference probability at most
$(a/c)^d(a\sqrt m/\Gamma)^d$; conditional row independence and
Lemma~\ref{framework:lem:information} give
\eqref{achiev:eq:rank-one-lower}. Only those two queries per row are coupled.
Finally $\{\|F\|_F\le a/2,\max_i\|a_i\|\le a/2\}\subseteq E$,
so $\mathcal H_\infty^\rho(\varepsilon)\le md\ln(4\Gamma c/a^2)$.
The bounds have the same high-precision order when
$\ln(\Gamma c/a^2)\gg\ln m+1$, namely $md\log(1/\varepsilon)$
in fixed dimensions and at fixed $\delta<1/2$.
\end{proof}

\paragraph{General rank and a joint-query profile.}
At higher rank, a distribution over legal response tables gives a
convex action space while keeping each executed matrix legal. For a
nonempty finite $Q\subset S^{m-1}$, let $L_q$ be the original legal
set of free blocks at $q$, put $\mathcal T_Q=\prod_{q\in Q}L_q$, and
define, for $\pi\in\mathcal P(\mathcal T_Q)$,
\begin{equation}
 d_h^Q(\pi)=\max_{q\in Q}\int
             \operatorname{Reg}_{h,q}(W_q)\,d\pi(W).
 \label{achiev:eq:joint-query-deficit}
\end{equation}
These are continuous convex deficits on a compact convex action
space; each individual history has value zero through its exact
oracle table. Let $\mathcal H_\infty^Q(b)$ denote the exponent for
the score $-d_h^Q$ under a normalized history source. By
Theorem~\ref{framework:thm:compact-cover},
$e^{-\mathcal H_\infty^Q(b)}=\max_\pi\mu\{h:d_h^Q(\pi)\le b\}$.

Consider a joint right-rotation orbit
$\mathcal X=\{(F_0O,A_0O):O\in O(d)\}$ with its Haar-pushforward
source. For the query-rotation step below, a regret Lipschitz bound
and a uniform upper bound on legal regret are, respectively,
\[
 L=2\sqrt8(c+2\beta_0),\qquad
 R_0=\tfrac12(\sqrt8+\beta_0)^2.
\]
Choose a Euclidean $\eta$-net $Q$ with
$0<\eta\le\min\{1/2,\varepsilon/(2L)\}$; one may take
$|Q|\le(1+2/\eta)^m$.

\begin{proposition}[Two-tolerance control at every rank]
\label{achiev:prop:joint-query-width}
For $\varepsilon>0$, $0<\delta<1$, and any $a>0$, put
$u=\varepsilon+\delta R_0$ for the mean-regret bound and
$t=\lceil R_0^2\ln(2|Q|)/(2a^2)\rceil$ for the number of
independent repetitions used in the converse. On the preceding orbit,
the original all-unit-query minimum width obeys
\begin{equation}
 \frac{\mathcal H_\infty^Q(u+a)-\ln2}{t\ln2}
 \le B_r^{\mathrm{after}}(\varepsilon,\delta;\mathcal X)
 \le\frac{\mathcal H_\infty^Q(\delta\varepsilon/4)}{\ln2}
       +\log_2\!\left(1+\ln\frac2\delta\right)+1.
 \label{achiev:eq:joint-query-width}
\end{equation}
The lower bound may be truncated at zero. It holds for every
normalized compact history source, without the orbit assumption,
when the joint profile is defined on that source.
\end{proposition}
\begin{proof}
Right rotation $W\mapsto WO$ preserves loss and all legal constraints.
It acts transitively on the history orbit and preserves the joint
deficit. At $b=\delta\varepsilon/4>0$, continuity around an exact
oracle table and full support of the invariant source give a cell
of positive mass.
Lemma~\ref{framework:lem:balanced-policy-code} supplies a query-blind
index of a table distribution $\pi$, with coverage $1-\delta/2$.
On coverage, Markov bounds the probability of regret exceeding
$\varepsilon/2$ at each fixed $q$ by $2b/\varepsilon=\delta/2$.

For a unit query $p$, choose a nearest $q\in Q$ and a measurable
orthogonal $R_{p,q}$ with $R_{p,q}q=p$,
$\|R_{p,q}-I\|_{\mathrm{op}}\le2\|p-q\|$.
The response $W_p=R_{p,q}W_q$ is legal. Since
$\|T_p-T_q\|_F\le c\|p-q\|$ and $\|T_q\|_F\le\beta_0$,
\[
 |f_{T_p}(R_{p,q}W)-f_{T_q}(W)|
 \le\sqrt8(c+2\beta_0)\|p-q\|.
\]
The rotation bijects the legal sets, so the oracle changes by at most
the same amount. Hence
$\operatorname{Reg}_{h,p}(W_p)
 \le\operatorname{Reg}_{h,q}(W_q)+L\eta$.
The two failure allowances prove the upper bound.

For the converse, comparison with the unrestricted quadratic minimum
bounds every legal regret in $[0,R_0]$.
The original contract therefore gives mean regret at most
$u=\varepsilon+\delta R_0$ for each fixed history and query.
Run $t$ independent copies and expose each copy's public seed,
encoder coins and decoder coins for every message and $q$;
the encoder ignores the newly exposed decoder coins.
Replace illegal off-path entries by $W=0$.
For a fixed tape, every message tuple determines a uniform mixture of
$t$ legal tables; there are at most $2^{tB}$ such mixtures.
Hoeffding and the finite-query union bound give, for every fixed $h$,
\[
 \Pr\left\{\max_{q\in Q}\frac1t\sum_{j=1}^t
       \operatorname{Reg}_{h,q}(W_j(q))>u+a\right\}
 \le |Q|e^{-2ta^2/R_0^2}\le\tfrac12.
\]
Thus the expected covered source mass is at least one half, whereas
each fixed tape covers at most
$2^{tB}e^{-\mathcal H_\infty^Q(u+a)}$. Taking logarithms gives
the lower bound for every normalized compact source.
The mixture is over tables; each executed matrix remains legal.
\end{proof}

For a fixed-query deficit $J_{\lambda,q}$,
\[
 J_\lambda^Q\ge\max_{q\in Q}J_{\lambda,q},\qquad
 \mathcal H_n^Q(b)\ge\max_{q\in Q}\mathcal H_{n,q}(b).
\]
Move the query maximum outside the history average and infimum for
the first inequality; minimizing a linear functional over table laws
recovers the fixed-query action. Subtuple-event inclusion
gives the second. The joint profile thus measures preparation for
unknown queries. Equation~\eqref{achiev:eq:joint-query-width} is
two-tolerance control with explicit query and failure costs;
the shared-direction family supplies the evaluated same-tolerance case.

\section{Loss geometry and retained information}
\label{geometry:sec}
\label{geometry:sec:proofs}

Loss geometry determines the cost of executing a response.
We distinguish a change of scale from unknown physical directions:
whitening transports the window under shared geometry, whereas
independent row orientations can force quadratic memory even when
the spectrum and association-only gain are fixed.

Use the parameter range of Theorem~\ref{relaxation:thm:window}:
$m=2k$, $d\ge4$, $2\le k\le d$, $2\le r\le\min\{2k,d+1\}$,
$t=\min\{r-1,k,d\}$, $0<c<1$, and $0<\delta\le1/4$.
Write $\Gamma=3c/2$ and $\beta=5c/2$. For a unit query $p$, the
legal action remains $H=[p,-W]$, with $\rank[p,W]\le r$ and
$\|W\|_F\le\sqrt8$. Row covariances
$\Sigma_i=\left(\begin{smallmatrix}\alpha_i&a_i^\top\\a_i&Q_i\end{smallmatrix}\right)\succ0$
and gradient $G=[g_0,F]$ give the response-dependent loss
\begin{equation}
 f_p(W)=\frac12\sum_i w_i^\top Q_iw_i
       -\langle F+\diag(p)A,W\rangle,\qquad A=[a_i^\top].
 \label{geometry:eq:row-loss}
\end{equation}
The remaining term $g_0^\top p+\frac12\sum_i\alpha_i p_i^2$ cancels
from regret. All these coefficients have the finite regression
realization of Appendix~\ref{paired:sec:proof}.

\begin{theorem}[Stability at the original center]
\label{geometry:thm:perturbation}
Under Theorem~\ref{relaxation:thm:window}'s coefficient bounds
and parameter assumptions, allow arbitrary private $Q_i$ with
$\|Q_i-I\|_{\mathrm{op}}\le\eta\le1/64$. At the unchanged tolerance,
\[
 B_\eta^{\mathrm{after}}(c^2/2,\delta)
 =\Theta_\delta(kd\eta+d\sqrt{kt}).
\]
\end{theorem}

\subsection{Shared geometry and changes of scale}
\label{geometry:sec:conformal}
Row-dependent whitening changes the rank anchor; the separate weights
and anchor in Lemma~\ref{relaxation:lem:code} permit this change.

\begin{proposition}[Public common free-block geometry]
\label{geometry:prop:public}
Let $Q\succ0$ be public. Suppose $Q_i=Q$ in
\eqref{geometry:eq:row-loss},
\[
 \|a_i^\top Q^{-1/2}\|\le c,\qquad
 \|FQ^{-1/2}\|_F\le\Gamma,\qquad
 \lambda_{\min}(Q)\ge\beta^2/8.
\]
Both sharp after-query window rates and the known-query rate in
Theorem~\ref{relaxation:thm:window} hold for this class, with the same
center $c^2/2$. Public $Q$ is not retained information.
\end{proposition}
\begin{proof}[Proof sketch]
Set $Y=WQ^{1/2}$, $F_0=FQ^{-1/2}$, $A_0=AQ^{-1/2}$.
The loss becomes isotropic, with target
$T=F_0+\operatorname{diag}(p)A_0$,
$\operatorname{rank}[p,W]=\operatorname{rank}[p,Y]$ and
$\|W\|_F=\|YQ^{-1/2}\|_F$.
The eigenvalue assumption makes every radius-$\beta$ oracle and coded
response physically legal. The window code and known-query action net
therefore give the upper bounds.
For the converse transport the paired family by
$A=A_{\rm src}Q^{1/2}$, $F=F_{\rm src}Q^{1/2}$, $\alpha_i=1$;
the Schur complements are $1-c^2$. Any target response maps to $Y$,
which may be clipped to $\beta$: on a unit ray $Y=uV$ the source
derivative is $u-\langle T,V\rangle\ge u-\beta$ above that radius.
Clipping preserves affine rank and decreases loss, so the source lower
bounds transfer at the same tolerance, width and success probability.
\end{proof}

\begin{proposition}[Private row-conformal covariances]
\label{geometry:prop:conformal}
Fix public $Q\succ0$ and constants $0<\ell\le1\le u<\infty$.
Let $Q_i=\lambda_iQ$, where each $\lambda_i\in[\ell,u]$ is private,
and set $D=\diag(\sqrt{\lambda_i})$. Suppose
\begin{equation}
 \|a_i^\top Q^{-1/2}/\sqrt{\lambda_i}\|\le c,\qquad
 \|D^{-1}FQ^{-1/2}\|_F\le\Gamma,\qquad
 \ell\lambda_{\min}(Q)\ge\beta^2/8.
 \label{geometry:eq:conformal-class}
\end{equation}
Then the two after-query rates in Theorem~\ref{relaxation:thm:window}
hold for the whole class, and
$B_r^{\rm before}(\varepsilon,\delta)=\Theta(t(k+d))$ throughout
$3c^2/8\le\varepsilon\le5c^2/8$. Constants may depend on
$\delta,\ell,u$ and fixed public spectral bounds for $Q$.
\end{proposition}
\begin{proof}[Proof sketch]
Put $Y=DWQ^{1/2}$, $F_0=D^{-1}FQ^{-1/2}$,
$A_0=D^{-1}AQ^{-1/2}$. The whitened target is
$T=F_0+\operatorname{diag}(p)A_0$
and the anchor changes to
$\operatorname{rank}[p,W]=\operatorname{rank}[Dp,Y]$.
Retain a deterministic relative-$\eta$ rounding $\widehat D$ with
diagonal entries in $[\sqrt\ell,\sqrt u]$, costing
$O_{\ell,u}(m\log(2/\eta))$. The window code uses weights $p$,
anchor $\widehat Dp$, radius $\beta$ and an independent seed; execute
$W=\widehat D^{-1}YQ^{-1/2}$.
The header fixes the anchor, and $\operatorname{rank}[p,W]\le r$,
$\|W\|_F\le\beta/\sqrt{\ell\lambda_{\min}(Q)}\le\sqrt8$
hold on every outcome.

For $E=D\widehat D^{-1}$ the true objective is
$f_E(Y)=\|EY\|_F^2/2-\langle ET,Y\rangle$.
Its surrogate $f_0$ is the same quadratic objective with $E=I$.
For $\eta\le1/8$, relative rounding gives
$|f_E-f_0|\le(5/2)\eta R^2+2\eta\beta R$ on a radius-$R$ ball.
The true oracle has decoded norm at most $(1+\eta)\beta$.
Radial clipping to $\beta$ lowers $f_0$, so comparison with the
surrogate optimum gives
\begin{equation}
 \operatorname{Regret}_{\rm true}(W)
 \le\operatorname{Regret}_{f_0}(Y)+80c^2\eta.
 \label{geometry:eq:rounding-regret}
\end{equation}
Take $\eta$ a sufficiently small multiple of $h_0=\sqrt{t/k}$ below
the center and of $\max\{h_0,\Delta\}$ above it. The code's reserve
absorbs~\eqref{geometry:eq:rounding-regret}, preserving the window rates;
where the shifted tolerance leaves the window, the rate is $O(kd)$
and the full-history code applies. The header is absorbed because
$m\log(2/h)\le Ck/h\le Cdt/h$, $h\in\{h_0,\Delta\}$;
pad to a fixed width. The subclass $\lambda_i=1$ supplies the converse.
For known queries the physical optimum has norm and linear term $O(c)$
and fixed curvature bounds, so its legal constant-relative-precision
net costs $O(t(k+d))$ and gives regret below $3c^2/8$.
\end{proof}

\paragraph{Physical normalization.}
\label{geometry:sec:normalization}
For physical bounds $\|a_i\|\le c$, $\|F\|_F\le\Gamma$ and
$Q_i=\lambda_iI$, $\lambda_i\in[\ell,u]$, $0<\ell\le u$, put
$c_*=c/\sqrt\ell$.
For $c_*<1$, $\beta/\ell\le\sqrt8$, the same upper argument and
the subclass $\lambda_i=\ell$ give both window laws centered at
$\varepsilon_{\rm crit}=c^2/(2\ell)$.
The normalized and physical oracle norms are at most
$\beta/\sqrt\ell$ and $\beta/\ell$, respectively.

In particular, for public $Q_i=qI$, $Y=qW$ gives
$f_q(W)=q^{-1}f_I(Y)$ and
$\operatorname{Regret}_q(W)=q^{-1}\operatorname{Regret}_I(Y)$
when $\beta/q\le\sqrt8$, with excess transformed radius clipped
as above. At the old tolerance $c^2/2$, $q=4/5$, $c=1/4$
correspond to source parameter $\kappa=1/5$ and cost
$\Theta_\delta(kd)$: the center depends on the physical normalization.
A normalized rank-one target of norm $\beta$ has physical oracle
norm $\beta/\sqrt q$; if this exceeds $\sqrt8$, its gain is
$\psi_{\sqrt{8q}}(\beta)$ by Proposition~\ref{paired:prop:oracle}.
For $F=0$, $q=1/100$, and normalized association norm $1/2$ ($1/20$ in the original coordinates), the maximal association gain is
$\sqrt2/10-1/25<1/8$.

\begin{proof}[Proof of Theorem~\ref{geometry:thm:perturbation}]
Encode the identity model at $\varepsilon_0=c^2/2-8c^2\eta$,
and clip the response to $\beta$, preserving affine rank and
improving identity loss. Optimization along the true oracle's
feasible ray bounds its norm by $\beta/(1-\eta)$.
The legal sets agree, so
\begin{align}
 \operatorname{Regret}_Q(W)
 &\le\operatorname{Regret}_I(W)
    +\frac{\eta\beta^2}{2}\{1+(1-\eta)^{-2}\}\nonumber\\
 &\le\operatorname{Regret}_I(W)+8c^2\eta .
 \label{geometry:eq:perturbation-comparison}
\end{align}
The strict parameter $16\eta\le1/4$ gives the upper bound without
retaining the metric. For the converse take $s=1-\eta$,
$Q_i=sI$, $\alpha_i=1/s$ and the paired source's physical $A,F$.
The Schur complements are $(1-c^2)/s>0$.
The map $Y=sW$ preserves source legality, and the source oracle
executes at $Y_*/s$ because $\beta/s<160/63<\sqrt8$.
Source regret is exactly $s$ times target regret, so
$c^2/2$ requires source tolerance $c^2(1-\eta)/2$, of cost
$\Omega_\delta(kd\eta+d\sqrt{kt})$.
\end{proof}
The $kd\eta$ term is therefore already forced by a public scalar
change. Unknown directions introduce a different cost.

\subsection{One unknown covariance shared by all outputs}
\label{geometry:sec:shared}

Complete-output regression has one covariance
$\Sigma=\left(\begin{smallmatrix}\alpha&a^\top\\a&Q\end{smallmatrix}\right)\succ0$.
After fixing the requested column, its loss is
\begin{equation}
 f_p(W)=\tfrac12\tr(WQW^\top)-\langle F+pa^\top,W\rangle.
 \label{geometry:eq:shared-loss}
\end{equation}
Here the columns of the association term $pa^\top$ lie in $\operatorname{span}\{p\}$.
A low-dimensional subspace of the original input space can therefore serve every query,
including when $Q$ is private and dense.

\begin{theorem}[Unknown shared covariance]
\label{geometry:thm:shared}
Fix public constants $0<q_-\le1\le q_+<\infty$ and suppose
\begin{equation}
 q_-I\preceq Q\preceq q_+I,\qquad
 \|Q^{-1/2}a\|\le c,\qquad
 \|FQ^{-1/2}\|_F\le\Gamma,\qquad q_-\ge\beta^2/8.
 \label{geometry:eq:shared-class}
\end{equation}
Both $Q$ and $a$ may be private. For
$3c^2/8\le\varepsilon\le5c^2/8$,
\[
 B_r^{\rm after}(\varepsilon,\delta)
 =\Theta_{\delta,q_-,q_+}(t(k+d)),\qquad
 B_r^{\rm before}(\varepsilon,\delta)
 =\Theta_{\delta,q_-,q_+}(t(k+d)).
\]
The upper code is deterministic and succeeds for every query with the
same finite message.
\end{theorem}
\begin{proof}
For the upper bound, we retain a low-dimensional subspace of the original input space and
encode its projected coefficients, then compare the constrained decoder
with a rounded feasible response. For the lower bound, we use the
zero-association subclass and the two low-rank cap priors.

Whiten with $A_0=FQ^{-1/2}$, $b=Q^{-1/2}a$, $T_p=A_0+pb^\top$.
Let $L$ be an optimal output projection containing $p$, as in
Proposition~\ref{paired:prop:oracle}. The whitened oracle $LT_p$ has
norm at most $\beta$. Its physical response $LT_pQ^{-1/2}$ has norm
at most $\beta/\sqrt{q_-}\le\sqrt8$ and preserves the anchored rank.

To make the truncation cost in twice-regret smaller than $c^2/32$,
let $s=\min\{d,\lceil100r\rceil\}$. If $s=d$ use the whole input
space; otherwise span $b$ and the leading $s$ right singular
directions of $A_0$. Its orthonormal frame $V$ has
$q\le\min\{d,s+1\}=O(r)$ columns. For $\Pi=VV^\top$, the regret
in whitened coordinates satisfies
\begin{equation}
 2\operatorname{Regret}(LT_p\Pi)=\|LA_0(I-\Pi)\|_F^2
 \le r\Gamma^2/(s+1)<c^2/32
 \label{geometry:eq:shared-space-error}
\end{equation}
when $s<d$, and the error is zero otherwise.
Write the physical test response as
$W^\circ=M^\circ B^\top$, where $B=Q^{-1/2}V$,
$M^\circ=LT_pV$. Then $B^\top QB=I_q$, $\|M^\circ\|_F\le\beta$;
$B$ is fixed before the query.

We allow $c^2/64$ for rounding the physical frame and $c^2/64$ for
each objective comparison. Retain $B$ to operator error
$\eta_B<1/(2\sqrt{q_+})$ and
$K=\widehat B^\top Q\widehat B$, $D_1=F\widehat B$,
$e^\top=a^\top\widehat B$ to respective operator, Frobenius and
Euclidean errors $\eta_K$, $\eta_Dc$, $\eta_ec$.
Their radii are $1/\sqrt{q_-},4,2\Gamma,2c$:
$\widehat B$ has full column rank and
$\|Q^{1/2}\widehat B\|_{\mathrm{op}}\le2$.
Fixed precisions depending only on $q_-,q_+$ give query-blind width
$O(dq+mq+q^2)=O(r(k+d))=O(t(k+d))$ bits, including $q$.

Write $\widetilde K$, $\widetilde D_1$, and $\widetilde e$ for the
retained approximations to $K$, $D_1$, and $e$. Minimize
$\widetilde f_p(M)=\operatorname{tr}(M\widetilde KM^\top)/2
-\langle\widetilde D_1+p\widetilde e^\top,M\rangle$ over
\begin{equation}
 \|M\|_F\le\beta,\qquad\|M\widehat B^\top\|_F\le\sqrt8,\qquad
 \operatorname{rank}[p,M]\le r,
 \label{geometry:eq:shared-decoder}
\end{equation}
with a fixed measurable selection, returning $W=M\widehat B^\top$.
Full column rank preserves the output span, hence legality; throughout
this set the objective error is at most
$\xi=\eta_K\beta^2/2+(\eta_D+\eta_e)c\beta$.

Radially projecting $M^\circ\widehat B^\top$ into the physical norm
ball gives a feasible coefficient $M'=\theta M^\circ$.
The response $M'\widehat B^\top$ preserves the anchored rank and is
within $\beta\eta_B$ of $W^\circ$.
Using $\|W^\circ\|_F\le\beta/\sqrt{q_-}$ and
$\|F+pa^\top\|_F\le\sqrt{q_+}\beta$, its loss change is at most
\begin{equation}
 \beta^2\eta_B
 \left(q_+/\sqrt{q_-}+q_+\eta_B/2+\sqrt{q_+}\right)\le c^2/64
 \label{geometry:eq:shared-frame-error}
\end{equation}
Choose $\eta_B$ to satisfy this bound and the coefficient precisions
so that $\xi\le c^2/64$. The space error, rounding and two objective
comparisons then total at most $c^2/16<3c^2/8$, uniformly in $p$.

For the lower bound take $Q=I$, $a=0$, $\alpha=1$,
$p=S\mathbf1/\sqrt k$ and $F=\Gamma JY$, where
$Y=Z/\sqrt k$ has unit-row $Z$ and rank at most $t$.
The oracle $W_*=F$ is legal. Success forces
$1+\|V_0\|_F^2-2\langle Y,V_0\rangle\le5/9$,
$V_0=J^\top W/\Gamma$, hence correlation at least $2/3$.
Lemma~\ref{tools:lem:low-rank-priors} gives both lower bounds.
These are complete-output histories: a finite signed-eigenvector
design of covariance $\Sigma$ and residual $G\Sigma^{-1}x$
has increment $\langle G,H\rangle+\operatorname{tr}(H\Sigma H^\top)/2$.
\end{proof}

\subsection{Independent covariance orientations at fixed spectrum}
\label{geometry:sec:orientation-proof}

The shared-covariance code relies on one subspace of the original input space.
Independent row orientations can remove that saving without changing
the spectrum or the largest association-only gain.

\begin{proposition}[Private loss directions can require quadratic memory]
\label{geometry:thm:orientation}
There is a family with $r=2$, fixed public associations and gradient,
and private row metrics with spectra contained in $\{1,1001\}$, for which
the maximum association-only gain remains $c^2/2$ for every history,
but $B^{\mathrm{after}}(c^2/2,\delta)=\Theta_\delta(kd)$ for
$2\le k\le d$ and sufficiently large $d$.
\end{proposition}
\begin{proof}
We first construct the row metrics and compare their optimum with that
of a public replacement metric. A gap larger than the allowed regret $c^2/2$ forces the queried compensation row to correlate with the private component of its metric direction. A sphere-net code gives the upper bound.

Let $e_i$ denote output and $f_i$ input coordinates.
Put $u=(f_1+f_2)/\sqrt2$, $v=(f_1-f_2)/\sqrt2$,
$E=\operatorname{span}\{f_1,f_2\}^\perp$.
The public coefficients are
$a_1=cf_1$, $a_2=cf_2$, $F_1=\Gamma f_1/\sqrt2$,
$F_2=\Gamma f_2/\sqrt2$, with other rows zero.
Choose private $z_3,\ldots,z_m\in S(E)$ and set
\begin{equation}
 Q_1=Q_2=I_d,\qquad h_j=(u+7z_j)/\sqrt{50},\qquad
 Q_j=I_d+1000h_jh_j^\top=I_d+20(u+7z_j)(u+7z_j)^\top .
 \label{orientation:eq:metrics}
\end{equation}
The coefficients $7$ and $1000$ make the replacement-metric gap
larger than $27c^2/50$, as calculated in
\eqref{orientation:eq:gap}.
With $\alpha_i=1$, $g_0=0$, the Schur complements are $1-c^2$
in the first two rows and one elsewhere, giving finite histories with
loss~\eqref{geometry:eq:row-loss} and target $(T_p)_i=F_i+p_i a_i$.
The spectra and physical/whitened coefficient bounds are fixed.
At $F=0$ the association gain is at most
$c^2(p_1^2+p_2^2)/2\le c^2/2$, attained legally at $p=e_1$,
$w_1=cf_1$. Since $Q_i\succeq I$ and $\|T_p\|_F\le\beta<\sqrt8$,
radial clipping to $\beta$ preserves rank and decreases loss.

\paragraph{The geometric gap.}
For $j\ge3$, use the public query
$p^{(j)}=\sqrt{2/5}(e_1+e_2)+e_j/\sqrt5$.
Delete all other response rows and rotate to
$e_\pm=(e_1\pm e_2)/\sqrt2$; these operations preserve legality
and decrease loss. Then
\begin{equation}
 T=\gamma(e_+u^\top+e_-v^\top),\quad p=(2e_++e_j)/\sqrt5,\quad
 \gamma=\frac c{\sqrt2}\left(\frac32+\frac2{\sqrt5}\right),\quad
 \gamma^2/c^2=\frac{61}{40}+\frac3{\sqrt5}.
 \label{orientation:eq:target}
\end{equation}
Every legal output span extends to a plane containing $p$.
Such a plane has normal $(-s,t,1)$, with $s=1/2$ and a real parameter
$t$, or is the limit as $|t|\to\infty$.
Minimization subject to $-sw_++tw_-+w_j=0$ gives
\begin{equation}
 -\gamma^2+\tfrac12 b_n^\top((s^2+t^2)I+Q_j^{-1})^{-1}b_n,
 \qquad b_n=\gamma(-su+tv).
 \label{orientation:eq:plane}
\end{equation}
Write $\|W\|_Q^2=\sum_i w_i^\top Q_iw_i$.
The norm constraint is inactive: stationarity along the minimizing
ray gives $\|W\|_Q^2=\langle T,W\rangle\le\beta\|W\|_F$,
hence $\|W\|_F\le\beta$.
For $\lambda=1000/1001$, $K=1+s^2+t^2$, the residual above
$-\gamma^2$ is
\begin{equation}
 \frac{\gamma^2}{2}
 \left[\frac{s^2+t^2}{K}+\frac{\lambda s^2/50}{K(K-\lambda)}\right].
 \label{orientation:eq:residual}
\end{equation}
Taking $t=0$ gives the following upper bound on the true optimal residual:
\begin{equation}
 \ell_z\le\frac{\gamma^2}{2}\left(\frac15+\frac{16}{1005}\right)
       =\frac{217}{2010}\gamma^2 .
 \label{orientation:eq:oracle-upper}
\end{equation}

Replace only $Q_j$ by $\overline Q=I+20uu^\top$.
This leaves the loss unchanged whenever $\langle z_j,w_j\rangle=0$,
so a gap larger than the allowed regret forces a successful response
to use the private direction $z_j$.
Writing $x=s^2+t^2\ge1/4$, the minimum residual on this plane is
$\frac{\gamma^2}{2}(21x^2+x+5)/(21x^2+22x+1)$.
The fraction is at least $119/200$:
$1701x^2-2418x+881>0$ has discriminant $-147600$.
This also holds for the limiting plane. Therefore
\begin{equation}
 \overline\ell\ge\frac{119}{400}\gamma^2,\qquad
 \overline f_*-f_{z,*}
 \ge\left(\frac{119}{400}-\frac{217}{2010}\right)\gamma^2
 >\frac{27}{50}c^2 ,
 \label{orientation:eq:gap}
\end{equation}
using $\gamma^2/c^2>1433/500$ and
$(15239/80400)(1433/500)>27/50$.

\paragraph{The source exponent forced by this gap.}
For a clipped response put $a=\langle u,w_j\rangle$ and
$b=\langle z_j,P_Ew_j\rangle$. Then
\begin{equation}
 \overline f(W)-f_z(W)
 =10a^2-10(a+7b)^2=-140ab-490b^2\le140|ab|.
 \label{orientation:eq:objective-difference}
\end{equation}
Subtracting the allowed regret $c^2/2$ from the gap in
\eqref{orientation:eq:gap} forces this difference above $c^2/25$.
Since $|a|\|P_Ew_j\|\le\|w_j\|^2/2\le25c^2/8$, success entails
\begin{equation}
 \left|\left\langle z_j,\frac{P_Ew_j}{\|P_Ew_j\|}\right\rangle\right|
 \ge\tau,\qquad\tau=2/21875.
 \label{orientation:eq:cap-condition}
\end{equation}
For $g_z(T)=|\langle z,T\rangle|$ on the unit ball of $E$,
$V(z)=1$ and
$J_{\mathrm{Unif}([n])}=1-\max_{\sigma\in\{-1,1\}^n}
\|n^{-1}\sum_a\sigma_a z_a\|$.
With $D=d-2$, spherical symmetry and a union over signs in
Lemma~\ref{paired:hr:lem:cap} give
\[
 \mathcal H_n(1-\tau;\mu)\ge
 A_D=\frac{D}{2n}\psi(n\tau^2)-\ln2
 \ge D\tau^2/8-\ln2,\qquad n=\lceil8/\tau^2\rceil.
\]
Thus each fixed response succeeds on source mass at most
$q_D=\min\{1,e^{-A_D}\}$.
Choose the orientations independently. Applying
Theorem~\ref{framework:thm:source-mass} and the conditional bound in
Lemma~\ref{framework:lem:information} to each coordinate yields
\begin{equation}
 B\ge I(Z;M\mid\mathcal U)
 \ge(m-2)\left[\frac{(1-\delta)A_D}{\ln2}-h_2(\delta)\right]
 =\Omega_\delta(kd)
 \label{orientation:eq:information}
\end{equation}
for sufficiently large $d$.

Conversely, encode each $z_j$ in a sphere net of radius
$\varepsilon_z=1/400000$, at total width $O(kd)$.
Then $\widehat Q_j\succeq I$ and
$\|Q_j-\widehat Q_j\|_{\mathrm{op}}\le2000\varepsilon_z=1/200$.
Minimize the decoded loss over
$\operatorname{rank}[p,W]\le2$, $\|W\|_F\le\beta$.
The true oracle belongs to that set; two objective comparisons give
regret at most $\beta^2/200=c^2/32<c^2/2$ for every query.
\end{proof}
Only two nonzero association rows and the zero prototype occur.
The quadratic cost is due to independently queried covariance
orientations, with both spectrum and association-gain normalization fixed.

\section{Aggregation and individual protection}
\label{selectedtask:sec:proof}
Averaging permits gains on one task to offset losses on another.
The exact identities in the main text follow directly from this
aggregation; individual protection instead requires a query that
isolates one private response while remaining feasible for every old task.

\paragraph{Aggregation identities.}
\label{selectedtask:prop:aggregation}
Under per-task feature and residual energy bounds $T,S\ge0$, with
the same public $(\xi,R,r,n,m,\beta)$, for every $K\ge1$, $\epsilon\ge0$,
\begin{align}
 B_{\rm average}^{T,S}(K;\epsilon)&=B_{\rm one}^{T,S}(\epsilon),
 \label{selectedtask:eq:average}\\
 B_{\rm sum}^{T,S}(K;\epsilon)&=B_{\rm one}^{T,S}(\epsilon/K).
 \label{selectedtask:eq:sum}
\end{align}
The uniform task mixture obeys the same energy bounds and has increment
$K^{-1}\sum_i f_i$; repeating one task proves the reverse inequality.
Multiplying its increment and tolerance by $K$ gives the sum identity.
These pre-query reductions preserve each criterion's aggregate-oracle
promise and apply to randomized protocols and zero or infinite memory.

\begin{proof}[Proof of Theorem~\ref{selectedtask:thm:separation}]
The Frobenius-gradient branch of Theorem~\ref{parameter:thm:upper}
costs $O(n)$ bits per task at the stated fixed $R,\epsilon$, $m\le n$.
Its decoder imposes the actual rank, radius and new-loss constraints.
This gives $O(Kn)$ individually, and one encoded mixture gives $O(n)$
for the average.

\paragraph{A query with a jointly feasible comparator.}
Put $\ell=\lceil64\ln(2K)\rceil$, $d=n-\ell-1$.
The theorem's bound $K\le\exp(\gamma n)$ gives $d\ge n/2$ for
small enough absolute $\gamma$ and large $n$.
Fix public unit keys $u_1,\ldots,u_K\in\mathbb R^\ell$ with
$|\langle u_i,u_j\rangle|\le1/4$ for $i\ne j$: normalized independent signs
violate a pair with probability at most $2e^{-\ell/32}$,
so the union bound is $K^2e^{-\ell/32}\le1/4$.
These keys are independent of history.

Choose private $v_j\in S^{d-1}$ and set
$c=\sqrt3/2$, $s=1/2$, $z_j=(c,sv_j)$, $\zeta_j=(-u_j,z_j)$.
Task $j$ is the single pair
$X=\zeta_j$, $Y=W_0\zeta_j+e_1$, of feature and residual energies
two and one, with
\begin{equation}
 f_j(H)=\tfrac12\|H\zeta_j-e_1\|^2-\tfrac12 .
 \label{selectedtask:eq:hard-loss}
\end{equation}
Query $i$ reveals only $x=(u_i,0)$, $p=e_1$.
The rank-one matrix $H_i^*=e_1(u_i,z_i)^\top$ has norm $\sqrt2$,
fits exactly, and predicts zero on $\zeta_i$.
On $\zeta_j$, $j\ne i$, its first coordinate is in $[1/4,5/4]$,
since $\langle z_i,z_j\rangle\in[1/2,1]$.
All predictions lie in $[0,2]$, so every old increment is nonpositive.

\paragraph{A spherical cap for the requested direction.}
For a successful output, write its first row
$h=(a,b_0,b_\perp)$, $\alpha=\langle u_i,a\rangle$.
The new-loss condition gives $\alpha\ge t=99/100$.
Other rows add nonnegative loss and consume norm, so
\[
 b_0^2+\|b_\perp\|^2\le\rho^2=\frac{10199}{10000},\qquad
 cb_0+s\langle v_i,b_\perp\rangle\ge A=\frac{98}{100}.
\]
The second inequality uses the old prediction bound
$-\nu$, $\nu=\sqrt{1+2\epsilon}-1=1/100$.
Since $A>c\rho$, $b_\perp\ne0$ and its correlation is positive.
For $T_i=b_\perp/\|b_\perp\|$, Cauchy--Schwarz gives
\begin{equation}
 A\le\rho\sqrt{c^2+s^2\langle v_i,T_i\rangle^2},\qquad
 \langle v_i,T_i\rangle\ge\theta,\quad
 \theta^2=\frac{A^2/\rho^2-c^2}{s^2}=\frac{7819}{10199}.
 \label{selectedtask:eq:cap}
\end{equation}
This implication holds for every successful output rank and dimension.

Take independent uniform $V_j\in S^{d-1}$.
For $g_v(T)=\langle v,T\rangle$ on the unit ball,
$J_{\mathrm{Unif}([n_0])}=1-\|\overline V\|$.
At $n_0=\lceil8/\theta^2\rceil$, Lemma~\ref{paired:hr:lem:cap} gives
$\mathcal H_{n_0}(1-\theta;\mu)
 \ge d\psi(n_0\theta^2)/(2n_0)\ge d\theta^2/8$.
Theorem~\ref{framework:thm:source-mass} and
Lemma~\ref{framework:lem:information}, conditioned on earlier
directions, therefore imply
\[
 B\ge I(V_1,\ldots,V_K;M\mid\mathcal U)
 \ge K\left(\frac{d\theta^2}{12\ln2}-1\right)
 =\Omega(Kn).
\]
This uses the original per-query success probability $2/3$.
For the average lower bound, repeat the one-private-direction task
$K$ times; its average loss and feasible oracle are unchanged,
giving $\Omega(n)$.
\end{proof}

The independent-response family itself has a public average-protecting
answer when $K\ge4$: on query $i$ use first row
$h=(tu_i,t/(2c),0)$, $t=99/100$.
Its new loss is $\xi$ and norm at most $\sqrt2$.
The queried old prediction is $-t/2$, with increment at most $5t/8$;
the others lie in $[t/4,3t/4]$, with increments at most $-7t/32$.
Their average is nonpositive. Individual protection disallows precisely
this compensation and forces the correlation in~\eqref{selectedtask:eq:cap}.

\section{Prediction from a common score}
\label{signal:sec:proofs}

A decision region first selects records sharing a high log score.
Its finite-mixture exponent bounds their prior mass; a fine KL cover
then realizes the same cost as a finite register. The two tasks need
different resolutions of the channel: affinity controls compatible
mass, whereas KL controls the likelihood lost by storing a cell label.
All divergences below are in nats unless stated otherwise.

\emph{Details of the decision-region argument.} We use the conditional query laws $P_x$ and reference law $Q$ from Section~4. Fix a message, public seed, and label, let $A$ be the decision region on which that label is returned, let $\mu$ be the record prior and $\mathcal T$ its typical domain, and consider the compatible set $E=\mathcal T\cap\{x:P_x(A)\ge s\}$ of typical records that place query probability at least $s$ on $A$, where $s\in(0,1]$ is a success threshold. To bound $\mu(E)$, we use normalized densities $f$ with respect to $Q$ as actions and the log-likelihood score $g_x(f)=\mathbb E_{P_x}\ln f$, with value $V(x)=D(P_x\Vert Q)$. The shared-response deficit is then the mutual information $I_\lambda(X;Z)$ between a mixture's record and its noisy query. Lemmas~\ref{prediction:lem:common-score} and~\ref{prediction:lem:affinity-profile}, stated and proved below, extract a shared density from $A$ and bound its compatible source mass. The argument has four steps:

\emph{Step 1. Common log-score selection (Lemma~\ref{prediction:lem:common-score}):} Choose a reference-mass cutoff $g>1$, fix a message realization and an index $j$ whose decision region $A$ has reference mass $q = Q(A) \le g/k$ (regions with $q > g/k$ can cover at most $k/g$ indices and contribute at most $1/g$ to average success). Let $E = \mathcal{T} \cap \{x : P_x(A) \ge s\}$ be the set of records compatible with region $A$ at success level $s$, and let $P_\nu = \int_E P_x \, \nu(dx)$ be the mixture query law over $\nu = \mu(\cdot \mid E)$. Because $P_\nu(A) \ge s$ while $Q(A) = q$, the log density ratio $\ln f_\nu = \ln(dP_\nu / dQ)$ exceeds $\ln(s/(2q))$ on at least half the $P_\nu$-mass of $A$. A subgaussian upper-tail bound $P_x\{\ln f_\nu-\mathbb E_{P_x}\ln f_\nu>\Gamma\}\le s/8$, with deviation threshold $\Gamma$, then selects a subset $E' \subseteq E$ of relative prior mass at least $s/4$ on which every record $x \in E'$ achieves expected log score $g_x(f_\nu) = \mathbb{E}_{P_x}[\ln f_\nu] \ge \ln(s/(2q)) - \Gamma$.

\emph{Step 2. Connecting $J_\lambda$ to mutual information and affinity balls (Lemma~\ref{prediction:lem:affinity-profile}):} Under the normalized log score $g_x(f) = \mathbb{E}_{P_x}[\ln f]$ with $C$ bounding the value $V(x) = D(P_x \| Q)$ on $\mathcal T$, the shared-response deficit of a mixture $\lambda$ is exactly the channel mutual information $J_\lambda(x_1, \dots, x_m) = I_\lambda(X; Z)$. On $E'$, our common action $f_\nu$ keeps the deficit below $\Delta = C - \ln(s/(2q)) + \Gamma$, which is $O(\sqrt{\ln k \ln\ln k})$ in the critical windows considered below. By Haussler-Opper affinity bounds, any tuple of records whose every nonempty subtuple has uniform-mixture mutual information at most $\Delta$ can contain at most $M_* = \lfloor 2e^\Delta \rfloor$ pairwise well-separated centers under the Bhattacharyya affinity distance $a(x,x') = -\ln \int \sqrt{dP_x dP_{x'}}$. Thus, for a chosen finite tuple order $n_*>M_*$, every $n_*$-tuple in $W_{n_*}(\Delta)$ is covered by $M_*$ affinity balls of radius $\Delta + \ln 2$, which bounds $\mathcal{H}_{n_*}(\Delta; \mu)$ directly in terms of $p_\mu(\Delta + \ln 2)$, the largest prior mass in $\mathcal T$ of an affinity ball of that radius.

\emph{Step 3. Ceiling per compatible record and coverage accounting (Theorem~\ref{prediction:thm:profile-code}):} While Theorem~\ref{framework:thm:source-mass} bounds the prior mass of $E$ by $2^{-a}$, where $a$ is the compatible-mass exponent in bits and $a=(\mathcal{H}_{n_*}(\Delta; \mu)-\ln(4/s))_+/\ln 2$, a single compatible record $x \in E$ cannot contribute success $1$ on a small region $A$; splitting at a threshold on the log-likelihood ratio (Equation~\eqref{signal:eq:np}) caps its maximum success contribution at $U = \min\{1,\inf_t [P_x\{\ln L_x(Z) \ge t\} + e^t g/k]\} = u + o(1)$ in the cube, where $u$ is the leading term of the success bound for one retained record. Therefore, to achieve overall success $S$, the average fraction of records falling into their compatible sets must be at least $p \gtrsim S/u$, and Lemma~\ref{framework:lem:information} gives a lower bound of $ka p - k$ bits across the $k$ independent records.

\emph{Step 4. Matching finite-width quantizers:} Conversely, partitioning the typical domain $\mathcal{T}$ into $N$ fine quantization cells with legal centers $c_j$ and within-cell KL bound $D(P_x \| P_{c_j}) \le b_U = o(\sqrt{\ln k})$ preserves the likelihood score distribution (losing only $o(1)$ success) while costing $\lceil m \log_2(N+1) \rceil$ bits for $m \approx (S/u)k$ retained records.

Suppose compatibility has prior mass at most $2^{-a}$ and a compatible
record contributes at most $U$ success on a small decision region.
For a fixed typical domain $\mathcal T$ with discarded prior mass $\mu(\mathcal T^c)\le\delta$, let $p$ be the mean probability of compatible membership across records. Then
$S\le Up+s+g^{-1}+\delta, I(X;M\mid R)\ge kap-k$.
The errors account respectively for contribution below $s$, regions
of reference mass above $g/k$, and discarded source mass $\delta$.
For the cube, a compatible-set size $2^b$ gives $a=d-b$;
splitting at a threshold on the log-likelihood ratio gives the ceiling
\begin{equation}
 U=\min\left\{1,\inf_{t\in\mathbb R}
  \left[P_x\{\ln L_x(Z)\ge t\}+e^tg/k\right]\right\},
 \label{signal:eq:np}
\end{equation}
whose probability is independent of $x$.

A matching code stores fine-cell indices for a designated fraction of
records. The cells must match the source exponent to first order in coding cost and have within-cell KL divergence $o(\sqrt{\ln k})$, so their conditional query laws preserve the leading success term $u$.
Under the selection and likelihood hypotheses of
Theorem~\ref{prediction:thm:profile-code}, let $n_*$ be its chosen
finite tuple order and $b$ its score-loss bound. Both costs are
$(S/u+o(1))k\mathcal H_{n_*}(b;\mu)/\ln2$ for fixed $0<S<u$.
The binary specialization appears in Appendix~\ref{prediction:sec:binary}.

\subsection{Selection and finite-mixture mass}
\label{prediction:sec:mixture}

For normalized densities with finite log-score expectations, set
$g_x(f)=\E_{P_x}\ln f,\quad \int f\,dQ=1,\quad \mathsf V(x)=D(P_x\Vert Q).$
The deficit from Section~\ref{selected:sec:framework} becomes
\[
 J_\lambda(x_1,\ldots,x_m)
 =\sum_i\lambda_iD(P_{x_i}\Vert Q)
  -D\!\left(\sum_i\lambda_iP_{x_i}\middle\Vert Q\right)
 =I_\lambda(X;Z).
\]
\begin{lemma}[A common score from a decision region]
\label{prediction:lem:common-score}
Let $T$ be a measurable set of records on which
$D(P_x\Vert Q)\le C$. Fix $s\in(0,1]$ and a region $A$ with
$q=Q(A)>0$, and put $E=T\cap\{x:P_x(A)\ge s\}$.
If $\mu(E)>0$, let $\nu=\mu(\cdot\mid E)$ and
$f_\nu=dP_\nu/dQ$, where $P_\nu=\int P_x\,\nu(dx)$.
Suppose, for $\mu$-almost every $x\in E$,
$P_x\{\ln f_\nu-\E_{P_x}\ln f_\nu>\Gamma\}\le s/8,$
and assume the displayed expectations and divergences are finite.
There is a measurable $E'\subseteq E$ such that
\begin{equation}
 \mu(E')\ge\frac s4\mu(E),\qquad
 g_x(f_\nu)\ge L:=\ln\frac{s}{2q}-\Gamma
 \quad(x\in E').
 \label{prediction:eq:selected-score}
\end{equation}
With $\Delta=C-L\ge0$, every finite mixture supported
on $E'$ has $J_\lambda\le\Delta$, and for every positive integer $n_*$,
\begin{equation}
 -\ln\mu(E)\ge
 \mathcal H_{n_*}(\Delta;\mu)-\ln(4/s).
 \label{prediction:eq:profile-mass}
\end{equation}
The profile uses the log score above and the domain $T$.
If $\Delta<0$, then $\mu(E)=0$.
\end{lemma}

\begin{proof}[Proof of Lemma~\ref{prediction:lem:common-score}]
Since $P_\nu(A)\ge s$, the set
$D_A=A\cap\{f_\nu\ge s/(2q)\}$ has $P_\nu(D_A)\ge s/2$.
For $E'=\{x\in E:P_x(D_A)\ge s/4\}$, after removing source-null
exceptions, $\alpha=\nu(E')$ satisfies
$s/2\le\alpha+(1-\alpha)s/4$, hence $\alpha\ge s/4$.
If $g_x(f_\nu)<L$ on $E'$, all of $D_A$ lies in the stated
upper-deviation event, contradicting $P_x(D_A)\ge s/4$.
Thus $D(P_x\Vert P_\nu)=\mathsf V(x)-g_x(f_\nu)\le C-L$
on the same selected set. Substitution in $J_\lambda$ treats every
finite mixture there, and Theorem~\ref{framework:thm:source-mass}
with $\kappa=s/4$ gives \eqref{prediction:eq:profile-mass}.
Nonnegative divergence also excludes $\Delta<0$.
\end{proof}
\subsection{Affinity, finite covers, and stable labels}
\label{prediction:sec:affinity}\label{prediction:sec:thresholds}

Define the affinity distance and its source small-ball mass by
\[
 \mathsf a(x,x')=-\ln\int\sqrt{dP_x\,dP_{x'}},\qquad
 p_\mu(a_0)=\sup_{c\in T}
       \mu\{x\in T:\mathsf a(x,c)\le a_0\}.
\]
The mass uses the original source, before conditioning on $T$.
\begin{lemma}[Finite-affinity and covering bounds]
\label{prediction:lem:affinity-profile}
For $\Delta\ge0$, set $a_0=\Delta+\ln2$ and choose an integer
$M_*\ge\lfloor2e^\Delta\rfloor$. For every integer $n_*>M_*$,
\begin{equation}
 \mathcal H_{n_*}(\Delta;\mu)
 \ge-\frac1{n_*}\ln\binom{n_*}{M_*}
 -\left(1-\frac{M_*}{n_*}\right)
       \ln\min\{1,M_*p_\mu(a_0)\}.
 \label{prediction:eq:affinity-profile}
\end{equation}
Suppose, in addition, that $t_\mu=\mu(T)>0$ and $T$ has a
measurable partition into $N\ge1$ cells with legal channel inputs
$c_1,\ldots,c_N$ such that
$D(P_x\Vert P_{c_j})\le b_U\le\Delta$ on cell $j$.
Then
\begin{equation}
 \mathcal H_{n_*}(\Delta;\mu)
 \le\left(1-\frac1{n_*}\right)\ln N-\ln t_\mu.
 \label{prediction:eq:fine-profile}
\end{equation}
To compare the affinity bound with the finite-label storage cost, write
\[
 \alpha=\frac{M_*}{n_*},\quad
 A_{n_*}=\frac1{n_*}\ln\binom{n_*}{M_*},\quad
 \mathsf h_\Delta=-\ln p_\mu(\Delta+\ln2),\quad
 \mathsf U=\ln(N+1),\quad
 \mathsf G=(\mathsf U-\mathsf h_\Delta)_+.
\]
Here $\mathsf h_\Delta$ is the negative log of the largest affinity-ball
source mass, $\mathsf U$ is the log label count including a label for
$T^c$, and $\mathsf G$ is the excess of that storage budget over the
affinity exponent. The condition $\mathsf G=o(\mathsf U)$ below makes
this gap lower order when matching the converse and the finite-label code.
The finite cover consequently satisfies
\begin{equation}
 \mathsf U\le
 \frac{\mathcal H_{n_*}(\Delta;\mu)+A_{n_*}}{1-\alpha}
       +\ln M_*+\mathsf G.
 \label{prediction:eq:profile-cover-budget}
\end{equation}
\end{lemma}

\begin{proof}[Proof of Lemma~\ref{prediction:lem:affinity-profile}]
For a uniform mixture of $m$ laws with index posterior $\pi(Z)$,
$H(\pi)\le2\ln\sum_i\sqrt{\pi_i}$ and Jensen give
\[
 I(X;Z)\ge-\ln\left(\frac1{m^2}
             \sum_{i,j}\int\sqrt{dP_{x_i}\,dP_{x_j}}\right),
 \quad
 \E\Big(\sum_i\sqrt{\pi_i}\Big)^2
 =\frac1m\sum_{i,j}\int\sqrt{dP_{x_i}\,dP_{x_j}}.
\]
This bound also follows from Haussler and Opper's Theorem~2(1) \cite{haussler1996} for one observation by Jensen's inequality.
For points separated by more than $a_0$, the lower bound is at least
$-\ln(1/m+e^{-a_0})$; together with $J_{\rm Unif}\le\Delta$ it
forces $m\le2e^\Delta$.
A maximal separated subtuple of any tuple in $W_{n_*}(\Delta)$
therefore has at most $\lfloor2e^\Delta\rfloor$ centers and covers
the tuple by affinity balls. Pad its index set to $M_*$.
Conditional on these centers in $T$, the other independent samples
all fall in their union with probability at most
$\min\{1,M_*p_\mu(a_0)\}^{n_*-M_*}$. The union bound over
$\binom{n_*}{M_*}$ index sets proves \eqref{prediction:eq:affinity-profile}.

For the fine cover, let $p_j$ be each cell's original source mass.
Its center gives every mixture in the cell deficit at most $b_U$.
The disjoint events that all samples lie in one cell give
$\Pr\{W_{n_*}(\Delta)\}\ge\sum_jp_j^{n_*} \ge N^{1-n_*}t_\mu^{n_*},$
which proves \eqref{prediction:eq:fine-profile}.
Finally \eqref{prediction:eq:affinity-profile} implies
$\mathcal H_{n_*}\ge-A_{n_*}
 +(1-\alpha)(\mathsf h_\Delta-\ln M_*)_+$.
Use $\mathsf U\le\mathsf h_\Delta+\mathsf G$ to obtain
\eqref{prediction:eq:profile-cover-budget}.
\end{proof}
Splitting the integral of $dP_x/dQ$ over $A$ at $e^t$ gives
\begin{equation}
 P_x(A)\le P_x\{\ln(dP_x/dQ)\ge t\}+e^tQ(A).
 \label{prediction:eq:ceiling}
\end{equation}
For decoding, write $Q_\mu=\int P_x\,\mu(dx)$ for the actual
query marginal. If $L_x=dP_x/dQ_\mu$, a wrong independent record
satisfies $\E_XL_X(z)=1$. Markov's inequality and a union bound
therefore give, for maximum likelihood among designated $m\le k$
records and conditional on retaining the true index,
\begin{equation}
 \Pr\{\ln L_{X_J}(Z)\ge t\mid J\text{ retained}\}
             -(m-1)e^{-t}
 \label{prediction:eq:threshold-success}
\end{equation}
as a lower bound on success. The same identity holds for the
conditional query law of a finite cell label. The converse reference $Q$ may differ from $Q_\mu$.

\paragraph{The finite-label construction.}
\label{prediction:lem:finite-label-code}
Use the partition in Lemma~\ref{prediction:lem:affinity-profile},
and let $V=q(X)\in\{0,1,\ldots,N\}$ be its label, with $0$
assigned to $T^c$. For each positive-mass label put
$P_v=P_{Z\mid V=v}$, and define under the true-pair law
$i_X=\ln\frac{dP_X}{dQ_\mu}(Z),\qquad i_V=\ln\frac{dP_V}{dQ_\mu}(Z).$
For every $w>0$,
\begin{equation}
 \Pr\{X\in T,\ i_X-i_V>w\}\le\frac{b_U+1/e}{w}.
 \label{prediction:eq:label-stability}
\end{equation}
Storing the labels of $m$ designated records, $1\le m\le k$,
and maximizing $P_{V_j}$ likelihood among them gives
\begin{align}
 S_{\rm code}&\ge\frac mk\left[
   \Pr\{i_X\ge t+w\}-(1-t_\mu)
   -\frac{b_U+1/e}{w}-(m-1)e^{-t}\right],
 \label{prediction:eq:finite-code-success}\\
 B_{\rm code}&=\left\lceil\frac{m\mathsf U}{\ln2}\right\rceil
 \le\left\lceil\frac m{\ln2}
 \left\{\frac{\mathcal H_{n_*}(\Delta;\mu)+A_{n_*}}{1-\alpha}
                  +\ln M_*+\mathsf G\right\}\right\rceil.
 \label{prediction:eq:finite-code-width}
\end{align}
For $m=0$, a public default index uses zero bits and the displayed
success lower bound is interpreted as zero.

To verify these bounds, for a valid positive-mass cell, the KL chain rule gives
$I(X;Z\mid V=v)+D(P_v\Vert P_{c_v}) =\E[D(P_X\Vert P_{c_v})\mid V=v]\le b_U.$
Here $i_X-i_V$ is the conditional joint-to-product log density ratio.
For any $P\ll Q$, $r=dP/dQ$ satisfies
$\E_P[(\ln r)_-]=\int_{r<1}r\ln(1/r)\,dQ\le1/e$.
Thus its positive part has mean at most $b_U+1/e$;
Markov and averaging over valid cells prove
\eqref{prediction:eq:label-stability}. The same argument yields,
whenever $\bar b=\E D(P_X\Vert P_{c(V)})<\infty$,
\begin{equation}
 \E(i_X-i_V)=I(X;Z\mid V)\le\bar b,\qquad
 \E|i_X-i_V|\le I(X;Z\mid V)+2/e.
 \label{prediction:eq:average-label-stability}
\end{equation}
The laws $P_v$ depend only on the public model and partition.
A wrong label is independent of the query and satisfies
$\E_V[dP_V/dQ_\mu](z)=1$, including label $0$.
In \eqref{prediction:eq:threshold-success}, the log-likelihood ratio
$i_V$ of the true record's cell is at least $t$ when $i_X\ge t+w$, $X\in T$, and $i_X-i_V\le w$.
Subtract these failures to get \eqref{prediction:eq:finite-code-success}.
The register has at most $(N+1)^m$ values on every input;
\eqref{prediction:eq:profile-cover-budget} proves the width bound.
A fixed tie rule returns a retained database index.

\subsection{The identification theorem}

Lemma~\ref{framework:lem:information} gives the information lower bound. Identification adds the
following count of small decoder regions.
\paragraph{Information and coverage.}
\label{signal:prop:finite-information}\label{gaussian:prop:coverage}
Let the independent records have prior $\mu$, query channel $P_x$,
and query reference law $Q$; the queried index is uniform and independent
of the records and coins. Fix $g>1$, $s\in(0,1)$ and a measurable
set $T$ with $\mu(T^c)\le\delta$. Suppose every region $A$ with
$Q(A)\le g/k$ satisfies
$\mu\{x\in T:P_x(A)\ge s\}\le2^{-a},\qquad \sup_{x\in T}P_x(A)\le U,\qquad a\ge0,\quad 0<U\le1.$
For decoder region $A_j(m,r)$ let
$C_j=T\cap\{x:P_x(A_j)\ge s\}$ when $Q(A_j)\le g/k$, and
$C_j=\varnothing$ otherwise. Put
$p=k^{-1}\sum_j\Pr\{X_j\in C_j(M,R)\}$. Every joint encoder obeys
\begin{align}
 S&\le Up+s+g^{-1}+\delta, \label{signal:eq:success-coverage}\\
 I(X;M\mid R)&\ge\sum_j I(X_j;M\mid R)\ge kap-k,
 \label{signal:eq:row-information}\\
 I(X;M\mid R)&\ge\frac{ka}{U}(S-s-g^{-1}-\delta)_+-k.
 \label{signal:eq:finite-information}
\end{align}
Information is measured in bits.

To prove the coverage inequality, at any $(m,r)$ fewer than $k/g$ regions have $Q$-mass greater
than $g/k$. Since $J$ is independent of $(M,R)$, their contribution
to success is at most $1/g$. The queried record lies outside $T$
with probability at most $\delta$. Among the remaining small regions,
a nonmember contributes less than $s$, and a member at most $U$, proving
\eqref{signal:eq:success-coverage}.
Apply Lemma~\ref{framework:lem:information} to each event
$\{X_j\in C_j(M,R)\}$; its independent-record reference probability
is at most $2^{-a}$. The endpoint $a=0$ follows from nonnegativity.
Averaging and using independent prior records gives
$I(X;M\mid R)\ge\sum_jI(X_j;M\mid R)\ge kap-k$.
Combine this with \eqref{signal:eq:success-coverage}.

\begin{theorem}[From the source exponent to identification]
\label{prediction:thm:profile-code}
Consider independent known-source records and a uniform independent
query index. Set $\ell=\ln k$, $s=1/\ell$, and $g=\ell$.
Suppose Lemma~\ref{prediction:lem:common-score} applies to every
region of $Q$-mass at most $g/k$, with the same domain $T$ and
nonnegative score-loss bound $b=O(\sqrt{\ell\ln\ell})$; let
$U_0$ be a uniform upper bound on $P_x(A)$ for these regions and
$x\in T$. Use the finite cover of
Lemma~\ref{prediction:lem:affinity-profile} at $\Delta=b$.
To make the fraction $\alpha$ of centers small, put
$M_*=\lceil2e^b\rceil$, $n_*=\lceil M_*\ell\rceil$.
Assume
\begin{gather}
 t_\mu\longrightarrow1,\qquad \mathsf U\longrightarrow\infty,
 \qquad b+\ln\ell=o(\mathsf U),\qquad
 \mathsf G=o(\mathsf U), \label{prediction:eq:matching-geometry}\\
 b_U\le b,\qquad b_U=o(\sqrt\ell),\qquad
 \frac{i_X-\ell}{\sqrt{2\ell}}
 \ \Rightarrow\ N\!\left(\frac{\tau}{2\sqrt2},1\right),
 \qquad U_0=u+o(1),\quad
 u=\Phi\!\left(\frac{\tau}{2\sqrt2}\right)>0.
 \label{prediction:eq:matching-stability}
\end{gather}
Here $i_X$ uses the actual marginal $Q_\mu$, as above. Then
$S_*=u+o(1)$, $\mathcal H_{n_*}(b;\mu)=(1+o(1))\mathsf U$,
and, for each
fixed $0<S<u$,
\begin{equation}
 C_{\min}(S)=\left(\frac Su+o(1)\right)
                \frac{k\mathcal H_{n_*}(b;\mu)}{\ln2},
 \qquad C_{\min}\in\{I_{\min},B_{\min}\}.
 \label{prediction:eq:matched-profile-cost}
\end{equation}
Keeping all labels gives a finite-width sequence with success
$u-o(1)$ at the full leading cost. The converse holds for every
joint message and every achieved success: with
$A=(\mathcal H_{n_*}(b;\mu)-\ln(4/s))_+$ and
$e_0=s+g^{-1}+1-t_\mu$,
\begin{equation}
 I(X;M\mid R)\ge\frac{k}{\ln2}
       \left[\frac{(S-e_0)_+}{U_0}A-\ln2\right].
 \label{prediction:eq:all-success-profile}
\end{equation}
All information and register costs in this theorem are in bits.
\end{theorem}
\begin{proof}
The common score and Theorem~\ref{framework:thm:source-mass}
bound compatible mass by
$\min\{1,(4/s)e^{-\mathcal H_{n_*}(b;\mu)}\}$.
Equation~\eqref{signal:eq:finite-information}, with
$a=A/\ln2$, proves \eqref{prediction:eq:all-success-profile}.
For the specified order,
$\alpha\le1/\ell$, $A_{n_*}=O(\ln\ell/\ell)$, and
$\ln M_*=O(b+1)$. Equations
\eqref{prediction:eq:profile-cover-budget} and
\eqref{prediction:eq:fine-profile} give
$\mathcal H_{n_*}=(1+o(1))\mathsf U$.
The all-success inequality now supplies both cost lower bounds,
and \eqref{signal:eq:success-coverage} with $p\le1$ gives
$S_*\le U_0+e_0=u+o(1)$.

For the code, we choose the parameters to make the likelihood-loss
and wrong-record terms vanish. Set $c_k=b_U+1/e$,
$w=\sqrt{c_k\sqrt\ell}$, and $t=\ell+3\ln\ell$.
Then $w=o(\sqrt\ell)$, $c_k/w=o(1)$, and
$(m-1)e^{-t}\le\ell^{-3}$ uniformly in $m\le k$.
The bracket in \eqref{prediction:eq:finite-code-success} is at least
a deterministic $v_k=u-o(1)$. Choose $m=\lceil kS/v_k\rceil$
for fixed $S<u$, or $m=k$ for the endpoint sequence.
These codes attain the asserted success at width
$m\mathsf U/\ln2+O(1)$; information is at most width.
\end{proof}

\subsection{Entropy-transfer evaluations}
\label{prediction:sec:transfer}

For noncritical regimes, entropy transfer can evaluate the compatible
mass more sharply. The output $P'$ from $\mu(\cdot\mid E')$ satisfies
\begin{equation}
 D(P'\Vert Q)=\E_{P'}\ln f_\nu+D(P'\Vert P_\nu)\ge L.
 \label{signal:eq:mixture-identity}
\end{equation}
Suppose a continuous nondecreasing $\Psi$ obeys
$D(\xi P\Vert Q)\le\Psi(D(\xi\Vert\mu))$ for the input laws
supported on $T$ used here. Since conditioned-source divergence is
$\ln(1/\mu(E'))$, selection gives
\begin{equation}
 -\ln\mu(E)\ge\Psi^\leftarrow(L)-\ln(4/s),\qquad
 \Psi^\leftarrow(L)=\inf\{r\in\operatorname{dom}\Psi:\Psi(r)\ge L\}.
 \label{prediction:eq:entropy-transfer}
\end{equation}
The inverse is zero below $\Psi(0)$ and infinite for an empty defining
set; a sharper valid concentration threshold may be used in $L$.

This also evaluates the finite profile. Suppose $\mu$ has support
$\mathcal X$ of size $m$, $\mathsf V(x)=C$ on $T$, $0\le L\le C$,
and transfer holds for every input law supported on $T$.
The full empirical mixture of a tuple in $W_{n_*}(C-L)$ satisfies
$D(\widehat\xi P\Vert Q)\ge L$, hence
$D(\widehat\xi\Vert\mu)\ge\Psi^\leftarrow(L)$.
There are at most $(n_*+1)^m$ types, and each has probability at most
$e^{-n_*D(\widehat\xi\Vert\mu)}$
\cite[Lemma~2.3]{csiszar2004}: its class has at most
$e^{n_*H(\widehat\xi)}$ sequences of individual probability
$e^{n_*\sum_x\widehat\xi(x)\ln\mu(x)}$. Consequently
\begin{equation}
 \mathcal H_{n_*}(C-L;\mu)
 \ge\Psi^\leftarrow(L)-\frac{m\ln(n_*+1)}{n_*}.
 \label{prediction:eq:type-profile}
\end{equation}
The selected set and score work for every $n_*$.
Theorem~\ref{framework:thm:source-mass} and $n_*\to\infty$ at fixed
source alphabet therefore recover \eqref{prediction:eq:entropy-transfer}.

For a product source and channel, put $Q_i=\mu_iP_i$.
Concave nondecreasing coordinate bounds
$D(pP_i\Vert Q_i)\le\psi_i(D(p\Vert\mu_i))$ tensorize as
\[
 \Psi(r)=\sup_{\substack{\sum_i r_i\le r\\r_i\ge0}}
              \sum_i\psi_i(r_i),
 \qquad r_i\in\operatorname{dom}\psi_i.
\]
Indeed, with $a_i=\E D(P_{X_i\mid X^{i-1}}\Vert\mu_i)$,
convexity gives
$\E D(P_{X_i\mid Z^{i-1}}\Vert\mu_i)\le a_i$.
The output chain rule and concavity give
$D(P_Z\Vert\bigotimes_iQ_i)\le\sum_i\psi_i(a_i)$, while
$\sum_i a_i=D(P_X\Vert\mu)$. Thus the conditioned input may be
dependent. The binary calculation below uses this rule; the Gaussian
calculation includes the shell's moment bound through entropy power.

\section{Binary identification costs}
\label{prediction:sec:binary}

The binary channel has constant full-information value $dF(\rho)$.
Its entropy-transfer curve gives a finite compatible-set bound;
affinity gives the uniform critical-window remainder.

\subsection{The compatible-set inverse}

We use $F$ from~\eqref{signal:eq:notation}, with inverse $F^{-1}:[0,\ln2]\to[0,1]$;
$h_2^{-1}$ takes values in $[0,1/2]$.

\begin{lemma}[Finite compatible-set bound]
\label{signal:lem:compatible}
For $A\subseteq\{-1,1\}^d$ with $q=Q(A)>0$ and $0<s\le1$, let
\[
 \mathcal B_A=\{x:P_x(A)\ge s\},\qquad
 T=\ln\frac{s}{2q}
      -\sqrt{2d\theta^2\ln(4/s)}.
\]
If $0<T\le dF(\rho)$, then
\begin{equation}
 \log_2|\mathcal B_A|
 \le d\,h_2\!\left(\frac{1-F^{-1}(T/d)/\rho}{2}\right)
       +\log_2(4/s).
 \label{signal:eq:compatible}
\end{equation}
If $T>dF(\rho)$, the set is empty. For $T\le0$ the trivial bound
$|\mathcal B_A|\le2^d$ applies. When $q=0$, it is empty.
\end{lemma}

\begin{proof}[Proof of Lemma~\ref{signal:lem:compatible}]
Absolute continuity treats $q=0$, and $T\le0$ uses the trivial
cardinality bound. Suppose $q,T>0$ and $\mathcal B_A$ is nonempty.
Use the selected set and density from the proof of
Lemma~\ref{prediction:lem:common-score} under the uniform cube law:
$|\mathcal B'|\ge(s/4)|\mathcal B_A|$ and
$P_x\{\ln f\ge\ln(s/(2q))\}\ge s/4$ on $\mathcal B'$.
A coordinate change alters $\ln f$ by at most $2\theta$, so bounded
differences under $P_x$ \cite{signal:mcdiarmid1989} gives
$P_x\{\ln f-\E_{P_x}\ln f\ge t\} \le e^{-t^2/(2d\theta^2)}.$
The selected probability $s/4$ permits the sharper $\ln(4/s)$
threshold: $\E_{P_x}\ln f<T$ would make this probability strictly
less than $s/4$. Thus the common score is at least $T$, which
excludes $T>dF(\rho)$ by nonnegative relative entropy.
Otherwise Mrs Gerber's lemma \cite{signal:wyner1973} gives, for
every input law $\xi$ on the cube,
\begin{equation}
 D(\xi P\Vert Q)\le\Psi(D(\xi\Vert\mu)),\qquad
 \Psi(r)=dF\!\left(\rho F^{-1}(r/d)\right),\quad
 0\le r\le d\ln2.
 \label{signal:eq:mgl}
\end{equation}
Equation~\eqref{prediction:eq:entropy-transfer} gives
$-\ln\mu(\mathcal B_A)\ge
dF(F^{-1}(T/d)/\rho)-\ln(4/s)$.
Substitute $\mu(\mathcal B_A)=|\mathcal B_A|/2^d$.
Equivalently, \eqref{prediction:eq:type-profile} with $m=2^d$,
followed by $n_*\to\infty$ at fixed $d$, gives the same bound.
\end{proof}

\subsection{The capacity window}
\label{signal:fb:sec:window}

\begin{proof}[Proof of Theorem~\ref{signal:thm:window}]
We first locate the full-data success level and bound the compatible
source mass. Exact storage of designated records then matches the
resulting converse, including the finite-model endpoint.

Under $P_x$, $\ln L_x$ is an affine sum of independent signs,
with mean $D$, variance $V$, and Berry--Esseen error
$O_{\rho_0}(d^{-1/2})$. The ratio
$V/D=(1-\rho^2)\theta^2/F(\rho)$ extends continuously to $2$ at
$\rho=0$ and is bounded above and below on $[0,\rho_0]$.
Thus $|z|\le T_0$ gives $D,V\asymp_{\rho_0,T_0}\ell$ and
$d\gtrsim\ell$. The tail estimates for the log-likelihood ratio at $\ell\pm O(\ln\ell)$,
together with \eqref{prediction:eq:ceiling} and
\eqref{prediction:eq:threshold-success}, give
$U,S_*=\Phi(z)+O_{\rho_0,T_0}(\ln\ell/\sqrt\ell)$; regions of
$Q$-mass greater than $\ell/k$ contribute at most $1/\ell$.
This proves \eqref{signal:eq:window-bayes}.

For the source mass, take $g=\ell$ and $s=1/\ell$. Uniformly for
every mixture of binary channel laws, the bounded-differences
calculation above permits
\[
 C=D,\qquad
 \Gamma=\sqrt{2d\theta^2\ln(8/s)},\qquad
 \Delta=D-\ln\frac{sk}{2g}+\Gamma
       =O_{\rho_0,T_0}(\sqrt{\ell\ln\ell}).
\]
If $\Delta<0$, all small-region compatible sets have zero mass.
Otherwise Lemma~\ref{prediction:lem:common-score} applies to
every region of $Q$-mass at most $g/k$ with this same $\Delta$.
The one-coordinate affinity calculation gives
$\mathsf a(x,x')=b_\rho d_H(x,x'),\qquad b_\rho=-\tfrac12\ln(1-\rho^2)\ge F(\rho).$
The last inequality follows by differentiating:
$\rho/(1-\rho^2)\ge\operatorname{atanh}\rho$, and both
functions vanish at zero. Thus an affinity ball of radius
$a_0=\Delta+\ln2$ has Hamming fraction at most
$\xi=\frac{a_0}{b_\rho d} =O_{\rho_0,T_0}\!\left(\sqrt{\frac{\ln\ell}{\ell}}\right).$
For large $k$, $\xi<1/2$, and Hamming-ball counting yields
$p_\mu(a_0)\le
\exp\{-d\ln2[1-h_2(\xi)]\}$.
Use Lemma~\ref{prediction:lem:affinity-profile} with
$M_*=\lfloor2e^\Delta\rfloor$ and $n_*=\lceil M_*\ell\rceil$.
Since $\ln M_*\le\Delta+\ln2$ and $d\gtrsim\ell$,
\[
 \mathcal H_{n_*}(\Delta;\mu)
 \ge d\ln2\,[1-O_{\rho_0,T_0}(\omega_\ell)],
 \qquad
 \omega_\ell=\frac{(\ln\ell)^{3/2}}{\sqrt\ell}.
\]
The matching fine cover consists of singleton cells:
$N=2^d$, $b_U=0$, $\mathsf U=\ln(2^d+1)$, and
$\mathsf G\le d(\ln2)h_2(\xi)+o(1)=o(d)$.
These cells verify the geometry in
Theorem~\ref{prediction:thm:profile-code}; the following direct use
of its finite bounds retains uniform remainders and exact endpoints.

The selection cost $\ln(4/s)=O(\ln\ell)$ is lower order on
the same scale. Equation~\eqref{prediction:eq:profile-mass}
therefore gives compatible prior mass at most
$2^{-d[1-O_{\rho_0,T_0}(\omega_\ell)]}$.
Equation~\eqref{signal:eq:finite-information}, with the ceiling
already proved, now yields
$I(X;M\mid R)/(kd)\ge S/u-O_{\rho_0,T_0}(\omega_\ell)$.
The error is uniform in the joint encoder and its success $S$,
since $u\ge\Phi(-T_0)>0$.

For achievability, use the finite-label construction with exact labels. There is no loss in the log-likelihood ratio, and
\eqref{prediction:eq:threshold-success} gives conditional success
at least $u-a_\ell$ from any designated $n$ complete records, where
$a_\ell=C_{\rho_0,T_0}\ln\ell/\sqrt\ell$.
Guess if $S\le1/k$. Otherwise put
\begin{equation}
 n_0=\lceil k/\ell\rceil,\qquad
 \widetilde n=\max\{n_0,\lceil kS/(u-a_\ell)\rceil\}.
 \label{signal:fb:eq:window-retained-count}
\end{equation}
If $\widetilde n\le k$, storing these records uses
$B=\widetilde nd$ bits and achieves success at least $S$, with
$B/(kd)\le S/u+O(a_\ell+1/\ell)$.
If $\widetilde n>k$, then $S>u-a_\ell$; full storage and exact Bayes
decoding give $B/(kd)=1\le S/u+a_\ell/u$ and reach the feasible target.
Since $u\ge\Phi(-T_0)>0$, both branches give the width upper bound,
including exact finite-model Bayes success. The information upper
bound and width converse follow from $I(X;M\mid R)\le H(M\mid R)\le B$.

\end{proof}

\paragraph{Weak-signal specialization.}
\label{signal:cor:weak-window}
Suppose $d\ge k^{0.1}$ and
$\rho^2d=2\ell+\tau\sqrt\ell$ with $|\tau|\le T_0$.
Then \eqref{signal:eq:window-bayes} and
\eqref{signal:eq:window-information} hold with
$u(\tau)=\Phi(\tau/(2\sqrt2))$.
In particular, for a nonnegative excess-error tolerance $\epsilon$,
either cost infimum for success at least $(S_*-\epsilon)_+$ is
\begin{equation}
 kd\left[\left(1-\frac{\epsilon}{u(\tau)}\right)_+
                +O_{T_0}(\omega_\ell)\right].
 \label{signal:eq:window-excess}
\end{equation}
Indeed, writing $\lambda=\rho^2d$, the expansions
$D=\lambda/2+O(\ell^2/d)$ and
$V=\lambda+O(\ell^2/d)$ give
$z=\tau/(2\sqrt2)+O_{T_0}(\ell^{-1/2})$.
Apply Theorem~\ref{signal:thm:window} and the Lipschitz continuity
of $\Phi$. The positive-part map is also Lipschitz, giving
\eqref{signal:eq:window-excess}.

\label{signal:rem:brown-normalization}

In the normalization \eqref{a3:eq:critical-signal}, exact binomial
summation at $a=2$ and $d=65{,}536$ gives
$S_*=0.649285,0.605894,0.574868$ for $k=10^3,10^6,10^{12}$,
respectively, illustrating the slow convergence to $1/2$.

\section{Gaussian identification costs}
\label{gaussian:app:identification}

Use the same encoder and index, but let $X_j\sim N(0,I_d)$ independently
and $Z=\rho X_J+\sqrt{1-\rho^2}\,G$, with independent standard Gaussian $G$.
The same record--query law arises from two noisy observations of a hidden center:
$X_j=\sqrt\rho\,\Theta_j+\sqrt{1-\rho}\,E_j$ and
$Z=\sqrt\rho\,\Theta_J+\sqrt{1-\rho}\,E_0$.
Here $\Theta_1,\ldots,\Theta_k,E_0,E_1,\ldots,E_k$ are independent standard Gaussian vectors; neither
encoder nor decoder observes the centers.
The costs, in bits, are
$I_{\rm tot}=I(X;M\mid R)$,
$I_{\rm exc}=I(X;M\mid\Theta,R)$, and fixed width $B$.
\begin{theorem}[Gaussian critical-window memory law]
\label{gaussian:thm:critical}
Let $k\to\infty$, $d\ge k^{1/10}$, and
\begin{equation}
 \rho^2d=2\ln k+\tau_k\sqrt{\ln k},\qquad
 |\tau_k|\le T<\infty,\qquad u_k=\Phi(\tau_k/(2\sqrt2)).
 \label{gaussian:eq:window}
\end{equation}
Uniformly in these parameters, $S_*=u_k+o(1)$, and every joint protocol
of success $S$ satisfies, for $C\in\{I_{\rm tot},I_{\rm exc},B\}$,
\begin{equation}
 C\ge\left(\frac{S}{4u_k}-e_k\right)kd\log_2\ln k,
 \qquad e_k\to0.
 \label{gaussian:eq:critical-lower}
\end{equation}
If $\tau_k\to\tau$, put $u=\Phi(\tau/(2\sqrt2))$. For each fixed
$0<S<u$, all three costs have the matching optimum
\begin{equation}
 \inf_{\Pr(\widehat J=J)\ge S}C
 =\left(\frac{S}{4u}+o(1)\right)kd\log_2\ln k.
 \label{gaussian:eq:critical-rate}
\end{equation}
Every sequence with success $S_*-o(1)$ has leading cost at least
$(1/4-o(1))kd\log_2\ln k$, and a finite-width sequence attains it.
\end{theorem}

In the Gaussian critical window, the true log-likelihood ratio has mean $l + O(\sqrt{l})$ and standard deviation $(1+o(1))\sqrt{2l}$ (where $l = \ln k$). To keep the shared-response deficit below $\Delta = O(\sqrt{l \ln l})$ on the typical shell $\|x\|^2 \approx d$, compatible records must lie inside Bhattacharyya affinity balls of squared Euclidean radius $r_{\text{cov}}^2 = 8(1-\rho^2)(\Delta+\ln 2)/\rho^2 = O(d\sqrt{\ln l / l})$. The Gaussian small-ball probability at radius $r_{\text{cov}} = O(\sqrt{d}(\ln l/l)^{1/4})$ is at most $\exp\{-\frac{d}{4}\ln l+O(d\ln\ln l)\}$, giving source exponent $\mathcal{H}_{n_*} \approx \frac{d}{4}\ln l$ nats, or $\frac{1}{4}d\log_2\ln k$ bits per retained record. Conversely, quantizing the typical shell at resolution $r_U^2 = \frac{d}{\sqrt{l}\ln l}$ bounds the within-cell KL divergence by $b_U = \frac{\rho^2 r_U^2}{2(1-\rho^2)} = O(\sqrt{l}/\ln l) = o(\sqrt{l})$, preserving the leading term of Bayes success $u_k = \Phi(\tau_k/(2\sqrt{2}))$. Moreover, in the latent-center model $X_j = \sqrt{\rho}\Theta_j + \sqrt{1-\rho}E_j$, the mutual information with the true centers is only $I(\Theta; X) = O(kd\rho) = o(kd\log_2\ln k)$, proving that the leading memory cost is almost entirely sample-specific noise memorization $I(X; M \mid \Theta, R)$.

We use the experiment of Theorem~\ref{gaussian:thm:critical}.
In the proofs below, logarithms and information are in nats:
$B$ bits correspond to logarithmic alphabet width $B\ln2$.
Write $\gamma_d=N(0,I_d)$, $\sigma^2=1-\rho^2$,
$P_x=N(\rho x,\sigma^2I_d)$, and $Q=\gamma_d$.

\subsection{Gaussian mixture concentration}

\label{gaussian:g:concentration}
Let $\nu$ be supported on $\{v:\|v\|\le r\}$, and put
$f=d(\int P_v\,\nu(dv))/d\gamma_d$ and
$K_r=\rho(1+\rho^2)r/\sigma$. For $\|x\|\le r$ and $t>0$,
\[
 P_x\{\ln f-\E_{P_x}\ln f>K_r\sqrt{2t}+\rho^2\sqrt{dt}\}
 \le2e^{-t}.
\]
To see this, the single-record likelihood ratio is
\begin{equation}
 L_x(z)=\sigma^{-d}
 \exp\left\{-\frac{\|z-\rho x\|^2}{2\sigma^2}
                  +\frac{\|z\|^2}{2}\right\}.
 \label{gaussian:g:likelihood}
\end{equation}
Adding the compensating quadratic in
$h(z)=\ln f(z)+\rho^2\|z\|^2/(2\sigma^2)$ cancels the
$z$-quadratic inside each component log-likelihood ratio. Differentiation
under the bounded-support mixture gives
$\nabla h(z)=(\rho/\sigma^2)\E_{\nu_z}V$, where $\nu_z$ is
the tilted input law. Thus
$H_x(G)=h(\rho x+\sigma G)-(\rho^3/\sigma)x\cdot G$ is
$K_r$-Lipschitz, and
\[
 \ln f(\rho x+\sigma G)-\E_{P_x}\ln f
 =H_x(G)-\E H_x(G)-\frac{\rho^2}{2}(\|G\|^2-d).
\]
Gaussian concentration bounds the first term by $K_r\sqrt{2t}$
outside an event of probability $e^{-t}$.
The bound $\Prb\{d-\|G\|^2\ge2\sqrt{dt}\}\le e^{-t}$
\cite{gaussian:laurent2000} treats the second term; a union bound
proves the bound.

Set $E_\eta=\{x:d(1-\eta)\le\|x\|^2\le d(1+\eta)\}$ and
$r_\eta=\sqrt{d(1+\eta)}$, where $0<\eta<1$.

\subsection{Proof of the Gaussian critical-window memory law}
\label{gaussian:g:critical-proof}\label{gaussian:g:quantizer}
Write $\ell=\ln k$, $\tau=\tau_k$, $\Lambda=\rho^2d=2\ell+\tau\sqrt\ell$, and
$u=\Phi(\tau/(2\sqrt2))$. Choose
$g=\ell$, $s=\ell^{-1}$, and $\eta=4\sqrt{\ln\ell/d}$.
The chi-square tail bound gives
\begin{equation}
 \varepsilon_E:=\gamma_d(E_\eta^c)
 \le2e^{-d\eta^2/8}=2\ell^{-2}.
 \label{gaussian:g:shell-tail}
\end{equation}
We now compute the finite-mixture profile on this shell.
The exact channel divergence and
the mixture concentration bound give
\[
 C_{\rm sh}=-\frac d2\ln(1-\rho^2)+\frac{\rho^2d\eta}{2},
 \qquad
 \Gamma=K_{r_\eta}\sqrt{2\ln(16/s)}
                +\rho^2\sqrt{d\ln(16/s)}.
\]
For every region of $Q$-mass at most $\ell/k$, the common-score
deficit can therefore be bounded by
$\Delta=C_{\rm sh}-\ln\frac{sk}{2g}+\Gamma =O_T(\sqrt{\ell\ln\ell}).$
Here
$C_{\rm sh}=\ell+\tau\sqrt\ell/2+o(1)$ and
$\Gamma=O_T(\sqrt{\ell\ln\ell})$, uniformly under
$d\ge k^{1/10}$ and $|\tau|\le T$.
If $\Delta<0$, the compatible mass is zero.
Otherwise the Gaussian affinity distance is
$\mathsf a(x,x')=\frac{\rho^2}{8\sigma^2}\|x-x'\|^2.$
Thus its ball of radius $a_0=\Delta+\ln2$ is a Euclidean ball
of squared radius
$r_{\rm cov}^2=8\sigma^2a_0/\rho^2$, where
$\frac{r_{\rm cov}^2}{d} =O_T\!\left(\sqrt{\frac{\ln\ell}{\ell}}\right).$
The maximum Gaussian density and Euclidean ball volume imply,
uniformly in its center,
\[
 p_{\gamma_d}(a_0)
 \le\frac{r_{\rm cov}^{\,d}}{2^{d/2}\Gamma(d/2+1)}
 \le\left(\frac{e r_{\rm cov}^2}{d}\right)^{d/2}.
\]
The restriction to $E_\eta$ only decreases this probability.
Thus $\mathsf h_\Delta\ge(d/4)\ln\ell-(d/4)\ln\ln\ell-O_T(d)$,
with mass measured under the original source $\gamma_d$.

For the matching fine cover, take a maximal $r_U$-separated net
of the outer ball, where
$r_U^2=\frac{d}{\sqrt\ell\ln\ell}.$
A volume comparison gives
$\mathcal N_\ell\le(1+2r_\eta/r_U)^d$.
Assign each shell point to the first net ball containing it and use
one invalid label outside the shell. The alphabet satisfies
\begin{equation}
 \mathsf U_\ell:=\ln(\mathcal N_\ell+1)
 \le\frac d4\ln\ell+\frac d2\ln\ln\ell+O(d).
 \label{gaussian:g:alphabet}
\end{equation}
Since $D(P_x\Vert P_c)=\rho^2\|x-c\|^2/(2\sigma^2)=4\mathsf a(x,c)$, $b_U=\rho^2r_U^2/(2\sigma^2)
=O_T(\sqrt\ell/\ln\ell)=o(\sqrt\ell)$ and $b_U\le\Delta$
eventually, while $\mathsf G=O_T(d\ln\ln\ell)=o(d\ln\ell)$.
With $M_*=\lceil2e^\Delta\rceil$ and $n_*=\lceil M_*\ell\rceil$,
the thinning, center choice, and $\ln M_*$ terms in
Lemma~\ref{prediction:lem:affinity-profile} together cost
$O_T(d\ln\ell/\ell+\sqrt{\ell\ln\ell})=o(d)$ in the lower bound.
Set $a_k=(\mathcal H_{n_*}(\Delta;\gamma_d)-\ln(4/s))_+$.
The profile and compatible-mass bounds give
\begin{align}
 \mathcal H_{n_*}(\Delta;\gamma_d)
 =\mathsf U_\ell+o(d\ln\ell)
 &=\left(\frac14+o(1)\right)d\ln\ell,
 \label{gaussian:g:matched-profile}\\
 a_k&\ge\frac d4\ln\ell-\frac d4\ln\ln\ell-O_T(d)
 =\left(\frac14-o(1)\right)d\ln\ell.
 \label{gaussian:g:critical-exponent}
\end{align}
The compatible mass is at most $e^{-a_k}$; the shell tail is paid
separately in coverage.

Let $V$ denote the label assigned by this quantizer. For its use in the
population decoder in Appendix~\ref{gaussian:app:population}, we also bound the
mean-square reconstruction error and the resulting information-density loss.
Set $\widehat x(V)=0$ on label $0$ and use the center otherwise. Cauchy--Schwarz, $\E\|X\|^4=d^2+2d$,
and \eqref{gaussian:g:shell-tail} give discarded second moment
$O(d/\ell)$. Conditional means improve the resulting error:
\begin{equation}
 \E\|X-\E[X\mid V]\|^2
 \le\E\|X-\widehat x(V)\|^2
 \le r_U^2+O(d/\ell)
 =d\delta_\ell,\qquad
 \delta_\ell=O((\sqrt\ell\ln\ell)^{-1}).
 \label{gaussian:g:quantizer-mse}
\end{equation}
Using $c(v)=\E[X\mid V=v]$ in
\eqref{prediction:eq:average-label-stability} bounds the information-density loss:
\begin{align}
 \E(i_X-i_V)&=I(X;Z\mid V)\notag\\
 &\le\frac{\rho^2}{2\sigma^2}
        \E\|X-\E[X\mid V]\|^2
 \le\frac{\Lambda\delta_\ell}{2\sigma^2}=o(\sqrt\ell),
 \label{gaussian:g:mean-density-loss}\\
 \E|i_X-i_V|&\le I(X;Z\mid V)+2=o(\sqrt\ell),\notag\\
 \frac{i_X-i_V}{\sqrt\ell}&\longrightarrow0\quad\text{in probability}.
 \label{gaussian:g:density-transfer}
\end{align}
For the success ceiling, expand \eqref{gaussian:g:likelihood} under
$Z=\rho x+\sigma G$:
\begin{equation}
 \begin{split}
 \ln L_x(Z)
 &=C+\frac{\rho^2}{2}(\|x\|^2-d)+\rho\sigma x\cdot G\\
 &\quad-\frac{\rho^2}{2}(\|G\|^2-d),
 \qquad C=-\frac d2\ln(1-\rho^2).
 \end{split}
 \label{gaussian:g:log-likelihood}
\end{equation}
On $E_\eta$, division by $\sqrt\Lambda$ leaves a normal term of
variance $1+o(1)$, a shift bounded by $\sqrt\Lambda\eta/2=o(1)$,
and a quadratic term of second moment $\rho^2/2=o(1)$.
Since $(C-\ell)/\sqrt\Lambda=\tau/(2\sqrt2)+o(1)$, Slutsky's
theorem gives uniformly
\begin{equation}
 P_x\{\ln L_x(Z)\ge t\}=u+o(1),
 \qquad t=\ell+O(\ln\ell).
 \label{gaussian:g:true-density}
\end{equation}
Splitting at $t=\ell-2\ln\ell$ yields
\begin{equation}
 P_x(A)\le P_x\{\ln L_x\ge t\}+e^tQ(A)\le u+o(1),
 \quad x\in E_\eta,\quad Q(A)\le\ell/k.
 \label{gaussian:g:ceiling}
\end{equation}
The actual query marginal is $Q_\mu=\gamma_d$.
The profile, shell tail, and log-likelihood ratio limit verify
\eqref{prediction:eq:matching-geometry}--\eqref{prediction:eq:matching-stability}.
Theorem~\ref{prediction:thm:profile-code} gives $S_*=u+o(1)$ and
the fixed-interior and near-Bayes total-information and width bounds in
Theorem~\ref{gaussian:thm:critical}.
For every joint message and achieved success, its finite converse is
\begin{equation}
 I(X;M\mid R)
 \ge k a_k\frac{(S-s-g^{-1}-\varepsilon_E)_+}{U}-k\ln2
 \ge\left(\frac{S}{4u}-o(1)\right)kd\ln\ell,
 \qquad U=u+o(1).
 \label{gaussian:g:converse}
\end{equation}
The remainders are uniform for bounded offsets and all $S\in[0,1]$,
since $u$ is bounded away from zero.

\paragraph{Hidden-center information.}
\label{gaussian:bridge:clusters}

In the latent-center model above,
Gaussian conditioning recovers the channel $P_x$ used above.
The Markov chain $\Theta-X-M$ conditional on $R$ gives
\begin{equation}
 I_{\rm tot}=I_{\rm exc}+I(\Theta;M\mid R),\qquad
 I(\Theta;M\mid R)\le I(\Theta;X)
 =\frac{kd}{2}\ln\frac1{1-\rho}.
 \label{gaussian:bridge:subtraction}
\end{equation}
The finite center term is $O(kd\rho)=o(kd\ln\ln k)$, so the same
lower and upper leading costs hold for $I_{\rm exc}$, both at fixed
interior success and along the near-Bayes sequence. Converting nats to
bits completes Theorem~\ref{gaussian:thm:critical}.

\subsection{A finite compatible-mass refinement}
\label{gaussian:g:inverse-section}\label{gaussian:g:inverse}

For any $0<\eta<1$ and measurable region $A$, let $q=Q(A)>0$, $s\in(0,1)$, and
$B=E_\eta\cap\{x:P_x(A)\ge s\}$. For the mixture-deviation
allowance $t_L$ and resulting common-score threshold $T$, define
\begin{align*}
 L&=\ln(16/s),&
 t_L&=K_{r_\eta}\sqrt{2L}+\rho^2\sqrt{dL},\\
 T&=\ln\frac{s}{2q}-t_L,&
 H&=e^{\rho^2\eta-2T/d}-\sigma^2.
\end{align*}
If $H\le0$, then $\gamma_d(B)=0$. Otherwise,
\begin{equation}
 \ln\frac1{\gamma_d(B)}
 \ge\frac d2\ln\frac{\rho^2}{H}-\frac{d\eta}{2}-\ln\frac4s.
 \label{gaussian:g:finite-inverse}
\end{equation}
If $q=0$, the compatible set is empty.

To verify the bound,
for $\beta=\gamma_d(B)>0$,
Lemma~\ref{prediction:lem:common-score} and the mixture bound select $B'$ of mass
$\beta'\ge s\beta/4$ whose output $P'$ has
$D(P'\Vert\gamma_d)\ge T$.
For $U\sim\gamma_d(\cdot\mid B')$, the conditioned density gives
\[
 h(U)=\frac d2\ln(2\pi)+\frac12\E\|U\|^2+\ln\beta'
 \ge\frac d2\ln(2\pi e)-\frac{d\eta}{2}+\ln\beta'.
\]
Apply the entropy-power inequality \cite{gaussian:rioul2011}
to $\rho U+\sigma G$ and use
$\E\|\rho U+\sigma G\|^2\le d(1+\rho^2\eta)$:
\begin{equation}
 D(P'\Vert\gamma_d)
 \le\frac{d\rho^2\eta}{2}
 -\frac d2\ln[\sigma^2+\rho^2e^{-\eta}(\beta')^{2/d}].
 \label{gaussian:g:entropy-inverse}
\end{equation}
Bounded input and nondegenerate noise ensure finite integrals.
Thus the transfer function is
$\Psi(r)=d\rho^2\eta/2-(d/2)\ln[\sigma^2+\rho^2e^{-\eta-2r/d}]$.
The lower bound $T$ forces
$0<\rho^2e^{-\eta}(\beta')^{2/d}\le H$.
Use $\beta'\ge s\beta/4$ to obtain the claim; absolute continuity
treats $q=0$.

\section{From identification to population learning}
\label{a3:sec:population}

A population sample contains unseen, singleton, and multiply observed
classes. The identification lower bound controls singletons; to turn
it into a learning law, their contribution must be separated from the
other classes and information about the population itself.

\subsection{One singleton reduction}
\label{a3:sec:singleton-reduction}\label{gaussian:p:singletons}

For $n$ independent uniform labels on $[n]$, let $X_S=(L,F)$
contain the singleton labels in training order and their features.
With $K=|L|$, $\mu_n=\E K/n=(1-1/n)^{n-1}$,
and $b_n$ the probability that a fresh label has at least two training
representatives, bounded differences gives
\begin{equation}
 \mathcal T_n=\{|K-\mu_nn|\le n^{3/4}\},\qquad
 \Pr(\mathcal T_n^c)\le q_n:=2e^{-\sqrt n/2},
 \label{a3:eq:singleton-count-tail}
\end{equation}
since changing one of the $n$ uniform training labels changes $K$
by at most two.

Averaging the independent class populations makes singleton features
independent records. Given $L$ and a singleton query, its position is
uniform; this conditioning does not change the training law further.
Other labels and their data can be simulated using private randomness
independent of $(F,J,Z)$. The original learner on this simulated sample
therefore has the same joint message and singleton success $s_l$.
Mapping outputs outside $L$ into $L$ only increases that success.

Uniformly on $\mathcal T_n$, the two evaluations above give
\[
 \mathcal H_{n_*(|l|)}(b_{|l|};\mu)/\ln2=(1+o(1))a_n,\qquad
 a_n=d\ \text{(binary)},\quad
 a_n=(d/4)\log_2\ln n\ \text{(Gaussian)}.
\]
The mixture order may depend on $|l|$.
Write $u_n$ for the leading singleton-success term in the corresponding
identification law.
Equation~\eqref{prediction:eq:all-success-profile}, uniformly over
all $s_l\in[0,1]$ and joint learners, gives
$I(F;M\mid L=l,R)\ge(a_n/u_n)|l|s_l-o(na_n)$, with
$\inf_nu_n>0$. The chain rule, nonnegativity, and
$Ks_L\le n$ on the exceptional occupancy event imply
\begin{equation}
 I(X_S;M\mid R)\ge(a_n/u_n)\E[Ks_L]-o(na_n).
 \label{a3:eq:singleton-unconditional-information}
\end{equation}
The $K=0$ term is zero.

Unseen classes share one predictive law, so their disjoint decision
regions contribute at most $1/n$; nonsingletons contribute at most
$b_n$. The single decoders below attain
$S_n^*=b_n+\mu_nu_n+o(1)$. Hence $S\ge S_n^*-\epsilon$ requires
\begin{equation}
 \E[Ks_L]\ge n(\mu_nu_n-\epsilon)-o(n).
 \label{a3:eq:weighted-singleton-success}
\end{equation}
For the population $\Pi$, the chain rule gives
\begin{equation}
 I(X_S;M\mid\Pi,R)\ge I(X_S;M\mid R)-I(X_S;\Pi).
 \label{gaussian:p:center-subtraction}
\end{equation}
Each model has $I(X_S;\Pi)=o(na_n)$, so
\begin{equation}
 I(X_S;M\mid\Pi,R)
 \ge\bigl[(\mu_n-\epsilon/u_n)_+-o(1)\bigr]na_n.
 \label{prediction:eq:population-transfer}
\end{equation}
This reduction permits a joint message for all classes. All information
in this section is in bits.

\subsection{The binary population}
In the uniform-mixture hypercube model
\cite[Definitions~2.1--2.3 and~4.1]{brown2021}, the population $P$
has $n$ independent classes. Independently for every class-coordinate,
it fixes a uniformly chosen sign with probability $\rho$.
A labeled observation chooses a uniform class, uses its fixed signs,
and draws independent uniform signs elsewhere. Given $P$, training
consists of $n$ independent observations. The learner retains $M$
and predicts a fresh label from its feature and public coins
$R\perp(P,X)$. Error averages over the population, sample, query,
and learner randomness; $L_*$ is the full-sample optimum.

Use $\mu_1=\mu_n$ in the critical normalization
\begin{equation}
 \mu_1=\frac{\mathbb E K}{n}
       =\left(1-\frac1n\right)^{n-1},\qquad
 \rho^2d=2\ln(a\mu_1 n)-\ln\ln n,
 \quad d\ge n^{1/10},\quad a>1.
 \label{a3:eq:population-signal}
\end{equation}
All statements below concern sufficiently large $n$, so $0<\rho<1$.

\begin{theorem}[Sample-specific information for population prediction]
\label{a3:thm:population}
For every learner of population error at most $L_*+\epsilon$ in the
model \eqref{a3:eq:population-signal},
\begin{equation}
 I(X_S;M\mid P,R)\ge\mu_1nd-2nd\epsilon-o(nd).
 \label{a3:eq:population-information}
\end{equation}
The remainder is uniform over learners and over $d\ge n^{1/10}$.
Furthermore,
\begin{equation}
 H(X_S\mid P)=(1+o(1))\mu_1nd.
 \label{a3:eq:singleton-entropy-asymptotic}
\end{equation}
Thus, if $\epsilon=o(1)$,
\begin{align}
 I(X_S;M\mid P,R)&=(1-o(1))H(X_S\mid P),\nonumber\\
 I(X;M\mid P,R)&\ge(1-o(1))H(X_S\mid P).
 \label{a3:eq:population-endpoint}
\end{align}
\end{theorem}

After one observed singleton bit, its coordinate is still fixed with
posterior probability $\rho$, so a fresh bit agrees with probability
$(1+\rho)/2$. The singleton channel is therefore the BSC in
Definition~\ref{a3:def:experiment}. On $\mathcal T_n$,
\begin{equation}
 a_K=\frac{a\mu_1n}{K}\sqrt{\frac{\ln K}{\ln n}}\to a,
 \qquad \rho^2d=2\ln(a_KK)-\ln\ln K.
 \label{a3:eq:random-count-parameter}
\end{equation}
Thus Corollary~\ref{a3:thm:critical} supplies the common reduction
with $a_n=d$ and $u_n=1/2$, uniformly at typical $K$.

\paragraph{A simultaneous population decoder.}
\label{a3:sec:population-benchmark}
For nonsingletons, retain two representatives
and accept a label
when both have distance at most $d/2-3\rho d/8$ from the query.
If none accepts, predict the nearest singleton. At a true nonsingleton,
Hoeffding bounds rejection by $2e^{-\rho^2d/32}=o(1)$.
For a wrong pair $V,V'$ and independent query $Z$, one coordinate
$W=(V_i+V_i')Z_i$ has moment generating function
\begin{equation}
 \mathbb E e^{tW}=(1-\rho)/2+(1+\rho)\cosh(2t)/2,
 \quad \ln\mathbb E e^{tW}=(1+\rho)t^2+O(t^4).
 \label{a3:eq:wrong-class-mgf}
\end{equation}
Both tests passing requires $\sum W_i\ge3\rho d/2$.
At $t=3\rho/[4(1+\rho)]$, Chernoff gives
\begin{equation}
 \Pr\{\text{both wrong tests pass}\}
 \le e^{-9\rho^2d/[16(1+\rho)]+O(d\rho^4)}=n^{-9/8+o(1)}.
 \label{a3:eq:wrong-class-test}
\end{equation}
A union bound controls all wrong labels. The conditional binary
identification law gives singleton success $1/2-o(1)$ uniformly on
$\mathcal T_n$. With $B_n=n^{-1}\E[KS_K^*]$, the common upper
bound and this decoder establish
\begin{equation}
 B_n=\mu_1/2+o(1),\qquad
 S_{*,\mathrm{pop}}=b_n+\mu_1/2+o(1).
 \label{a3:eq:singleton-benchmark}
\end{equation}

\begin{proof}[Proof of Theorem~\ref{a3:thm:population}]
\label{a3:sec:sample-specific}
Conditional on its population, a singleton has $(1-\rho)d$ fresh
bits, versus $d$ marginal bits. Including its label costs at most
$\log_2 n$ more, so
\begin{equation}
 I(X_S;P\mid K)\le\mu_1n(\rho d+\log_2 n)=o(nd).
 \label{a3:eq:population-subtraction}
\end{equation}
Because $K$ is determined by $X_S$ and is independent of $P$,
$I(X_S;P)=I(X_S;P\mid K)$. Equation
\eqref{prediction:eq:population-transfer} therefore proves
\eqref{a3:eq:population-information}.
Finally,
\begin{equation}
 \mu_1n(1-\rho)d\le H(X_S\mid P)
 \le\mu_1nd+O(n\log n)=(1+o(1))\mu_1nd.
 \label{a3:eq:singleton-entropy-bounds}
\end{equation}
The lower side conditions on the singleton labels; the upper side
also describes their positions. Since $X_S$ is a function of $X$,
data processing gives the full-model consequence.
\end{proof}

The full-model lower bound recovers the population implication of
\cite[Proposition~4.3]{brown2021}; the equality concerns singleton
sample information. Equation~\eqref{a3:eq:matched-information} is the
separate nearest-of-$k$ frontier.

\subsection{The Gaussian population}
\label{gaussian:app:population}

In a random training sample, some classes are unseen, some occur once,
and some occur repeatedly. Their contributions must be combined in one
decoder to obtain a population statement.
Take $n$ independent centers $\Theta_j\sim N(0,I_d)$ and labeled data
$D=((A_i,X_i))_{i=1}^n$, where the $A_i$ are iid uniform on $[n]$ and
$X_i=\sqrt\rho\,\Theta_{A_i}+\sqrt{1-\rho}\,E_i$.
All centers and noises are independent standard Gaussians, independent of the labels.
A fresh uniform test label generates its query by the same model;
the learner observes the training labels but not the centers.
Let $X_S$ list the singleton labeled observations in training order. Write
\[
 p_{0,n}=(1-1/n)^n,\qquad \mu_n=(1-1/n)^{n-1},\qquad
 b_n=1-p_{0,n}-\mu_n
\]
for the expected test masses of unseen, singleton, and multiple-observation
classes. Define $C_{\rm sing}=I(X_S;M\mid\Theta,R)$,
$C_{\rm exc}=I(D;M\mid\Theta,R)$, $C_{\rm tot}=I(D;M\mid R)$,
and let $W$ be the fixed register width, uniformly over public seeds.

\begin{theorem}[Gaussian population memory law]
\label{gaussian:thm:population}
Let $n\to\infty$, $d\ge n^{1/10}$, and
$\rho^2d=2\ln n+\tau_n\sqrt{\ln n}$ with $|\tau_n|\le T$;
put $u_n=\Phi(\tau_n/(2\sqrt2))$.
The full-training-data Bayes success is $S_n^*=b_n+\mu_nu_n+o(1)$.
Uniformly over these parameters, every learner with success
$S\ge S_n^*-\epsilon$, $\epsilon\ge0$, satisfies, in bits,
\begin{equation}
 C\ge\left[\frac14\left(\mu_n-\frac\epsilon{u_n}\right)_+-e_n\right]
 nd\log_2\ln n,\qquad e_n\to0,
 \label{gaussian:eq:population-lower}
\end{equation}
for each $C\in\{C_{\rm sing},C_{\rm exc},C_{\rm tot},W\}$.
If $\tau_n$ converges and $\epsilon>0$ is fixed, each cost obeys
\begin{equation}
 \inf_{S\ge S_n^*-\epsilon} C
 =\left[\frac14\left(\mu_n-\frac\epsilon{u_n}\right)_++o(1)\right]
 nd\log_2\ln n.
 \label{gaussian:eq:population-rate}
\end{equation}
Every near-Bayes sequence has leading cost at least
$(\mu_n/4-o(1))nd\log_2\ln n$, and a finite-width sequence attains it.
\end{theorem}

When we pass to population learning with $n$ classes sampled uniformly $n$ times (Theorem~\ref{gaussian:thm:population}), some classes are unseen (mass $p_{0,n}$), some appear once as singletons (mass $\mu_n = (1-1/n)^{n-1} \to 1/e$), and some appear at least twice (mass $b_n$). Why do multiply-observed classes disappear from the leading memory law? Because two observations $X_{j,1}, X_{j,2}$ from the same class increase the squared correlation with the query by a factor of $\frac{2}{1+\rho} \approx 2$, raising the mean unquantized score from $\sqrt{2\ln n}$ to $\approx 2\sqrt{\ln n}$, which is well above the critical threshold! Consequently, storing a coarse 1-bit-per-coordinate sign vector $V_j = \operatorname{sign}(X_{j,1} + X_{j,2})$ (costing at most $nd/2 = o(nd\log_2\ln n)$ bits in total) gives a normalized sign score of mean $(\sqrt{8/\pi}+o(1))\sqrt{\ln n}$, still above the $\frac32\sqrt{\ln n}$ threshold in~\eqref{gaussian:p:gate}, and allows the gate to identify a query from a multiply-observed class with $1 - o(1)$ success. The $\frac{1}{4}\log_2\ln n$ precision tax is paid exclusively by the $\approx \mu_n n$ singleton classes.

We use the labeled latent-center model of
Theorem~\ref{gaussian:thm:population}, writing
$\ell=\ln n$, $\tau=\tau_n$, and $u=u_n=\Phi(\tau/(2\sqrt2))$.
Averaging the independent centers gives independent standard
Gaussian singleton features. Gaussian conditioning yields
\begin{equation}
 Z\mid F_j=x,J=L_j\ \sim\ N(\rho x,(1-\rho^2)I_d).
 \label{gaussian:p:singleton-channel}
\end{equation}
On $\mathcal T_n$, $k=K$ is a fixed positive fraction of $n$, and
\begin{equation}
 \tau_k:=\frac{\rho^2d-2\ln k}{\sqrt{\ln k}}
 =\tau+O_T((\ln n)^{-1/2}),\qquad d\ge n^{1/10}\ge k^{1/10}.
 \label{gaussian:p:window}
\end{equation}
Hence $\Phi(\tau_k/(2\sqrt2))=u+o(1)$ and
$\log_2\ln k=(1+o(1))\log_2\ln n$, uniformly on $\mathcal T_n$.
This is the uniformity needed to average the identification bound over
the random singleton list.

\paragraph{A simultaneous population decoder.}
\label{gaussian:p:benchmark}

Use the first two
observations of each multiply observed label $j$ to form
\begin{equation}
 T_j=\frac{X_{j,1}+X_{j,2}}{\sqrt{2(1+\rho)}},\qquad
 V_j=\operatorname{sign}(T_j),\qquad
 r_2=\frac{\sqrt2\rho}{\sqrt{1+\rho}}.
 \label{gaussian:p:sign-mean}
\end{equation}
Here $T_j$ is standard Gaussian with correlation $r_2$ to its class's
fresh query. Accept $j$ when
\begin{equation}
 H_j:=d^{-1/2}V_j\cdot Z\ge\tfrac32\sqrt\ell.
 \label{gaussian:p:gate}
\end{equation}
For a wrong label, $V_j\perp Z$ and $\|V_j\|=\sqrt d$.
Thus $H_j$ is conditionally standard normal and
\begin{equation}
 \Pr\{\text{any wrong multiple-observation label accepts}\}
 \le n e^{-(9/8)\ell}=n^{-1/8}.
 \label{gaussian:p:false-accept}
\end{equation}
For a true label, the representation
$Z=r_2T_j+\sqrt{1-r_2^2}\,G$ and the moments of $|N(0,1)|$ give
\begin{equation}
 \E H_j=r_2\sqrt{2d/\pi}=(\sqrt{8/\pi}+o(1))\sqrt\ell,\qquad
 \operatorname{Var}(H_j)=1-2r_2^2/\pi\le1.
 \label{gaussian:p:score-moments}
\end{equation}
The true mean exceeds the threshold by order $\sqrt\ell$,
so Chebyshev bounds rejection by $O_T(1/\ell)=o(1)$.

The decoder chooses any accepted label. If none accepts, it maximizes
the singleton likelihood ratio $L_x(z)=p(z\mid x)/\phi_d(z)$, with an
arbitrary default when $K=0$. Here $\phi_d$ is the standard Gaussian
density. For a true singleton,
\eqref{gaussian:g:true-density} and its vanishing shell tail give
\begin{equation}
 \Pr\{\ln L_{F_j}(Z)\ge\ell+\ln\ell\mid J=L_j\}=u+o(1).
 \label{gaussian:p:singleton-threshold}
\end{equation}
Equations~\eqref{prediction:eq:threshold-success} and
\eqref{gaussian:p:false-accept} give singleton success $u-o(1)$,
and the gate gives nonsingleton success $1-o(1)$. Therefore
\begin{equation}
 S_n^*=b_n+\mu_nu+o(1)
 \label{gaussian:p:bayes}
\end{equation}
uniformly in the signal and dimension parameters.

\paragraph{Sample-specific information.}
\label{gaussian:p:converse}
Equation~\eqref{gaussian:p:window} verifies the reduction with
$a_n=(d/4)\log_2\ln n$. Since $L\perp\Theta$ and the
center--observation correlation is $\sqrt\rho$,
\begin{equation}
 I(X_S;\Theta)=\frac{\mu_nnd}{2}\log_2\frac1{1-\rho}
 =O(nd\rho)=o(nd\log_2\ln n).
 \label{gaussian:p:center-information}
\end{equation}
Equation~\eqref{prediction:eq:population-transfer} bounds
$C_{\rm sing}$. Since $X_S$ is a function of $D$ and
$\Theta-D-M$ given $R$, data processing and the alphabet bound give
\begin{equation}
 C_{\rm sing}\le C_{\rm exc}\le C_{\rm tot}\le W.
 \label{gaussian:p:cost-order}
\end{equation}
This proves all four lower bounds, including the necessary coefficient
$\mu_n/4-o(1)$ for every near-Bayes sequence.

\paragraph{Matching the four costs with a finite state.}
\label{gaussian:p:achievability}

Store the training-label sequence in $n\lceil\log_2n\rceil$ bits,
and the sign vector \eqref{gaussian:p:sign-mean} for each multiply
observed label in at most $nd/2$ bits in total. The sequence specifies all
counts and record positions. For an integer cap $0\le m_n\le n$,
retain the first $\min(K,m_n)$ singletons in training order and
quantize them by Section~\ref{gaussian:g:quantizer}, using
$\ell=\ln n$. Discard singletons beyond the cap and pad each group
to its prescribed maximum size.

Follow the same gate by the finite-label decoder on retained
$Y_j=q(F_j)$, using the likelihood ratio $p(z\mid Y_j)/\phi_d(z)$ and an
arbitrary default if none is retained. Label-based selection preserves
the true pair law and wrong-record independence. By
\eqref{gaussian:g:density-transfer}, uniformly in the cap, for some
$r_n\downarrow0$,
\begin{align}
 S&\ge b_n+\frac{u}{n}\E\min(K,m_n)-r_n,
 \label{gaussian:p:achievable-success}\\
 W&\le n\lceil\log_2n\rceil+\frac{nd}{2}
          +\frac{m_n\mathsf U_\ell}{\ln2}+O(1).
 \label{gaussian:p:width}
\end{align}
The alphabet uses the public scale $\ell=\ln n$.
Label and sign overheads are $o(nd\log_2\ln n)$ since $d\ge n^{1/10}$;
\eqref{gaussian:g:matched-profile} identifies the singleton cost.

The cap includes slack to absorb the remainders in the success bound.
For fixed $\epsilon>0$ and $\tau_n\to\tau_0$, set
$\alpha_n=(\mu_n-\epsilon/u)_+$. Let $\eta_n\to0$ bound the absolute
remainder in \eqref{gaussian:p:bayes}, and choose a positive
$\delta_n\to0$ satisfying $\eta_n+r_n+q_n+n^{-1/4}=o(\delta_n)$.
The positive limiting gap $\mu_n-\alpha_n$ makes the cap below
smaller than $K$ on $\mathcal T_n$, so
$n^{-1}\E\min(K,m_n)\ge\alpha_n+\delta_n-q_n$.
Using $u\alpha_n\ge\mu_nu-\epsilon$ and $\inf u>0$ gives
\begin{align}
 m_n&=\lceil n(\alpha_n+\delta_n)\rceil,
 \label{gaussian:p:slack}\\
 S&\ge b_n+\mu_nu-\epsilon+u\delta_n-uq_n-r_n
 \ge S_n^*-\epsilon.
 \label{gaussian:p:finite-target}
\end{align}
The width is $W\le(\alpha_n/4+o(1))nd\log_2\ln n$;
\eqref{gaussian:p:cost-order} matches all four costs, including
$\alpha_n\to0$.

For the near-Bayes sequence, take $m_n=\lceil\mu_n n+n^{3/4}\rceil$.
All singletons are retained on $\mathcal T_n$, giving
$S\ge S_n^*-o(1)$ and $W\le(\mu_n/4+o(1))nd\log_2\ln n$.

\subsection{Retained information at binary checkpoints}
\label{a3:sec:retained-state}

For the binary population in \eqref{a3:eq:population-signal}, let $S_t$ be the complete
sample-dependent state, including reused private seeds. Updates use
only the previous state, $R$, and fresh private randomness, where $R$
includes later inputs independent of $(P,X)$. Decode the old task from
$S_t,R$ and a fresh test feature.

\label{a3:cor:retained-information}\label{a3:prop:retention-processing}
At a deterministic checkpoint of expected error $L_t\le L_*+\epsilon_t$,
we have the following bounds, with the $B_t$ bounds applying whenever
the state has at most $2^{B_t}$ values conditional on each $R$:
\begin{align}
 I(X_S;S_t\mid P,R)
   &\ge\mu_1nd-2nd\epsilon_t-o(nd),
 \label{a3:eq:retained-information}\\
 L_t-L_*&\ge\frac12\left(\mu_1-\frac{B_t}{nd}\right)-o(1),
 \label{a3:eq:retained-risk}\\
 \epsilon_t=o(1)\quad&\Longrightarrow\quad
 \begin{aligned}[t]
 I(X_S;S_t\mid P,R)&=(1-o(1))H(X_S\mid P),\\
 B_t&\ge(1-o(1))H(X_S\mid P).
 \end{aligned}
 \label{a3:eq:retained-endpoint}
\end{align}
Remainders are uniform over learners, update kernels, and $t$.
For deterministic checkpoints $s<t$,
\begin{equation}
 I(X_S;S_t\mid P,R)\le I(X_S;S_s\mid P,R).
 \label{a3:eq:retention-processing}
\end{equation}
Indeed, apply Theorem~\ref{a3:thm:population} to the composed learner
$X\mapsto(R,S_t)$, use $I(X_S;S_t\mid P,R)\le B_t$,
and invoke \eqref{a3:eq:singleton-entropy-asymptotic}.
The conditional chain $X_S\to S_s\to S_t$ given $(P,R)$ proves
\eqref{a3:eq:retention-processing}. Generated examples satisfy this
same bound; fresh observations from $P$ add a new information source.

\section{Other signal regimes and finite-width states}
\label{signal:sec:window}

The critical windows have now been established for both record
models. For binary records, the same compatible-set bound also
determines the subcritical and supercritical regimes.

\paragraph{Subcritical additive excess.}
\label{signal:prop:subcritical}
Fix $0<c<1$, let $d\ge k^{0.1}$ and $\rho^2d=2c\ln k$.
Then $S_*\to0$. In particular, zero-message uniform guessing has
vanishing additive excess error.

Indeed, put $\gamma=(1-c)/4$, $g=k^\gamma$, and $a=(1+c)/2$.
The true log-likelihood ratio has mean $c\ell+o(1)$ and variance
$O_c(\ell)$, so Chebyshev's inequality gives
$P_x\{\ln L_x\ge a\ell\}=o(1)$.
Equation~\eqref{signal:eq:np} bounds small-region success by this
tail plus $k^{a+\gamma-1}=k^{(c-1)/4}=o(1)$.
Large regions contribute at most $k^{-\gamma}$.
Thus even a full-data decoder has success $o(1)$, and its advantage
over uniform guessing is $S_*-1/k=o(1)$.

\subsection{Fixed-width retained states}
\label{signal:fb:sec:model}

A finite code attains the two supercritical frontiers below and also
permits lists; point identification is $L=1$.
Recall $F'(t)=\operatorname{atanh}(t)$ and $F(t)\ge t^2/2$.

\begin{lemma}[Finite codebook construction]
\label{signal:fb:lem:codebook}
Let $1\le L\le n\le k$ be integers, $0<b<1$, and $0<t<\rho b$.
Define the Hamming radius $a_d$, prototype-index width $w$, and failure bound $\eta_L$ by
\begin{align}
 a_d&=\left\lfloor\frac{(1-b)d}{2}\right\rfloor,
 \qquad q_d=a_d/d,
 \qquad w=\left\lceil d\bigl(1-h_2(q_d)\bigr)+d^{3/4}\right\rceil,
 \label{signal:fb:eq:code-parameters}\\
 \varepsilon_{\rm cov}(d)
   &=\exp\left(-\frac{2^{d^{3/4}}}{d+1}\right), \nonumber\\
 \eta_L
   &=\varepsilon_{\rm cov}(d)
      +\exp\left(-\frac{d(\rho b-t)^2}{2}\right)
      +\frac{k}{L}\exp\bigl(-dF(t)\bigr).
 \label{signal:fb:eq:finite-error}
\end{align}
The extra $d^{3/4}$ term in $w$ makes the covering error vanish.
There is a public-coin encoder with register width $B=n(w+1)$
whose decoder returns a list of exactly $L$ indices and satisfies
\begin{equation}
 \Pr\{J\text{ belongs to the returned list}\}
   \ge\frac{n}{k}(1-\eta_L).
 \label{signal:fb:eq:finite-success}
\end{equation}
\end{lemma}

\begin{proof}
The three terms in the error bound come from a codebook miss, a low
true score, and too many high wrong scores. We control them in that order.
Retain indices $1,\ldots,n$. For each, draw an independent public
codebook of $2^w$ uniform strings, and encode the first within Hamming
distance $a_d$ of its record, or index one with a failure flag if none
exists. The register uses $n(w+1)$ bits on every input.
A Hamming ball has uniform mass
\begin{equation}
 p_d=2^{-d}\sum_{i=0}^{a_d}\binom di
 \ge (d+1)^{-1}2^{-d(1-h_2(q_d))},
 \label{signal:fb:eq:ball-volume}
\end{equation}
because layer $a_d$ is a mode of $\operatorname{Bin}(d,q_d)$.
The queried codebook therefore fails with probability at most
$(1-p_d)^{2^w}\le\varepsilon_{\rm cov}(d)$.

Let $V_j$ be the chosen prototype. Simultaneously flipping the input
and its codebook by any sign vector preserves the selection rule, so
$V_j$ is marginally uniform, including on failure. Different prototypes
are independent; for $i\ne J$, $V_i$ is independent of the query.
For the true index $j=J$, a codebook hit gives $\langle X_j,V_j\rangle\ge bd$.
Fresh channel noise and Hoeffding give
\begin{equation}
 \Pr\{\langle V_j,Z\rangle<td\mid X_j,V_j,J=j,\text{codebook hit}\}
 \le e^{-d(\rho b-t)^2/2}.
 \label{signal:fb:eq:true-tail}
\end{equation}
For every wrong prototype, Chernoff gives
\begin{equation}
 \Pr\{\langle V_i,Z\rangle\ge td\}\le e^{-dF(t)}.
 \label{signal:fb:eq:wrong-tail}
\end{equation}
Markov bounds the probability of at least $L$ such wrong scores by
$(k/L)e^{-dF(t)}$. Off these three failure events, the queried prototype
belongs to the top $L$ even with ties. It is retained with probability
$n/k$, proving~\eqref{signal:fb:eq:finite-success}.
\end{proof}

The history-independent public codebooks may be exponentially large;
only their indices and flags occupy the register.

\subsection{The weak-supercritical and fixed-channel curves}
\label{signal:sec:interior}\label{signal:fb:sec:interior}

\begin{theorem}[Weak-supercritical retention frontier]
\label{signal:thm:supercritical}
\label{signal:fb:thm:supercritical}
Fix $c>1$. As $k\to\infty$, let $d\ge k^{0.1}$ and
$\rho^2d=2c\ln k$, and put
\[
 r(c)=1-h_2\!\left(\frac{1-c^{-1/2}}2\right).
\]
Every sequence of arbitrary joint randomized protocols satisfies
\begin{equation}
 \frac{I(X;M\mid R)}{kd}\ge r(c)S-o(1).
 \label{signal:eq:supercritical-lower}
\end{equation}
For every fixed $0<S<1$, both costs satisfy
\begin{equation}
 C(S)/(kd)=Sr(c)+o(1),\qquad C\in\{I_{\min},B_{\min}\}.
 \label{signal:fb:eq:supercritical-rate}
\end{equation}
There is also a finite-width sequence of success tending to one and
cost $(r(c)+o(1))kd$.
\end{theorem}

At fixed correlation the coefficient is the classical compressed-
identification coefficient \cite{tuncel2009}; the same finite bound
establishes the arbitrary-joint-message frontier.

\begin{theorem}[Fixed-channel retention frontier]
\label{signal:thm:fixed-channel}
\label{signal:fb:thm:fixed-channel}
Fix $0<\rho<1$ and
$0<\mathsf R<1-h_2((1-\rho)/2)$.
Let $d\to\infty$ with $\log_2 k/d\to\mathsf R$, and define
\[
 b_*=\frac{1-2h_2^{-1}(1-\mathsf R)}{\rho},\qquad
 r_{\mathsf R,\rho}=1-h_2((1-b_*)/2).
\]
Every joint randomized protocol satisfies
$I(X;M\mid R)/(kd)\ge Sr_{\mathsf R,\rho}-o(1)$.
For fixed $0<S<1$,
\begin{equation}
 C(S)/(kd)=Sr_{\mathsf R,\rho}+o(1),\qquad C\in\{I_{\min},B_{\min}\}.
 \label{signal:fb:eq:fixed-channel-rate}
\end{equation}
A finite-width sequence with success tending to one and normalized
cost tending to $r_{\mathsf R,\rho}$ exists.
\end{theorem}
\begin{proof}[Proof of Theorems~\ref{signal:thm:supercritical}
and~\ref{signal:thm:fixed-channel}]
Both converses use Lemma~\ref{signal:lem:compatible} at $q=g/k$,
where smaller regions only improve the bound, followed by
\eqref{signal:eq:finite-information} with $U=1$.
For achievability use Lemma~\ref{signal:fb:lem:codebook} with $L=1$.
The evaluations below give a deterministic error bound
$\bar\eta\to0$ and a limiting per-record rate. For fixed $0<S<1$,
retain $n=\lceil kS/(1-\bar\eta)\rceil\le k$ records; retaining
$n=k$ gives success tending to one. The width is $n(w+1)$ and
information is at most width, so these constructions match both costs.

For the weak signal, take $\ell=\ln k$, $g=\ell$, and $s=1/\ell$.
The inverse threshold is
$T=\ell-2\ln\ell-\ln2-\sqrt{2d\theta^2\ln(4\ell)}
=\ell-O_c(\sqrt{\ell\ln\ell})$.
Since $d\rho^4=O_c(\ell^2/d)=o(1)$, we have
$d\theta^2=2c\ell+o(1)$; the expansion $F(t)=t^2/2+O(t^4)$ gives
$F^{-1}(T/d)/\rho=c^{-1/2}+O_c(\sqrt{\ln\ell/\ell})$.
Smoothness of binary entropy at $(1-c^{-1/2})/2$ yields compatible
mass at most $2^{-d(r(c)-o(1))}$.
For the code, choose a vanishing slack $e=\ell^{-1/4}$, with
prototype-alignment threshold $b=(1+e)/\sqrt c$ and score threshold
$t=(1+e/2)\sqrt{2\ell/d}$. Then
$d(\rho b-t)^2/2=\sqrt\ell/4$ and
$dF(t)\ge(1+e/2)^2\ell$, so
$\bar\eta=\varepsilon_{\rm cov}(d)+e^{-\sqrt\ell/4}
+e^{-\ell^{3/4}}\to0$ and $(w+1)/d=r(c)+o(1)$.

For the fixed channel, take $g=d$ and $s=1/d$.
Then $T/d\to\mathsf R\ln2$ and $F^{-1}(T/d)/\rho\to b_*\in(0,1)$,
giving compatible mass at most $2^{-d(r_{\mathsf R,\rho}-o(1))}$.
Use the actual rate $\mathsf R_d=\log_2k/d$ in the code:
$b_{*,d}=F^{-1}(\mathsf R_d\ln2)/\rho$,
$b_d=b_{*,d}+d^{-1/4}$, and
$t_d=\rho(b_{*,d}+d^{-1/4}/2)$.
The true-score error is at most $e^{-\rho^2\sqrt d/8}$.
Since $F'$ is bounded below near $\rho b_*>0$, the wrong-score error
is at most $e^{-c d^{3/4}}$ for some $c>0$; with the vanishing
covering error these give $\bar\eta\to0$ and
$(w+1)/d\to r_{\mathsf R,\rho}$. The actual-parameter choice permits
every convergence rate $\mathsf R_d\to\mathsf R$.
\end{proof}

\paragraph{Endpoints and the two costs.}
\label{signal:rem:interior-endpoints}
The success-tending-to-one assertions describe achievable sequences;
a prescribed error-decay rate or exact finite-model Bayes success is a
stronger endpoint requirement. The finite codebooks above matter:
an unrestricted noisy prototype tuple still has alphabet size $2^{kd}$.

For average success, fixing a public-codebook realization attaining at
least the mean preserves the width under unrestricted computation.

\section{List extraction and the meaning of whole-record information}
\label{signal:sec:extraction}

A predictor determines lists of compatible original records. These
lists quantify what whole-record information permits one to extract;
their residual ambiguity can still prevent unique recovery.

The extractor receives $M,R$, the decoder, and the public parameters,
but no original record or record-specific fresh query. As in the
randomized-decoder convention, it draws an independent seed $V$ and
fixes the decoder, writing $W=(M,R,V)$. Then
\begin{equation}
 I(X_j;M,V\mid R)=I(X_j;M\mid R).
 \label{signal:eq:seed-information}
\end{equation}
It may evaluate the resulting deterministic decoder on the entire
query cube and sum BSC probabilities; computation and model-query
counts are unrestricted.

\subsection{Finite list extraction and the critical window}
\label{signal:subsec:finite-extraction}
\label{signal:subsec:window-extraction}\label{signal:cor:window-extraction}\label{main:thm:extraction}

For a realization $w$, define the decision regions
$A_j(w)=\{z:\operatorname{Dec}(w,z)=j\}$, $j\in[k]$.
For $g>1$ and $s\in(0,1)$, define the compatible lists
\begin{equation}
 \mathcal C_j(w)=
 \begin{cases}
  \{x:P_x(A_j(w))\ge s\},&Q(A_j(w))\le g/k,\\
  \varnothing,&Q(A_j(w))>g/k.
 \end{cases}
 \label{signal:eq:extracted-list}
\end{equation}
\paragraph{Coverage and information.}
\label{signal:thm:list-extraction}
If $|\mathcal C_j(w)|\le2^b$, $0\le b\le d$, and small decision regions
satisfy $P_x(A)\le U$, $0<U\le1$, put
$p=\frac1k\sum_{j=1}^k \Pr\{X_j\in\mathcal C_j(W)\}.$
Equations~\eqref{signal:eq:success-coverage}--\eqref{signal:eq:row-information},
with \eqref{signal:eq:seed-information} and $a=d-b$, give
\begin{equation}
 p\ge\frac{(S-s-g^{-1})_+}{U},\qquad
 \sum_j H(X_j\mid M,R)\le kd(1-p)+kb+k.
 \label{signal:eq:list-coverage}
\end{equation}
For a concrete list exponent, use~\eqref{signal:eq:compatible}
at $q=g/k$, capped at $d$. Its empty-set and nonpositive-threshold
cases give $b=0$ and $b=d$, respectively.

In the capacity window~\eqref{signal:eq:window-parameters},
with fixed $\rho_0<1$, $T_0<\infty$, and $k\to\infty$, put
$\ell=\ln k$.
Recall $\omega_\ell=(\ln\ell)^{3/2}/\sqrt\ell$.
For every encoder and decoder of success at least $S_* -\epsilon$,
where $S_*$ is the full-data optimum and $\epsilon\ge0$, the construction
\eqref{signal:eq:extracted-list} with $g=\ell$, $s=\ell^{-1}$ satisfies
\begin{align}
 \sup_{w,j}\log_2|\mathcal C_j(w)|
      &\le O_{\rho_0,T_0}(d\omega_\ell),
       \label{signal:eq:window-list-size}\\
 \frac1k\sum_j\Pr\{X_j\in\mathcal C_j(W)\}
      &\ge 1-\frac{\epsilon}{\Phi(z)}
               -O_{\rho_0,T_0}(\omega_\ell),
       \label{signal:eq:window-list-coverage}\\
 \sum_j H(X_j\mid M,R)
      &\le \left[\frac{\epsilon}{\Phi(z)}
               +O_{\rho_0,T_0}(\omega_\ell)\right]kd.
       \label{signal:eq:window-row-entropy}
\end{align}
A negative coverage lower bound is replaced by zero.
For $\epsilon=o(1)$, the lists have size $2^{o(d)}$, cover a
$1-o(1)$ fraction of the records in expectation, and the average
conditional entropy per record is $o(d)$.
Indeed, Theorem~\ref{signal:thm:window} gives
\begin{equation}
 b/d=O_{\rho_0,T_0}(\omega_\ell),\qquad
 U=\Phi(z)+O_{\rho_0,T_0}(\ln\ell/\sqrt\ell),\qquad
 S_*=\Phi(z)+O_{\rho_0,T_0}(\ln\ell/\sqrt\ell).
 \label{signal:eq:extraction-window-benchmark}
\end{equation}
Substitute in \eqref{signal:eq:list-coverage}, using
$\Phi(z)\ge\Phi(-T_0)>0$.

\paragraph{Weak signals and posterior quantifiers.}
\label{signal:rem:weak-extraction}
The weak-signal specialization gives
$z=\tau/(2\sqrt2)+o(1)$ with its stated uniform remainders, so
weak-window coverage is at least
$1-\epsilon/\Phi(\tau/(2\sqrt2))-O_{T_0}(\omega_\ell)$.
For the original Brown signal
$\rho^2d=2\ln(ak)-\ln\ln k$, it is at least $1-2\epsilon-o(1)$.
For the entropy $h_j(m,r)$ of $X_j$ given $(M,R)=(m,r)$
and $\eta>0$,
Markov's inequality also gives
\[
 \frac1k\sum_j\Pr\{h_j(M,R)>\eta d\}
 \le \frac{\epsilon/\Phi(z)+O_{\rho_0,T_0}(\omega_\ell)}{\eta}.
\]

\subsection{The positive list exponent above the critical signal}
\label{signal:subsec:supercritical-extraction}

\begin{proposition}[Supercritical lists and sharpness of their exponent]
\label{signal:prop:supercritical-lists}
Fix $c>1$, let $d\ge k^{0.1}$, and assume
$\rho^2d=2c\ln k$. Put
$D_c=(1-c^{-1/2})/2$. Every joint randomized protocol of success
$S$ admits the lists \eqref{signal:eq:extracted-list} satisfying
\begin{equation}
 |\mathcal C_j(W)|\le2^{d h_2(D_c)+o(d)},\qquad
 \frac1k\sum_j\Pr\{X_j\in\mathcal C_j(W)\}\ge S-o(1).
 \label{signal:eq:supercritical-lists}
\end{equation}
There are protocols of success tending to one for which, for every
fixed $\zeta>0$, any lists of size at most
$2^{d(h_2(D_c)-\zeta)}$ have vanishing probability of containing a
specified original record. This remains true when a list depends
jointly on all of the messages and on independent randomness.
\end{proposition}

\begin{proof}
The proof of Theorem~\ref{signal:thm:supercritical}, with
$g=\ell=\ln k$ and $s=1/\ell$, already gives
$b/d\le h_2(D_c)+o(1)$. Equation~\eqref{signal:eq:list-coverage}
with $U=1$ gives the coverage.

For sharpness, send independent noisy prototypes $U_j$ of correlation
$b_k=(1+\ell^{-1/4})/\sqrt c\in(0,1)$ with $X_j$.
The true query--prototype products are independent signs of mean
$\rho b_k$; wrong prototypes are independent uniform records.
At score threshold $(1+\ell^{-1/4}/2)\sqrt{2d\ell}$, the same
Hoeffding and wrong-score calculation as in
Theorem~\ref{signal:thm:supercritical} gives success $1-o(1)$:
the true mean exceeds the threshold by order $\ell^{1/4}\sqrt d$
and the wrong union bound is
$k e^{-(1+\ell^{-1/4}/2)^2\ell}=o(1)$.
The information cost is
$kd[1-h_2((1-b_k)/2)]=(r(c)+o(1))kd$.

Conditional on the entire tuple $U$, the law of $X_j$ depends only
on $U_j$. Its coordinate errors relative to $U_j$ are independent
Bernoulli variables with parameter
$D_k=(1-b_k)/2\to D_c$. The negative log posterior mass of the
true $X_j$, divided by $d$, therefore converges in probability to
$h_2(D_c)$, uniformly in $U$: its summands are independent,
uniformly bounded for large $k$, and their mean is $h_2(D_k)$.
Except on an event of probability $o(1)$, every realized true point
has posterior mass at most
$2^{-d(h_2(D_c)-\zeta/2)}$. Thus any list of the asserted smaller
size has conditional posterior mass at most
$o(1)+2^{-\zeta d/2}$, uniformly in $U$ and the list.
Fixing and then averaging independent extraction randomness does
not alter this bound.
\end{proof}

\subsection{Near-optimal prediction without unique record recovery}
\label{signal:subsec:recovery-obstruction}

The next encoder hides block signs and retains within-block patterns.
Given the stored patterns, the hidden block signs remain independent and uniform.

\begin{theorem}[Near-Bayes prediction with vanishing raw-record recoverability]
\label{signal:thm:block-sign-obstruction}
In the weak-signal window
$\rho^2d=2\ln k+\tau\sqrt{\ln k}$, $|\tau|\le T_0$,
$d\ge k^{0.1}$, let integers $r\to\infty$ with
$r=o(\sqrt{\ln k})$, and partition the coordinates into $r$
public balanced nonempty blocks. There is a deterministic encoder
and decoder with Bayes excess error $o(1)$ for which
\begin{equation}
 H(X_j\mid M)=r=o(d),\qquad
 \sup_{\widehat X_j}\Pr\{\widehat X_j(M)=X_j\}\le2^{-r},
 \label{signal:eq:block-sign-entropy}
\end{equation}
where independent estimator randomization is allowed.
For every fixed $\eta>0$,
\begin{equation}
 \Pr\{\operatorname{dist}_H(X_j,\widehat X_j(M))
                         \le(1/2-\eta)d\}
 \le \exp\left(-\frac{2\eta^2r}{1+r/d}\right)=o(1).
 \label{signal:eq:block-sign-hamming}
\end{equation}
The whole-dataset information is $k(d-r)=(1-o(1))kd$,
and $kr=o(kd)$ additional helper bits recover it exactly.
For $\rho^2d=2c\ln k$ with fixed $c>1$, the construction also has
success $1-o(1)$ whenever $r=o(\ln k)$.
\end{theorem}

\begin{proof}
Canonicalize each block by multiplying it by its first coordinate.
Each stored row has $2^r$ equiprobable preimages; the hidden signs
are independent within and between rows. Decode by maximizing the
sum of absolute block correlations, equivalently the maximum
correlation over each label's orbit. The true orbit contains $X_J$.
Every fixed sign transform of a wrong row is uniform and independent
of $Z$. A union bound over the $k2^r$ candidates is therefore valid
despite their dependence.
For correlations normalized by $\sqrt d$, let $\ell'=\ln k+r\ln2$ and take
$t'_k=\sqrt{2\ell'}+\frac{2\ln\ell}{\sqrt{2\ell'}}, \qquad \ell=\ln k.$
The probability that any wrong normalized score exceeds $t'_k$
is at most $k2^r e^{-(t'_k)^2/2}\le\ell^{-2}$.
Since $r=o(\sqrt\ell)$,
$t'_k-\sqrt{2\ell}=o(1)$. The true normalized score has mean $\sqrt{2\ell+\tau\sqrt\ell}$,
variance $1-\rho^2$, and Berry--Esseen error $o(1)$.
The window calculation therefore gives threshold success
$\Phi(\tau/(2\sqrt2))+o(1)$ uniformly. Subtract the wrong-score
probability and compare with the full-data benchmark.
For fixed $c>1$ and $r=o(\ell)$, the wrong-score threshold is
$\sqrt{2\ell}(1+o(1))$ whereas the true-score mean is
$\sqrt{2c\ell}$, yielding success $1-o(1)$.

The uniform orbit posterior gives \eqref{signal:eq:block-sign-entropy},
the information cost, and the one-sign-per-block helper.
Condition on the model and estimator seed. For block lengths
$d_i$, Hamming losses are independent, have mean $d_i/2$, and
range at most $d_i$. Hoeffding gives
\[
 \Pr\{\operatorname{dist}_H\le(1/2-\eta)d\mid M\}
 \le\exp\left(-\frac{2\eta^2d^2}{\sum_i d_i^2}\right).
\]
Balanced sizes imply
$\sum_i d_i^2\le d\lceil d/r\rceil\le d(d/r+1)$.
Substitute this bound and average independent estimator
randomness to obtain \eqref{signal:eq:block-sign-hamming}.
\end{proof}

\paragraph{The population consequence.}
\label{signal:cor:population-recovery-obstruction}
In \eqref{a3:eq:population-signal}, there exists a
learner of Bayes excess error $o(1)$ such that an attacker given
the trained model, public parameters, and even the exact singleton
labels has vanishing exact-recovery probability for any specified
singleton record. For every fixed $\eta>0$, its probability of
reconstructing that record with Hamming error at most
$(1/2-\eta)d$ also tends to zero. The expected fractions of
singletons reconstructed by a one-estimate-per-label procedure
with either property tend to zero.

Take $r=\lfloor(\ln n)^{1/4}\rfloor$ balanced blocks; store the training
labels, nonsingleton features, and singleton block canonicalizations.
Follow the two-representative gate of
Section~\ref{a3:sec:population-benchmark} by the orbit decoder of
Theorem~\ref{signal:thm:block-sign-obstruction}, with arbitrary fallback
if $K=0$. On $\mathcal T_n$, $K=\mu_1n+O(n^{3/4})$,
$r=o(\sqrt{\ln K})$, and $\rho^2d=2\ln K+O(\ln\ln n)$.
The induced weak window gives singleton success $1/2-o(1)$ uniformly;
the gate and occupancy bounds therefore attain
\eqref{a3:eq:singleton-benchmark} up to $o(1)$.

Given the singleton labels and all other-class data, each singleton
is still uniform over its $2^r$ preimages: its feature is marginally
uniform, labels and independent class populations preserve this law,
and the stored canonicalization fixes no hidden block sign.
Thus \eqref{signal:eq:block-sign-entropy} and
\eqref{signal:eq:block-sign-hamming} apply uniformly in the model
and label; averaging proves the expected-fraction conclusions.

The extraction guarantee uses the stated model-only information. The
population $P$ appears separately as conditioning in the learning lower bound.

\section{Retained memory for future linear responses}
\label{response:sec:linear}

We first determine the cost of a linear response when the history has
bounded spectral energy. This gives the coding result needed for the
covariance edit in the next section, including the small improvement
over the zero response.
Let $d\ge2$ and $1\le E\le K\le d$, and set
\begin{equation}
 \mathcal H_E(K,d)=\{Z\in\R^{K\times d}:
       \|Z\|_{\op}\le1,\ \|Z\|_{\F}^2\le E\}.
 \label{response:eq:class}
\end{equation}
After encoding $Z$, a query reveals $L\in\R^{m\times K}$ with
$\|L\|_{\F}\le1$ and a rank budget $r\ge1$. For $Y=LZ$, the
response must have rank at most $r$ and norm at most one. Its excess is
\begin{equation}
 \mathcal D_r(Y,W)=\|Y-W\|_{\F}^2-
 \min_{\rank V\le r,\ \|V\|_{\F}\le1}\|Y-V\|_{\F}^2.
 \label{response:eq:excess}
\end{equation}
Since $\|Y\|_{\F}\le1$, the oracle is a best rank-$r$ truncation
$Y_r$; write $f_r(Y)=\|Y_r\|_{\F}^2$, independently of tie choices.
Let $B^*$ be the least register width giving excess at most $\alpha$
with probability $1-\delta$ for each fixed history and query.
Feasibility is required on every outcome. The upper code does not
need $m$ or $r$ at encoding time.

\begin{theorem}[Spectral-energy response law]
\label{response:thm:energy}
Fix $0<\delta<1/2$. For $d\ge2$, $1\le E\le K\le d$, $m,r\ge1$,
and $0<\alpha<1$, put
\begin{equation}
 \lambda_j=\min\{1,E/j\},\qquad
 \Phi(E,K,d,\alpha)=\max_{1\le j\le K:\lambda_j>\alpha}
      j[1+d\log(\lambda_j/\alpha)].
 \label{response:eq:phi}
\end{equation}
Then, with constants depending only on $\delta$,
\begin{equation}
 c_\delta\Phi\le B^*\le C_\delta\Phi.
 \label{response:eq:energy-rate}
\end{equation}
In particular, for $\kappa_0=1/1024$,
\begin{equation}
 B^*\asymp_\delta
 \begin{cases}
 E[1+d(1-\alpha)],&1-\kappa_0\le\alpha<1,\\
 dK\log(1+E/(K\alpha)),&0<\alpha\le1-\kappa_0.
 \end{cases}
 \label{response:eq:two-regimes}
\end{equation}
For $\alpha\ge1$, $B^*=0$; for $\alpha=0$, no finite message suffices.
\end{theorem}

The maximization chooses how many directions can carry energy
$\lambda_j$. Away from $\alpha=1$, the cost is
$\Theta_\delta(dE/\alpha)$ until all $K$ directions matter; for
$E=K$ it is $\Theta_\delta(K[1+d\log(1/\alpha)])$.
Coordinate queries force the lower bound. The upper bound combines
spectral covers with product quantization; the essential transfer is
from those approximation errors to a feasible response's regret.

\subsection{Cap and projection tools}
\label{response:sec:caps}
The cap bound keeps the cost of a small improvement near $\alpha=1$.
The projection identities will also be used in
Lemma~\ref{relaxation:lem:code}. Fix $0<\delta<1/2$;
$h_2$ is binary entropy and logarithms below are base two.

\begin{lemma}[Conditional-cap communication bound]
\label{response:lem:conditional-information}\label{response:lem:cap}
Let $V$ be a Haar $j$-row isometry in $\R^{j\times d}$,
$1\le j\le d$. If a $B$-bit message permits a unit direction $T_i$
with $\Pr\{\langle V_i,T_i\rangle\ge\theta\}\ge1-\delta$ for
each fixed coordinate query $i$, where $0<\theta<1$, then
\begin{equation}
 B\ge(1-h_2(\delta))\left[j+
 \frac{jd-j(j+1)/2}{2}\log\frac1{1-\theta^2}\right].
 \label{response:eq:stiefel-information}
\end{equation}
For $K$ independent uniform rows of $\mathbb S^{d-1}$, instead
\begin{equation}
 B\ge(1-h_2(\delta))K\left[1+
                 \frac{d-1}{2}\log\frac1{1-\theta^2}\right].
 \label{response:eq:independent-information}
\end{equation}
\end{lemma}
\begin{proof}
The cap integral in the proof of Lemma~\ref{selected:lem:small-ball}
gives $p_D(\theta)\le\frac12(1-\theta^2)^{(D-1)/2}$ for $D\ge2$;
in dimension one, $p_1=1/2$.
For $p\le1/2$, \eqref{parameter:eq:binary-rate} gives
$\operatorname{kl}_2(1-\delta\|p)\ge(1-h_2(\delta))\log(1/p)$.
Conditional on the seed and previous rows, the next row is uniform
on the unit sphere of their $(d-i+1)$-dimensional orthogonal complement. Lemma~\ref{selected:lem:information} gives the information bound for
each conditional cap. Convexity lets us use the success probability averaged over the previous rows
and the seed. The chain rule sums $d-i$ to $jd-j(j+1)/2$.
Independent rows retain dimension $d$ throughout.
\end{proof}

\begin{lemma}[Projection moments]
\label{response:lem:projection-moments}
For a Haar orthonormal frame $Q\in\R^{d\times q}$ and deterministic $A$,
\begin{equation}
 \E\|AQ\|_{\F}^2=\frac qd\|A\|_{\F}^2,\qquad
 \operatorname{Var}(\|AQ\|_{\F}^2)\le\frac{2q}{d^2}\|A\|_{\F}^4.
 \label{response:eq:haar-moments}
\end{equation}
For $S\in\R^{s\times K}$ with independent $N(0,1/s)$ entries
and deterministic compatible $A,B$,
\begin{equation}
 \E\|A(S^\top S-I)B\|_{\F}^2
 =\frac{\|A\|_{\F}^2\|B\|_{\F}^2+\|AB\|_{\F}^2}{s}.
 \label{response:eq:wishart}
\end{equation}
\end{lemma}
\begin{proof}[Proof sketch]
For $P=QQ^\top$, Haar moments give $\E P=(q/d)I$,
$\operatorname{Var}(P_{ii})\le2q/d^2$, and nonpositive covariances
between distinct diagonal entries. Diagonalize $A^\top A$.
For $T=S^\top S-I$, contract Wick's identity
$\E[T_{ij}T_{\ell k}]=
(\mathbf1_{i=\ell}\mathbf1_{j=k}+\mathbf1_{i=k}\mathbf1_{j=\ell})/s$
against $A,B$ to obtain the second formula.
\end{proof}

\subsection{Proof of the response law}
\label{response:sec:energy-proof}
\label{response:sec:gram}\label{response:sec:coarse}
\label{response:sec:product-code}
\label{prior:prop:op-transfer}\label{response:prop:coarse-upper}
\label{response:cor:scaling}

\begin{proof}[Proof of Theorem~\ref{response:thm:energy}]
For each admissible $j$, take a Haar $j$-row isometry $V$ and pad
$\sqrt{\lambda_j}V$ with zero rows.
Its energy is at most $E$. Query $L_i=e_1e_i^\top$ has zero oracle
residual, so a successful first response row $w$ satisfies
$\|w/\sqrt{\lambda_j}-V_i\|^2\le\alpha/\lambda_j<1$.
Writing $s=\|w\|/\sqrt{\lambda_j}$ gives
$\langle V_i,w/\|w\|\rangle\ge
(1+s^2-\alpha/\lambda_j)/(2s)\ge\sqrt{1-\alpha/\lambda_j}$.
The cap bound therefore yields
\begin{equation}
 B\ge(1-h_2(\delta))\left[j+
 \frac{jd-j(j+1)/2}{2}\log\frac{\lambda_j}{\alpha}\right]
 \ge\frac{1-h_2(\delta)}8j[1+d\log(\lambda_j/\alpha)],
 \label{response:eq:scaled-frame-lower}
\end{equation}
using $jd-j(j+1)/2\ge jd/4$. Maximizing gives the converse.

For the first upper code, retain separate approximations to both $Z$
and its Gram matrix. As shown in~\eqref{response:eq:gram-transfer},
extracting the leading output subspace from the approximated Gram
matrix gives an excess bound linear in the Gram error and in the squared
error of the approximation to $Y=LZ$. Thus $Z$ needs only operator
accuracy $\sqrt\eta$, while $ZZ^\top$ is approximated to accuracy $\eta$. For $0<\eta<1$, with $\ell_\eta=\log(1+E/(K\eta))$, finite codebooks
give feasible centers $T,A_0$ satisfying
\begin{equation}
 \begin{gathered}
 \|T-Z\|_{\op}\le\sqrt\eta,\quad
 \|A_0-ZZ^\top\|_{\op}\le\eta,\quad
 0\preceq A_0\preceq I_K,\quad\tr A_0\le E,\\
 b_T\le CdK\ell_\eta,\qquad b_{A_0}\le CK^2\ell_\eta.
 \end{gathered}
 \label{response:eq:cover-errors}
\end{equation}
Here is the entropy calculation behind these rates.
The Schatten $(2,\infty)$ estimates of
\cite[Theorem 1.1]{hinrichs2017entropy}, after zero-padding to
$d\times d$, cost $O(dE/\eta)$ above $\eta_0=E/K$ and $O(dK)$
at $\eta_0$. Below it, refine in the actual $Kd$-dimensional
operator-norm space: the net bound $(1+2r/s)^{Kd}$ adds
$O(dK\log(\eta_0/\eta))$ bits. The radius-$E$ Schatten-$1$ ball
in dimension $K$ similarly costs $O(KE/\eta)$ above $\eta_0$ and
$O(K^2[1+\log(\eta_0/\eta)])$ below it. Adjacent branches absorb
transition constants; half-radius nets recentered in nonempty feasible
cells give the stated constraints on $A_0$.

To see why these two errors suffice, suppose
$\|\widehat A-ZZ^\top\|_{\op}\le v$ for symmetric $\widehat A$
and $\|\widetilde Y-Y\|_{\F}^2\le u$. Let $P$ select the
$\min\{r,m\}$ leading eigenvectors of $L\widehat A L^\top$,
with fixed ties, and put
$W=\operatorname{clip}_1(P\widetilde Y)$, where
$\operatorname{clip}_1(B)=B/\max\{1,\|B\|_{\F}\}$.
For symmetric $S=\sum_i s_iu_iu_i^\top$,
$\|LSL^\top\|_*\le\sum_i|s_i|\|Lu_i\|^2\le\|S\|_{\op}$.
Comparing the maximizing projectors thus loses at most $2v$ captured
energy, also at ties. Orthogonality and projection onto the unit ball give
\begin{equation}
 \mathcal D_r(Y,W)=f_r(Y)-\|PY\|_{\F}^2+\|W-PY\|_{\F}^2
 \le2v+u.
 \label{response:eq:gram-transfer}
\end{equation}
Clipping preserves the range of $P$, hence rank and norm on every
outcome. Taking $\widehat A=A_0$, $\widetilde Y=LT$, and
$\eta=\alpha/3$ proves, simultaneously for all legal $L,r$,
\begin{equation}
 B\le CdK\log(1+E/(K\alpha)).
 \label{response:eq:fine-upper}
\end{equation}
For $\alpha\le1-\kappa_0$, this is comparable to $\Phi$.
Indeed, with $x=E/(K\alpha)$, monotonicity of $z\log(1+a/z)$
and $j\le\min\{K,E/\alpha\}\lesssim K\log(1+x)$ give one
direction. For the other choose $j=\lfloor E\rfloor$ when
$\alpha\ge1/e$, $j=\lfloor E/(e\alpha)\rfloor$ when
$\alpha<1/e$ and $x\le e$, and $j=K$ otherwise. These give,
respectively, $dE$, $dE/\alpha$, and $dK\log x$ up to constants;
the first uses the fixed gap $\kappa_0$ and the second uses
$j\ge E/(2e\alpha)$, $\lambda_j\ge e\alpha$.

It remains to save bits when $\kappa=1-\alpha\le1/1024$.
To achieve this saving, we need only secure a small improvement over
the zero response. We compress $Z$ from both sides before encoding:
a public right Haar frame $Q$ of width
$q\asymp_\delta\max\{1,d\kappa\}$ retains an expected fraction $q/d$ of the
oracle's captured energy, while a public left sketch $S$ reduces the row dimension
to the spectral-energy scale $n\asymp_\delta E$. We then apply the
product code of Ordentlich--Polyanskiy
\cite[Theorem 3, eq.\ (12)]{ordentlich2025quantization}, which stores
$A\in\R^{n\times a}$ in $naR_0$ bits before
$B\in\R^{n\times b}$ is known and gives
\begin{equation}
 \E\|\widehat{A^\top B}-A^\top B\|_{\F}^2
 \le\frac{\|A\|_{\F}^2\|B\|_{\F}^2}{n}
 \left((2^{2R_0}-1)^{-1}+\epsilon_0\right)+abn^{-8}.
 \label{prior:eq:op-source}
\end{equation}
For fixed $R_0,\epsilon_0>0$, it requires sufficiently large $n$
and nonzero entry magnitudes in $[T_n^{-1},T_n]$, with
$T_n=n^{10}2^{2000}$; the threshold is independent of $a,b$.
We describe how to meet these conditions and convert its expected
product error to our fixed-query guarantee.
The code estimates $YQ$ for a public frame $Q$ chosen below.
From the estimate $H$, it returns
$W=\operatorname{clip}_1(H_rQ^\top/2)$.
We bound its improvement over zero to prove
$\mathcal D_r(Y,W)\le1-\kappa$.

We choose the sketch size and coding accuracy to control three errors:
amplitude truncation, product coding, and the left sketch.
Fix $0<c_0\le1/1024$ and choose $C_\delta\ge64/\delta$ with
$C_\delta^{-1}\le c_0\delta/128$. Set
$q=\min\{d,\lceil\max(C_\delta,64d\kappa)\rceil\}$ and
$n=\min\{K,\lceil C_\delta(E+1)\rceil\}$.
For the large-dimension branch below, each of these errors will be
bounded by $c_0\delta q/(128d)$.
Draw independent public Haar $Q\in\R^{d\times q}$ and Gaussian
$S\in\R^{n\times K}$ of variance $1/n$, taking $S=I$ if $n=K$.
Encode $A=\sqrt d\,SZQ$. For fixed $L$, $D=LS^\top$ satisfies
$\|D\|_{\F}\le D_\delta=\sqrt{8/\delta}$ except with probability
$\delta/8$. We call this the sketch-norm event.
Factor $D=UV$ with orthonormal columns in $U$, pad
$V$ to $n\times n$, and use $B=V^\top$ in the product code.
After transposing the decoded product, undoing the padding, and
multiplying by $U/\sqrt d$, we obtain an estimate of $LS^\top SZQ$.
The difference between $LS^\top SZQ$ and $YQ$ is the left-sketch error
controlled below; the factorization and padding give $b=n$ in the product-code error bound.

On the sketch-norm event, amplitude truncation and rescaled product coding
have mean-square errors at most
$O_\delta((n+En^2)q/(dT_n^2))$ and
$(q/d)\{D_\delta^2[(2^{2R_0}-1)^{-1}+\epsilon_0]+n^{-7}\}$,
respectively: $\E\|A\|_{\F}^2\le Eq$ and entrywise fourth moments
are at most nine. Equation~\eqref{response:eq:wishart} bounds the
left-sketch error by $(E+1)q/(nd)$, or zero for $S=I$.
Choose fixed $R_0,\epsilon_0$ and then $N_\delta$ so all three
errors are at most $c_0\delta q/(128d)$ for $n\ge N_\delta$;
the sketch bound uses the choice of $C_\delta$.
For $n<N_\delta$, a Frobenius net for $SZQ$ on its Markov norm
event of probability at least $1-\delta/8$ gives decoded squared
error at most $c_0q/(16d)$. Its radius/precision ratio is
$O_\delta(\sqrt E)$, so $E\le n<N_\delta$ gives width
$O_\delta(nq)$. The encoder flags overflow.

Code coins are independent of $S,Q$.
Markov's inequality and the squared triangle inequality now give a decoded
$H$ with $e^2=\|H-YQ\|_{\F}^2\le c_0q/d$ outside probability
$\delta/2$.
For the public frame, the Haar moments give the capture event
$\|Y_rQ\|_{\F}^2\ge qf_r(Y)/(2d)$ outside probability $\delta/4$,
deterministically if $q=d$.
Put $u_H=\|H_r\|_{\F}$ and $u_Y=\|(YQ)_r\|_{\F}$.
When both bounds hold, $u_H\le1+e<2$, so clipping is inactive, and
\begin{equation}
 \begin{split}
 f_r(Y)-\mathcal D_r(Y,W)
 &=2\langle Y,W\rangle-\|W\|_{\F}^2\\
 &=\tfrac34u_H^2-\langle H-YQ,H_r\rangle\\
 &\ge\tfrac12u_H^2-e^2\ge\tfrac14u_Y^2-\tfrac32e^2.
 \end{split}
 \label{response:eq:coarse-gain}
\end{equation}
Here truncation gives $u_Y\le u_H+e$ and
$u_Y^2\ge\|Y_rQ\|_{\F}^2$. Thus the excess is at most
$(1-q/(8d))f_r(Y)+(3c_0/2)q/d\le1-q/(16d)\le1-\kappa$,
also when $q=d$. Truncation and clipping enforce feasibility even
on failure; the total failure probability is below $\delta$ and the
width is $O_\delta(Eq)=O_\delta(E[1+d\kappa])$.
Finally, $j=\lfloor E\rfloor\ge E/2$ has $\lambda_j=1$, while
every admissible $j<E/\alpha$ has
$\log(\lambda_j/\alpha)\le\log(1/\alpha)$.
Hence $\Phi\asymp E[1+d\kappa]$ in this regime.

For $\alpha\ge1$, zero has excess $f_r(Y)\le1$.
For $\alpha=0$, one uniform $[-1,1]$ scalar entry and its coordinate
query require exact recovery of a continuous value. Conditional on
all seeds, finitely many messages give finitely many answers, so
success has probability zero. The $r=0$ assertion is immediate.
\end{proof}

\paragraph{Scaling and interpretation.}
For $\|Z\|_{\op}\le S$, $\|Z\|_{\F}^2\le S^2E$,
$\|L\|_{\F}\le F$, and any common action/oracle radius $R\ge SF$,
normalization gives the same law with $\alpha=\varepsilon/(S^2F^2)$.
The target truncation has norm at most $SF$, and the converse never
bounded the decoded norm. If $S$ or $F$ is zero, zero bits suffice.
On $ZZ^\top=I_K$, the oracle residual is the public number
$\|L\|_{\F}^2-\|L_r\|_{\F}^2$ because
$(LZ)(LZ)^\top=LL^\top$, yet the response retains the positive
Haar-frame cost for $\alpha<1$.
For comparison, a generic operator cover costs
$O(Kd\log(1+1/\alpha))$; energy-sensitive first-order objective
approximation has scale $dK\log(1+E/(K\alpha^2))$.
The squared-error transfer~\eqref{response:eq:gram-transfer} replaces
$\alpha^2$ by $\alpha$, changing $dE/\alpha^2$ to $dE/\alpha$
when $E/(K\alpha^2)\le1$.
Near one, $E(1+d\kappa)=o(Kd)$ whenever
$(E/K)(1/d+\kappa)=o(1)$, compared with constant-accuracy full storage.

\section{A covariance-compression law for a ROME edit}
\label{response:sec:rome}
ROME's equality-constrained least-squares edit
\cite[Appendix A]{meng2022} supplies a concrete response problem.
Let $K_{\rm old},V_{\rm old}$ be old keys and values and let the
public checkpoint satisfy
$(W_0K_{\rm old}-V_{\rm old})K_{\rm old}^\top=0$.
For $H=W-W_0$ and $C=K_{\rm old}K_{\rm old}^\top$, the old-loss
increment is
\begin{equation}
 \tfrac12\bigl(\|(W_0+H)K_{\rm old}-V_{\rm old}\|_{\F}^2
       -\|W_0K_{\rm old}-V_{\rm old}\|_{\F}^2\bigr)
 =J_C(H):=\tfrac12\tr(HCH^\top).
 \label{response:eq:rome-loss}
\end{equation}
An edit imposes $Ha=y$. For positive-definite $C$, its unique oracle is
\begin{equation}
 H_*=y\frac{(C^{-1}a)^\top}{a^\top C^{-1}a}.
 \label{response:eq:rome-original}
\end{equation}
For a perturbation $H_*+D$ of the oracle, the constraint $Da=0$ makes the cross term vanish, so
$J_C(H_*+D)-J_C(H_*)=J_C(D)$.

Fix $0<c<1$ and consider
\begin{equation}
 C_Z=\begin{pmatrix}I_k&cZ\\cZ^\top&I_d\end{pmatrix},\qquad
 ZZ^\top=I_k,\quad Z\in\R^{k\times d},\quad1\le k\le d,\quad d\ge2.
 \label{response:eq:rome-class}
\end{equation}
The diagonal covariance blocks and nonzero canonical correlations are fixed.
The unknown association determines the compensating direction.
After encoding, a query gives $a=(v,0)$, $v\in S^{k-1}$, and
$y\in S^{m-1}$, and asks for
\begin{equation}
 Ha=y,\quad\rank H\le r,\quad\|H\|_{\F}\le R,\quad
 J_{C_Z}(H)-J_{C_Z}(H_*)\le\varepsilon.
 \label{response:eq:rome-contract}
\end{equation}

\begin{theorem}[All-precision ROME response law]
\label{response:thm:rome}
Let $r\ge1$, $R\ge\sqrt{1+c^2}$, and $0<\delta<1/2$.
Under Section~\ref{response:sec:linear}'s fixed-query convention,
put $\alpha=2\varepsilon/c^2$. For $0<\alpha<1$,
\begin{equation}
 B^*_{\rm ROME}=\Theta_{c,\delta}
       \bigl(k[1+d\log(1/\alpha)]\bigr).
 \label{response:eq:rome-rate}
\end{equation}
The upper constant is independent of $c$ in this normalization.
For $\alpha\ge1$ the minimum is zero; for $\alpha=0$ no finite
budget suffices. Constants are uniform in $k,d,m,r,R,\alpha$
within the stated ranges.
\end{theorem}
\begin{proof}
For $0<\alpha<1$, we establish the upper bound by showing that the
ROME oracle for $C_Z$ reduces to approximating the linear response
$z_v=Z^\top v$ within squared Euclidean error $\alpha=2\varepsilon/c^2$,
which is achieved at rate $\Theta_\delta(k[1+d\log(1/\alpha)])$ by
Theorem~\ref{response:thm:energy}.
Conversely, we show that any legal rank-$r$ update achieving regret
at most $\varepsilon$ must yield, after scalarization by $y$,
a block whose negative unit direction correlates with $z_v$ by at
least $\theta_0=\sqrt{1-\Theta_c(\alpha)}$, from which the conditional
spherical-cap bound (Lemma~\ref{response:lem:conditional-information})
yields the matching lower bound.
To verify the upper reduction, note first that $C_Z$ has eigenvalues
$1\pm c$ and $1$ (with multiplicities $k,k,d-k$), realized at
checkpoint $W_0$ by taking $K_{\rm old}=C_Z^{1/2}$, whose columns have unit norm, and
$V_{\rm old}=W_0K_{\rm old}$. Its condition number is $(1+c)/(1-c)$.
For $z_v=Z^\top v$,
\begin{align}
 \|z_v\|=1,\qquad C_Z\binom v{-cz_v}
     &=\binom{(1-c^2)v}{0},
 \label{response:eq:rome-oracle-identity}\\
 H_*=y(v,-cz_v)^\top,\quad\|H_*\|_{\F}
     &=\sqrt{1+c^2},\qquad J_{C_Z}(H_*)=\frac{1-c^2}{2}.
 \label{response:eq:rome-oracle}
\end{align}
Thus the oracle is rank one and feasible.
Theorem~\ref{response:thm:energy}, with $K=E=k$ and $L=v^\top$,
returns $\|\widehat z\|\le1$ and
$\|\widehat z-z_v\|^2\le\alpha$ at the required rate. The decoder
\begin{align}
 H&=y(v,-c\widehat z)^\top,
 \label{response:eq:rome-decoder}\\
 J_{C_Z}(H)-J_{C_Z}(H_*)&=\frac{c^2}{2}\|\widehat z-z_v\|^2
 \label{response:eq:rome-upper-transfer}
\end{align}
fits exactly and obeys rank and norm constraints on every outcome.

For the converse we must allow every legal first block of $H$.
Write $h=H^\top y$, $H=yh^\top+H_\perp$, and
$h=(v+w,b)$ with $w\perp v$. Exact fit gives $h^\top a=1$;
$y^\top H_\perp=0$ gives
\begin{equation}
 J_{C_Z}(H)=\tfrac12h^\top C_Zh+
 \tfrac12\tr(H_\perp C_ZH_\perp^\top)\ge\tfrac12h^\top C_Zh.
 \label{response:eq:rome-scalarization}
\end{equation}
Minimizing over $w$ and using that $Z$ is a contraction yields
\begin{equation}
 \tfrac12h^\top C_Zh\ge\tfrac12+\tfrac12\|b\|^2+
 c\langle z_v,b\rangle-\tfrac{c^2}{2}\|(I-vv^\top)Zb\|^2,
 \label{response:eq:rome-eliminate}
\end{equation}
where $\|(I-vv^\top)Zb\|^2\le\|b\|^2-\langle z_v,b\rangle^2$.
For $\alpha<1$, success forces $b\ne0$. Put
$t=\|b\|$ and $\theta=\langle z_v,-b/t\rangle$. Then
\begin{equation}
 2\bigl(\tfrac12h^\top C_Zh-J_{C_Z}(H_*)\bigr)
 \ge c^2+(1-c^2+c^2\theta^2)t^2-2c\theta t.
 \label{response:eq:rome-quadratic-cap}
\end{equation}
If $\theta\le0$ this is at least $c^2$, contradicting success.
For $\theta>0$, minimization over $t$ gives
$\alpha\ge1-\theta^2/(1-c^2+c^2\theta^2)$, hence
\begin{equation}
 \theta\ge\theta_0>0,\qquad
 \theta_0^2=\frac{(1-\alpha)(1-c^2)}{1-c^2+c^2\alpha},\qquad
 1-\theta_0^2=\frac{\alpha}{1-c^2+c^2\alpha}.
 \label{response:eq:rome-cap}
\end{equation}
These minimizations relaxed the norm constraint, so the cap is necessary
for every permitted $R$. Take Haar $Z$, fixed $y$, and queries $v=e_i$.
Lemma~\ref{response:lem:conditional-information}, with a unit fallback
on failure, gives
\begin{equation}
 B\ge(1-h_2(\delta))\left[k+\frac{kd-k(k+1)/2}{2}
          \log\frac{1-c^2+c^2\alpha}{\alpha}\right].
 \label{response:eq:rome-explicit-lower}
\end{equation}
The derivative of $u+\ln(1-c^2+c^2e^{-u})$ lies in $[1-c^2,1]$,
so integration gives
\begin{equation}
 (1-c^2)\log(1/\alpha)\le
 \log\frac{1-c^2+c^2\alpha}{\alpha}\le\log(1/\alpha).
 \label{response:eq:rome-log-comparison}
\end{equation}
Together with $kd-k(k+1)/2\ge kd/4$, this proves the rate.
At $\alpha\ge1$, the public response $y(v,0)^\top$ has norm one
and regret $c^2/2$. At zero tolerance, uniqueness of the oracle forces
exact recovery of a continuous Haar row, which no finite message allows.
\end{proof}

Appending zero keys and values realizes every public old-key count
$N\ge k+d$ without changing the summed loss. Averaging over $N$ keys
instead gives $\alpha=2N\varepsilon_{\rm average}/c^2$;
rescaling keys by $N^{-1/2}$ has the same effect.
Thus $k$ counts correlated covariance directions, while the summed-loss oracle
value is always the public number $(1-c^2)/2$.
For $\alpha=1-\kappa$, $0<\kappa\le1/4$, the rate is
$\Theta_{c,\delta}(k[1+d\kappa])$: it improves without bound on
an $O(kd)$ constant-accuracy operator net as $d\to\infty$ and
$\kappa\to0$, stays $\Theta_{c,\delta}(k)$ for $\kappa\le1/d$,
and becomes zero at $\kappa=0$.

\section{Response geometry and retained-state complexity}
\label{hcs:sec}
Correlations between historical directions can let many histories share
responses. We describe this overlap first for finite success contracts,
using a one-way partition LP, and then pass to compact cap classes.
The resulting examples concern a complete decision policy and a
total-variation budget.

\subsection{Finite contracts: the LP and its decision radius}
\label{hcs:subsec:interface}\label{hcs:subsec:lp}
\label{hcs:subsec:information}\label{hcs:prop:radius}
Let $X,Y$ be nonempty finite history and query sets, with nonempty
legal action sets $\mathcal A_q$ and success indicator $G(x,q,a)$.
Set $G=1$ on unpromised pairs and assume each promised pair has a
successful action. Let $B_\beta(X,Y)$ be the least nonnegative
integer width of a pre-query state succeeding with probability
$1-\beta$ for every fixed pair. Retaining one representative of
each action's success subset makes each alphabet finite.
For nonempty $A\subseteq X$, minimize $\sum_Aw_A$ over nonnegative
$w_A,z_{A,q,a}$ subject to
\begin{align}
 \sum_{A\ni x}w_A&=1 &(x\in X),\notag\\
 \sum_a z_{A,q,a}&=w_A &(A,q),\notag\\
 \sum_{A\ni x}\sum_aG(x,q,a)z_{A,q,a}&\ge1-e &(x,q).
 \label{hcs:eq:partition-lp}
\end{align}
Denote the optimum by $P_e$. This is the fractional-subset LP of
Arunachalam--Doriguello--Jain
\cite[Definition 2 and Theorem 1]{arunachalam2023partition}.
Singleton blocks give $1\le P_e\le P_0\le|X|$; restricting the
objective to $|X|$ makes the feasible set compact, so optima exist.
Their sampling bound permits error slack. Mixing with the zero-error
solution gives the following bound at the original error.

\begin{theorem}[An exact-error bound with an exposed additive penalty]
\label{hcs:thm:lp-bound}
For $0<\beta<1$,
\begin{equation}
 \log_2P_\beta\le B_\beta\le
 \left\lceil\log_2\left\lceil2P_\beta\ln\frac{2P_0}{\beta P_\beta}
                                      \right\rceil\right\rceil.
 \label{hcs:eq:lp-bound}
\end{equation}
Consequently
\begin{equation}
 \begin{split}
 B_\beta&\le\log_2P_\beta+
       \log_2(1+\ln(P_0/P_\beta))+O_\beta(1)\\
 &\le\log_2P_\beta+\log_2(1+\ln|X|)+O_\beta(1).
 \end{split}
 \label{hcs:eq:lp-additive}
\end{equation}
Moreover, $P_\beta=1$ if and only if $B_\beta=0$.
\end{theorem}
\begin{proof}
Fixing a protocol's coins gives at most $2^B$ message cells with
response tables. Averaging their unit weights gives an LP solution,
proving the lower bound.
Mix optimal $\beta$- and zero-error solutions with weights
$1-\lambda,\lambda$, where $\lambda=P_\beta/(2P_0)$.
Its error is at most $e=\beta(1-\lambda)<\beta$ and total weight
$W\le3P_\beta/2<2P_\beta$. Publicly sample a block with probability $w_A/W$
and a response table with marginals $z_{A,q,a}/w_A$.
Accept a sampled block when it contains the fixed history. This has probability
$1/W$; conditional on acceptance, each query has error at most $e$.
Store the first accepted index among $N$ independent samples, using
index one on total rejection. Its error is at most
$e+(1-e)(1-1/W)^N\le e+e^{-N/W}\le\beta$ for
$N=\lceil2P_\beta\ln(2P_0/(\beta P_\beta))\rceil$.
If $P_\beta=1$, the row equalities force every positive-weight block to
contain every history, so the public response mixture needs no message.
\end{proof}

This LP also has an information interpretation. Let $\mathcal A$ be
the finite set of deterministic response tables and call a kernel
$W(a\mid x)$ admissible when
$\sum_aW(a\mid x)G(x,q,a_q)\ge1-\beta$ for every $x,q$.
With $D_\infty(P\|Q)=\log_2\max_{a:P(a)>0}P(a)/Q(a)$, infinite
when domination fails, the exact radius is
\begin{equation}
 \inf_{W\text{ admissible}}\inf_Q\max_x
 D_\infty(W(\cdot\mid x)\|Q)=\log_2P_\beta.
 \label{hcs:eq:radius}
\end{equation}
Indeed, for fixed $W$ the best domination constant is
$\Lambda(W)=\sum_a\max_xW(a\mid x)$, attained by normalizing
these maxima. Coupling each LP block's querywise actions into tables
gives weights $w_{A,a}$ and
$W(a\mid x)=\sum_{A\ni x}w_{A,a}$, with
$\Lambda(W)\le\sum_{A,a}w_{A,a}$.
Conversely, for a column with distinct positive values
$0=t_0<t_1<\cdots<t_s$, assign weight $t_j-t_{j-1}$ and response
$a$ to $\{x:W(a\mid x)\ge t_j\}$. These layers reconstruct the
column at total weight $\max_xW(a\mid x)$, proving the identity.

\subsection{Compact cap classes}
\label{hcs:subsec:compactness}\label{hcs:subsec:extensive}
\label{hcs:thm:compactness}
For finite or compact nonempty
$\mathcal V\subseteq(S^{D-1})^K$, a query $i\in[K]$ asks for a
unit $T$ with $\langle v_i,T\rangle\ge\theta$, $0<\theta<1$.
Write $B_\beta(\mathcal V,\theta)$ for its fixed-pair memory cost;
on compact classes encoder and decoder must be Borel measurable.
Use $X=\mathcal V$, $Y=[K]$ in the finite LP and put
$P_\beta^*(\mathcal V)=\sup_{F\subseteq\mathcal V\ {\rm finite}}P_\beta(F)$.

\begin{theorem}[Same-error LP law up to a logarithmic additive term]
\label{hcs:thm:extensive}
Fix $0<\beta<1$, $0<\theta<1$, and integers $K,D\ge1$.
For every nonempty finite cap class,
\begin{equation}
 \log_2P_\beta(\mathcal V)\le B_\beta(\mathcal V,\theta)
 \le\log_2P_\beta(\mathcal V)+\log_2(1+KD)+C_{\beta,\theta},
 \label{hcs:eq:extensive}
\end{equation}
where $C_{\beta,\theta}$ is independent of $K,D,\mathcal V$.
For compact classes the same holds with $P_\beta^*$.
As $KD\to\infty$, $(B_\beta-\log_2P_\beta^*)/(KD)\to0$.
Thus $B_\beta=\Theta(KD)$ exactly when
$\log_2P_\beta^*=\Theta(KD)$, and $B_\beta=o(KD)$ exactly when
$\log_2P_\beta^*=o(KD)$. If $\log(1+KD)=o(K)$, including fixed
$D$ and $K\to\infty$, the same equivalences hold with $K$ in
place of $KD$. For finite classes the star may be omitted.
\end{theorem}
\begin{proof}
Put $r=\sqrt{2(1-\theta)}$. A maximal $r$-separated sphere net
has at most $(1+2/r)^D$ points and hits every cap. Encoding one
point per coordinate gives $P_0\le\exp(A_\theta KD)$,
$A_\theta=\ln(1+2/r)$. The finite LP bound, including its ceilings,
gives \eqref{hcs:eq:extensive} with
$C_{\beta,\theta}=1+\log_2[2\ln(2/\beta)+2A_\theta+1]$.

We now justify passage to a compact class at the same threshold.
For finite $K$, $0<\theta<1$, and even $\beta=0$,
\begin{equation}
 B_\beta(\mathcal V,\theta)=
 \sup_{F\subseteq\mathcal V\ {\rm finite}}B_\beta(F,\theta).
 \label{hcs:eq:compactness}
\end{equation}
Suppose every finite subclass admits at most $M$ states.
Let $\mathcal C=(S^{D-1})^{MK}$ be the compact decoder-table space,
$c=(T_{mi})$, and let
$g_i(x,c,m)=\mathbf1\{\langle v_i(x),T_{mi}\rangle\ge\theta\}$.
For each $x$, let $F_x$ be the table laws $\pi$ admitting a coupling
$\gamma\in\mathcal P(\mathcal C\times[M])$ with
\begin{equation}
 \gamma_{\mathcal C}=\pi,\qquad
 \int g_i(x,c,m)\,d\gamma\ge1-\beta\quad(i\in[K]).
 \label{hcs:eq:couplings}
\end{equation}
The indicators are jointly upper semicontinuous. Portmanteau makes
these constraints closed and each $F_x$ compact. Pre-sampling all
decoder coins supplies a common table law for each finite subclass;
the finite intersection property gives $\pi\in\bigcap_xF_x$.

For this $\pi$, the coupling fibers are nonempty compact with closed
graph. Choose $\gamma_x$ using successive countable closed-ball covers of radii $2^{-n}$.
At each stage, choose the first ball whose intersection with the fiber and
all previously chosen balls is nonempty. Finite-branch feasibility sets are compact
projections, hence closed, and the nested intersections give a Borel
limit. For refining finite Borel partitions $\mathcal P_n$ generating
$\mathcal C$, define the jointly Borel functions
\begin{equation}
 \alpha_{m,n}(x,c)=
 \frac{\gamma_x(P_n(c)\times\{m\})}{\pi(P_n(c))}
 \quad\text{when }\pi(P_n(c))>0.
 \label{hcs:eq:densities}
\end{equation}
For each fixed $x$, their martingale limits are the densities of
$\gamma_x(\cdot,\{m\})$ relative to $\pi$, almost everywhere.
Public $(C,U)\sim\pi\otimes\operatorname{Unif}[0,1]$ lets the
encoder sample $m$ from these densities before the query, using
message one on zero-mass cells or failed limits. This jointly Borel
protocol realizes the coupling and returns $T_{mi}$.
Restriction proves the reverse inequality in
\eqref{hcs:eq:compactness}. The finite bound therefore passes to
$P_\beta^*$; its additive term is $o(s)$ whenever
$\log(1+KD)=o(s)$, giving the asserted equivalences.
\end{proof}

\subsection{Two correlated classes}
\label{hcs:subsec:examples}\label{hcs:subsec:nearest-neighbor}
\label{hcs:subsec:variation}\label{hcs:prop:nearest-neighbor}
\label{hcs:thm:variation}
\paragraph{The complete nearest-neighbor policy.}
For an ordered Boolean database $x=(x_1,\ldots,x_k)$ define
$f_x(z)=\min\operatorname*{arg\,max}_{j\in[k]}\langle x_j,z\rangle$,
$z\in\{-1,1\}^d$, and identify databases giving the same function.
The cap class
$\mathcal V_{\rm NN}=\{(e_{f_x(z)})_{z\in\{-1,1\}^d}:x\in(\{-1,1\}^d)^k\}$
has $K=2^d$, $D=k$. Its guarantee is pointwise recovery of the
specified Bayes label; Brown, Bun, Feldman, Smith, and Talwar's noisy identification experiment
\cite{brown2021} averages over the database and query.
For the threshold $\theta^2=7819/10199>1/2$ from
\eqref{selectedtask:eq:cap}, every fixed $0<\beta<1$, and
$k\to\infty$ with $d\ge k^{1/10}$,
\begin{equation}
 (1-\beta-o(1))kd\le\log_2P_\beta(\mathcal V_{\rm NN})
 \le B_\beta(\mathcal V_{\rm NN},\theta)\le kd.
 \label{hcs:eq:nearest-neighbor}
\end{equation}
To prove the LP lower bound, use \eqref{hcs:eq:radius} to select
an admissible table kernel $W(a\mid f)\le P_\beta Q(a)$, and sample
$A\sim W(\cdot\mid f_X)$ in the Brown experiment.
Since $\theta^2>1/2$, the index of the largest coordinate of a successful vector
is the required label. Thus
$I(X;A)\le\E_X D_{\rm KL}(W(\cdot\mid f_X)\|Q)\le\log_2P_\beta$
and identification success satisfies $S\ge(1-\beta)S_*$.
For the latter implication, condition on $X=x,Z=z$: table randomness
is independent of the planted index $J$, and selects the Bayes label
with probability at least $1-\beta$, giving conditional success at
least $(1-\beta)\max_j\Pr(J=j\mid X=x,Z=z)$.
At $\rho^2d=2\ln(ak)-\ln\ln k$, fixed $a>1$,
Corollary~\ref{a3:thm:critical} gives $I(X;A)\ge(2S-o(1))kd$
and $S_*=1/2+o(1)$. For the upper bound store the first database
representing the policy in a public enumeration. Hence both costs
are $\Theta(kd)=\Theta(k\log_2K)=o(K)$, since $k\le d^{10}$.

\paragraph{A total-variation budget.}
For $K,D\ge2$ and $0\le T\le2(K-1)$, consider
$\mathcal V_{K,T}=\{(v_i)\in(S^{D-1})^K:
\sum_{i<K}\|v_{i+1}-v_i\|\le T\}$.
Fix $0<\beta<1/2$, $0<\theta<1$, put $r=\sqrt{2(1-\theta)}$,
and choose a public $r/2$-net of size $L\le(1+4/r)^D$.
Set $n=\min\{\lfloor T/4\rfloor,\lfloor(K-1)/2\rfloor\}$,
$s=\min\{K-1,\lfloor2T/r\rfloor\}$, and
$N_{K,T}=\sum_{j=0}^s\binom{K-1}{j}L^{j+1}$. Then
\begin{equation}
 n(1-h_2(\beta))\le\log_2P_\beta^*(\mathcal V_{K,T})
 \le B_\beta(\mathcal V_{K,T},\theta)
 \le\lceil\log_2N_{K,T}\rceil.
 \label{hcs:eq:variation-bounds}
\end{equation}
For the upper bound, start a segment when the direction first moves
more than $r/2$ from its anchor. Each disjoint intervening interval
uses more than $r/2$ variation, so there are at most $s$ changes.
A net point within $r/2$ of the anchor stays within $r$ throughout
the segment. Enumerate the boundary/label tuples; finite comparisons
and fixed tie choices give a Borel zero-error encoder.

For the lower bound insert $n$ independent signs
$v_{2j}=(-1)^{x_j}e_1$ among otherwise constant $e_1$ directions;
each negative excursion costs four variation units.
On these $2^n$ histories an LP solution defines
$\Pr(X=x,A)=2^{-n}w_A\mathbf1\{x\in A\}$, with $X$ uniform
and $X\mid A$ uniform on $A$. The query-$2j$ action estimates
$x_j$ with error at most $\beta$, since opposite successful caps
are disjoint. Binary Fano, entropy subadditivity, and Jensen give
$n(1-h_2(\beta))\le I(X;A)=\E_A\log_2(2^n/|A|)
\le\log_2\sum_Aw_A$; minimize over the LP.
For $s\le(K-1)/2$,
$\log_2N_{K,T}\le(s+1)\log_2L+(K-1)h_2(s/(K-1))$.
Thus at fixed $D,\beta,\theta$, as $K\to\infty$,
$B_\beta=o(K)$ if and only if $T=o(K)$, and
$B_\beta=\Theta(K)$ if and only if $T=\Theta(K)$.
If $T/K$ stays bounded away from zero along a subsequence, $n$ grows linearly in $K$ there.
Storing one net point per coordinate always uses $O(K)$ bits.

\end{document}